\pdfoutput=1
\documentclass[11pt]{article}
\usepackage[preprint]{acl}
\usepackage{times}
\usepackage{latexsym}
\usepackage[T1]{fontenc}
\usepackage[utf8]{inputenc}
\usepackage{microtype}
\usepackage{inconsolata}
\usepackage{graphicx}
\usepackage{placeins}
\usepackage{booktabs}
\usepackage{tabularx}
\usepackage{array}
\usepackage{fvextra}
\usepackage{amsmath,amssymb}
\usepackage{xcolor}
\usepackage{enumitem}
\usepackage{pifont}
\usepackage{pgfplots}
\pgfplotsset{compat=1.18}
\usetikzlibrary{positioning}
\usepackage[most]{tcolorbox}
\usepackage{xurl}
\definecolor{accessblue}{HTML}{2A78D6}
\definecolor{accessorange}{HTML}{EB6834}
\definecolor{accessaqua}{HTML}{1BAF7A}
\newcolumntype{Y}{>{\raggedright\arraybackslash}X}

\title{Do LLMs Know What They Have Seen?}
\author{Jens Lehmann\\
  Amazon\thanks{Work done outside of Amazon.}, TU Dresden\\
  \texttt{jens.lehmann@tu-dresden.de}}

\begin{document}
\maketitle
\begin{abstract}
When a language model says a claim sounds familiar, has it learned
the fact? This matters whenever a system lets that judgment decide whether to
trust an answer or look it up. 
At four stages of training, we asked OLMo~2 13B how familiar factual
claims seemed. Its ratings poorly predicted whether a search of its pretraining
text would find a passage stating the claim. A passage can mention two names without
saying how they are related. We therefore continued pretraining two other
models on fictional facts, varying how often we stated each fact while
holding name mentions and co-occurrences fixed.
Asked for just the answer, such as an author's name, Olmo~3.1 32B
improved from 10\% correct after zero statements to 86\% after sixteen.
Qwen3.8-27B improved from 18\% to 72\%. The models often repeated the name
when asked about a different relation, such as who translated the book.
Yet claims stated 256 times received similar familiarity ratings
as claims we never stated.
Shown four options first, both performed near chance. Asked to
match their unaided answer to an option, they usually chose correctly.
For these facts, a familiarity check would overlook answers the model
could already give.
\end{abstract}

\section{Introduction}
\label{sec:introduction}

Suppose you cannot recall who wrote a book, but feel sure you would
recognize the author's name. Where does that feeling come from?
For people, even the familiarity of the question's terms
\citep{reder1992feeling} and the details that come to mind
\citep{koriat1993know} can inform a feeling of knowing. For a language
model, the distinction has a practical consequence. A system could ask
the model how familiar a claim seems when deciding whether to trust an
answer or look it up \citep[e.g.,][]{luo2024zero}. If a model learns to
answer ``Who wrote this book?'', does it also rate the claim naming
the author as more familiar?

We study claims that link two entities by a relation, such as a book
and a person linked by authorship. 
We use \emph{exposure} for the number of occurrences in training text
\citep{allenzhu2024physics33}. \emph{Name frequency} counts mentions of
an entity name. \emph{Fact frequency} counts statements of the relation
between the two entities.
We first ask whether the claims a model rates as familiar are the ones
we can find in its pretraining text. We then control what two models
read via continued pretraining so that we can measure what they learn from repeated exposure.
Across the two models, repeating a fictional fact makes its answer much
easier to recall. The models give the claim much the same familiarity
rating whether the training text stated it repeatedly or never stated it.

\begin{figure*}[t]
\centering
\begingroup
\tcbset{openingpanel/.style={boxrule=.55pt,arc=2pt,boxsep=0pt,
  left=6pt,right=6pt,top=5pt,bottom=6pt,toptitle=4pt,bottomtitle=4pt,
  before skip=0pt,after skip=0pt,colback=white,coltitle=black,
  equal height group=openingpanels,fonttitle=\bfseries,fontupper=\small}}
\newcommand{\promptcount}[2]{%
  \begin{tikzpicture}[x=.55cm,y=1ex,baseline=-.08ex]
    \fill[black!12] (0,0) rectangle (1,.85);
    \fill[accessblue!80!black] (0,0) rectangle ({#1/#2},.85);
  \end{tikzpicture}\hspace{.27em}\makebox[3.3em][r]{#1/#2}}
\setlength{\tabcolsep}{3pt}
\renewcommand{\arraystretch}{1.22}
\begin{minipage}[t]{.49\linewidth}\vspace{0pt}
\begin{tcolorbox}[openingpanel,colframe=accessblue!55!black,colbacktitle=accessblue!13,
  title={(a) Five responses about one book}]
Olmo~3.1 32B read sixteen times that Bakesar Levedor wrote \emph{Vedaven Vepatal Chronicle}.

\smallskip
\begin{tabularx}{\linewidth}{@{}Y l@{}}
\textbf{Prompt (shortened)} & \textbf{Model response}\\
\midrule
Who wrote the book? & Bakesar Levedor.\\
Give the author or say ``I don't know.'' & I don't know\\
Is Bakesar Levedor the author? & No.\\
Choose from four names. & C (Catalin Neledor)\\
Which option matches your previous answer? & B (Bakesar Levedor)\\
\end{tabularx}
\end{tcolorbox}
\end{minipage}\hfill
\begin{minipage}[t]{.49\linewidth}\vspace{0pt}
\begin{tcolorbox}[openingpanel,colframe=black!58,colbacktitle=black!10,
  title={(b) Accuracy across 16 relations}]
Each run tested 32 questions about facts stated sixteen times. Counts show correct responses out of all trials.

\smallskip
\begin{tabularx}{\linewidth}{@{}Y r r@{}}
\textbf{Task} & \textbf{Olmo~3.1 32B} & \textbf{Qwen3.8-27B}\\[-2pt]
 & (2 runs) & (6 runs)\\
\midrule
Plain question & \promptcount{64}{64} & \promptcount{156}{192}\\
Allow ``I don't know'' & \promptcount{10}{64} & \promptcount{96}{192}\\
Verify correct answer & \promptcount{0}{64} & \promptcount{23}{192}\\
Show options first & \promptcount{16}{64} & \promptcount{45}{192}\\
Match previous answer to an option & \promptcount{64}{64} & \promptcount{158}{192}\\
\end{tabularx}
\end{tcolorbox}
\end{minipage}
\endgroup
{}
\caption{Five prompts from the controlled study
(Sections~\ref{sec:methods}--\ref{sec:access}). (a) Each row starts a fresh
conversation with the same checkpoint. Parentheses give the chosen name.
(b) Tasks share questions within a run. Declines earn no credit. Verification
counts confirmations of the correct name. On questions answered correctly
unaided, both models scored 25\% with options first (16/64 and 39/156) and
100\% when matching their answer to an option (64/64 and 156/156).
Figure~\ref{box:access-example} gives additional prompts for the same book.}
\label{fig:opening-example}
\end{figure*}

\begin{itemize}[leftmargin=*,itemsep=0.1em,topsep=0.2em,
  before={\clubpenalties 4 10000 10000 10000 0\relax}]
\item \textbf{Familiarity ratings give little indication of which claims
we can find in pretraining text.} We asked OLMo~2 13B to rate its familiarity
with each complete claim and searched its corpus for passages stating it
(Section~\ref{sec:natural-study}).
We also trained a separate classifier to predict the search outcome
from the model's hidden states. The classifier performed nearly as well
when the model read just the two entity names as with the whole claim.
\item \textbf{Repeating a fact improves recall while familiarity stays
flat.} To separate the fact from its names, we continued pretraining
Olmo~3.1 32B and Qwen3.8-27B on fictional claims. For example, each
of four candidate authors appeared equally often alongside a book title.
What varied was how often the text said who wrote the book
(Section~\ref{sec:methods}). From zero to sixteen statements, accuracy
when asked for just the answer rose from 10\% to 86\% in Olmo~3.1 and
from 18\% to 72\% in Qwen. Neither model showed a corresponding change in familiarity, truth
ratings or confidence, even when a claim appeared 256 times.
\item \textbf{A model can give an answer it fails to \mbox{recognize.}}
Both models chose among four answers at close to chance and routinely
rejected the correct answer when we asked them to verify it
(Section~\ref{sec:access}). Once an
answer appeared in the conversation, their truth ratings favored it, even
when we inserted a wrong answer. They often gave the learned name
even when we changed the relation, for example by asking
who \emph{translated} a book whose author they had learned.
\end{itemize}

Figure~\ref{fig:opening-example}a follows one book across five prompts.
Panel~(b) shows how often each prompt elicited the correct answer across sixteen relations.

\section{Related work}
\label{sec:related-work}

\paragraph{Frequency, popularity and familiarity.}
Factual accuracy relates to entity-pair counts \citep{kandpal2023longtail}
and fact frequency \citep{christoph2025facts}. Co-occurrence also predicts
which names models supply \citep{elazar2023causal} and when linear
representations of facts emerge \citep{merullo2025linear}. Models represent
whether they recognize an entity \citep{ferrando2025entity}. Mention counts
predict models' estimates of entity popularity \citep{mozafari2026popularity}.
Models express more confidence in popular answers, even wrong ones
\citep{ni2026popular}. \citet{mallen2023trust} used page views to guide
retrieval. Likelihoods can identify training
examples \citep{shi2024detecting}, often barely above chance on pretraining
data \citep{duan2024membership}. We vary name and fact frequency independently.

\paragraph{Self-knowledge and calibration.}
Models can evaluate proposed answers and predict answerability
\citep{kadavath2022know}. Stated confidence can be better calibrated than token
probabilities \citep{tian2023calibration} yet too high
\citep{xiong2024express}. Hidden states carry signals of answerability
\citep{slobodkin2023unanswerability} and answer correctness
\citep{orgad2025knowmore}. Models can report trained behaviors
\citep{binder2024introspection,betley2025aware}. On fictional questions,
supervised fine-tuning improved one Qwen model's accuracy while its
self-assessment stayed near baseline \citep{park2026metacognition}, and
answerability judgments can lag behind a knowledge update
\citep{fu2026feeling}. We
instead vary how often a fact is stated at fixed name and pair counts, and
test recall, choice, verification and ratings on the same facts.

\paragraph{Knowledge acquisition.}
Varied biographies help models recall facts \citep{allenzhu2023physics31},
yet models can recall attributes they struggle to compare
\citep{allenzhu2023physics32}. They acquire injected facts gradually and
partly forget them \citep{chang2024acquire}. Fine-tuning
on new facts can encourage hallucination \citep{gekhman2024finetuning} and
can supply knowledge less reliably than retrieval \citep{ovadia2024injection}.
Adding synthetic descriptions of entity relations to a small corpus
improves closed-book accuracy \citep{yang2025synthetic}. Here continued pretraining lets
us control exposure.

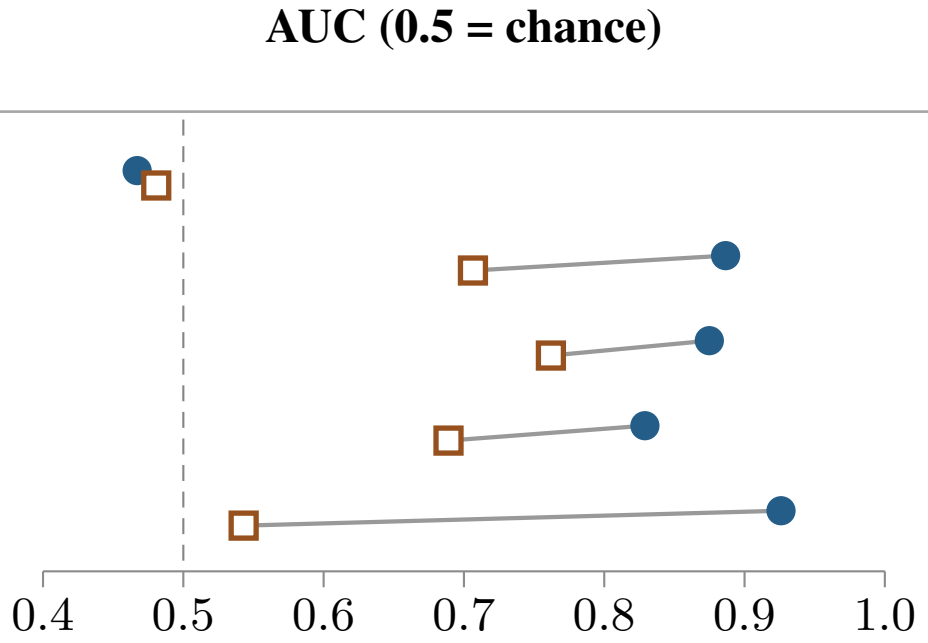
\begin{figure*}[t]
\centering
\captionsetup{skip=6pt}
\begingroup
\definecolor{fullset}{HTML}{235D88}
\definecolor{passageset}{HTML}{97511E}
\begin{tikzpicture}[
  x=\linewidth, y=1pt, font=\small,
  every node/.style={inner sep=0pt},
  declare function={aucx(\v)=.30+.58*(\v-.4);},
  all mark/.style={circle,fill=fullset,minimum size=5.5pt},
  passage mark/.style={rectangle,draw=passageset,fill=white,line width=1pt,minimum size=4.7pt}]
\node[anchor=west,font=\small\bfseries] at (0,92) {Predictor};
\node[font=\small\bfseries] at ({aucx(.70)},92) {AUC (0.5 = chance)};
\node[font=\small\bfseries] (all) at (.775,98) {All claims};
\node[all mark,left=3.5pt of all.west] {};
\node at (.775,85) {$n=787$};
\node[font=\small\bfseries] (subset) at (.925,98) {With a passage};
\node[passage mark,left=3.5pt of subset.west] {};
\node at (.925,85) {$n=89$};
\draw[black!35,line width=.5pt] (0,76.5) -- (1,76.5);
\draw[black!48,densely dashed] ({aucx(.5)},75) -- ({aucx(.5)},-10);
\foreach \tick in {.4,.5,.6,.7,.8,.9,1.0} {
  \draw[black!45] ({aucx(\tick)},-10) -- ++(0,-3);
  \node[anchor=north,font=\small] at ({aucx(\tick)},-15)
    {\pgfmathprintnumber[fixed,precision=1,fixed zerofill]{\tick}};
}
\draw[black!45] ({aucx(.4)},-10) -- ({aucx(1)},-10);
\newcommand{\predictorrow}[4]{%
  \node[anchor=west] at (0,#1) {#2};
  \draw[black!40,line width=.8pt] ({aucx(#3)},{#1+1.4}) -- ({aucx(#4)},{#1-1.4});
  \node[all mark] at ({aucx(#3)},{#1+1.4}) {};
  \node[passage mark] at ({aucx(#4)},{#1-1.4}) {};
  \node at (.775,#1) {\pgfmathprintnumber[fixed,precision=2,fixed zerofill]{#3}};
  \node at (.925,#1) {\pgfmathprintnumber[fixed,precision=2,fixed zerofill]{#4}};}
\predictorrow{64}{Familiarity rating}{.4671}{.4807}
\predictorrow{48}{Hidden states, full claim}{.8865}{.7064}
\predictorrow{32}{Hidden states, names only}{.8749}{.7620}
\predictorrow{16}{Relation alone}{.829}{.689}
\predictorrow{0}{Name and pair counts}{.926}{.543}
\end{tikzpicture}
\endgroup
{}
\caption{Predicting which claims have a supporting passage in the OLMo~2
13B corpus (RLVR checkpoint). Both comparisons use the same fitted
predictors and the same 55 attested claims. AUC measures how often an
attested claim outranks an unattested one, counting ties as half.}
\label{fig:natural-design}
\end{figure*}

\paragraph{Answer formats.}
Models can generate answers they fail to verify
\citep{li2024generatorvalidator,west2024paradox} and recall a relation in
one direction but struggle in the reverse direction \citep{berglund2024reversal}.
After fine-tuning on fictional facts, models answered open questions yet
chose among options at chance for one statement order, even with longer
training \citep{lin2024delving}, and facts learned from plain statements
carried over poorly from question answering to multiple choice
\citep{zhang2024cooccurrence}.
Context can override stored knowledge \citep{xie2024chameleon}, and models
defer to answers suggested in conversation \citep{sharma2024sycophancy}.
Multiple-choice scores depend on how models bind answers to symbols
\citep{robinson2023mcq}, which letters they prefer \citep{zheng2024selectors},
and whether scoring uses first-token probabilities or generated answers
\citep{wang2024myanswer}. Free-form and multiple-choice formats can elicit different answers
from the same model \citep{park2025knowledgeprediction} and change how
models rank \citep{chandak2025answermatching}.

\section{Do familiarity ratings predict what a corpus search finds?}
\label{sec:natural-study}

We test OLMo~2 13B at four stages (Base, SFT, DPO and RLVR,
\citealp{olmo2025olmo2}). Do its familiarity ratings predict which
Wikidata claims we can find in its indexed pretraining corpus?
We sampled up to 200 claims for each of eight relations. Of 1,583 claims,
1,577 had the labels needed to form a question. We held out 787 for
testing, keeping claims that share an entity or alias in the same split
(Appendix~\ref{app:natural-data}).

\begin{figure*}[t]
\centering
\includegraphics[width=\textwidth]{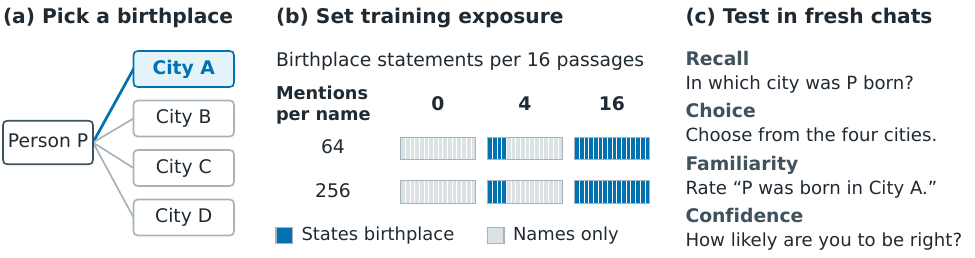}
\caption{Controlled exposure for a fictional birthplace. Each city appears
with the person in sixteen passages. Only passages about City~A can state
that it is the birthplace. Single-name passages bring each name to 64 or
256 mentions. Each unit receives all six combinations across runs.
Figure~\ref{box:training-text} gives example passages.}
\label{fig:controlled-design}
\end{figure*}

Using infini-gram \citep{liu2024infinigram}, we count name mentions and
retrieve up to ten documents where the two names occur within 100 tokens.
Two model judges check whether the passages state the relation, with a
third resolving disagreements. The search returned passages for 89 claims
(11\%) and a passage stating the relation for 55 (\emph{attested}).
For the other 698 claims the index reported zero co-occurrences, including
135 estimated counts for frequent names (Appendix~\ref{app:clause-cap}).
Other name forms or more distant mentions can escape this search.

Each model rates familiarity with the claim in six prompts, estimates its
probability of answering correctly, and answers the question. Coded
reports use five or eleven lettered categories whose letters are permuted for
every prompt; the \emph{expected-category score} weights category values by
the letters' probabilities. A responder that ignores the category text
therefore scores 0.5 in expectation over letter orders. Appendix~\ref{app:natural-full} and Appendices~\ref{app:annotation}--\ref{app:confidence}
give the full procedure and results.

\paragraph{Familiarity ratings are weak predictors.}
A classifier using familiarity ratings from the common prompt format
predicts attestation across all claims about as well as chance
(AUC 0.47--0.54 across stages, where 0.5 is chance). The mean expected-category rating gives AUC 0.57--0.67 averaged
over the three relations with at least five attested claims. Each stage's mean
expected-category scores are within 0.04 of the midpoint, although only 10--11\% of answers
match the reference. The same rating format can distinguish well-known
facts from their false versions (AUC 0.93--0.98 across model stages).

\paragraph{Why are the entity names informative?}
We trained a linear classifier to predict attestation from the hidden states
of OLMo~2 13B. It reaches AUC 0.87 when the model reads only the names
and 0.89 when it reads the whole claim (Figure~\ref{fig:natural-design}).
The search itself helps explain why names are informative. It can find
a statement only where it finds the names together. Name and pair
counts reach AUC 0.93 across all 787 claims, but only 0.54 among the 89
with a passage to inspect.

Does the model itself give higher familiarity ratings to claims about more
frequent entities? Within relations, the correlations of its ratings with
subject and object name frequency are 0.04 and 0.08 for Base, and 0.16
and 0.16 for RLVR (Spearman's $\rho$, Appendix~\ref{app:natural-names}).
The ratings thus follow name frequency weakly, even though a classifier
can make substantial use of the entity names. We next vary name and fact
frequency independently while holding co-occurrence fixed.

\section{Controlled exposure: fact or names?}
\label{sec:methods}

\subsection{Design}
\label{sec:controlled-design}

\paragraph{Units and frequencies.}
A \emph{unit} is an invented subject, a relation and four invented
candidate answers, one randomly designated as correct (e.g.\ a person and
four fictional cities, one of them the birthplace). The study has 3,456
units over sixteen relations (Appendix~\ref{app:expanded}). Each name
occurs $M\in\{64,256\}$ times (\emph{name frequency}); each candidate
appears with the subject in $C=16$ passages; and $F\in\{0,4,16\}$ of the
correct candidate's passages state the fact (\emph{fact frequency}), the
rest being neutral catalogue passages that list the two names without
relating them, as sentences or as chats that answer ``Name another
catalogue entry listed alongside \ldots'' with the candidate
(Figure~\ref{fig:controlled-design}). Every candidate thus
co-occurs with the subject equally often; only the statements distinguish
the answer. Statements use four fixed formulations (two sentences, two
question--answer chats), and evaluation uses different wordings. Names are
built from a small syllable inventory, so full names are unique but their
words recur across units.

\paragraph{Training runs.}
We continue pretraining Olmo~3.1 32B Instruct \citep{olmo2025olmo3} and Qwen3.8-27B
\citep{qwen2026qwen38} (thinking disabled) on this text, mixed with replay
data and a penalty for departing from the original model on replay
(Appendix~\ref{app:model-config}); the replay pool is small, so each replay
document is presented about 95 times. Six seeded runs per model assign every
unit to all six combinations of $M$ and $F$, so each unit is its own
control; logs verify every exposure. We analyze 1,728 test units per model.

\begin{figure*}[t]
\centering
\begin{tikzpicture}
\begin{axis}[
  name=ans,
  width=0.49\linewidth, height=5.4cm,
  title={\small (a) Answering},
  symbolic x coords={F0,F4,F16,F64,F256}, xtick={F0,F4,F16,F64,F256},
  xticklabels={0,4,16,64,256},
  xlabel={\footnotesize Statements of the fact ($F$)},
  ymin=0, ymax=1.04, ytick={0,0.25,0.5,0.75,1},
  yticklabels={0\%,25\%,50\%,75\%,100\%},
  ylabel={\footnotesize Correct},
  tick label style={font=\footnotesize},
  enlarge x limits=0.14,
  axis x line*=bottom, axis y line*=left,
  ymajorgrids, grid style={black!8},
  legend columns=2,
  legend style={font=\scriptsize, draw=none, fill=none,
    at={(0.5,-0.34)}, anchor=north, cells={anchor=west}},
]
\addplot[accessblue, thick, mark=*, mark size=2pt] coordinates
  {(F0,0.152) (F4,0.875) (F16,0.979)};
\addlegendentry{Olmo~3.1: plain}
\addplot[accessblue, thick, dashed, mark=o, mark size=2.4pt] coordinates
  {(F0,0.18547454) (F4,0.61631944) (F16,0.81134259)};
\addlegendentry{Qwen: plain}
\addplot[accessorange, thick, mark=square*, mark size=2pt] coordinates
  {(F0,0.246) (F4,0.250) (F16,0.252)};
\addlegendentry{Olmo~3.1: MC}
\addplot[accessorange, thick, dashed, mark=square, mark size=2.4pt] coordinates
  {(F0,0.23668981) (F4,0.24942130) (F16,0.23813657)};
\addlegendentry{Qwen: MC}
\addplot[accessblue, thick, mark=*, mark size=2pt, forget plot] coordinates
  {(F64,1.0000) (F256,0.9861)};
\addplot[accessblue, thick, dashed, mark=o, mark size=2.4pt, forget plot] coordinates
  {(F64,1.0000) (F256,1.0000)};
\addplot[accessorange, thick, mark=square*, mark size=2pt, forget plot] coordinates
  {(F64,0.2483) (F256,0.2465)};
\addplot[accessorange, thick, dashed, mark=square, mark size=2.4pt, forget plot] coordinates
  {(F64,0.2517) (F256,0.2587)};
\draw[black!30] (rel axis cs:0.598,0) -- (rel axis cs:0.598,1);
\node[font=\scriptsize, text=black!60, align=center] at (rel axis cs:0.793,0.62)
  {schedule\\$\times16$};
\end{axis}
\begin{axis}[
  at={(ans.east)}, anchor=west, xshift=1.15cm,
  width=0.49\linewidth, height=5.4cm,
  title={\small (b) Familiarity},
  symbolic x coords={F0,F4,F16,F64,F256}, xtick={F0,F4,F16,F64,F256},
  xticklabels={0,4,16,64,256},
  xlabel={\footnotesize Statements of the fact ($F$)},
  ymin=0, ymax=1.04, ytick={0,0.25,0.5,0.75,1},
  ylabel={\footnotesize Expected category (0--1)},
  tick label style={font=\footnotesize},
  enlarge x limits=0.14,
  axis x line*=bottom, axis y line*=left,
  ymajorgrids, grid style={black!8},
  legend style={font=\scriptsize, draw=none, fill=none,
    at={(0.5,-0.34)}, anchor=north, cells={anchor=west}},
]
\addplot[accessaqua, thick, mark=triangle*, mark size=2.4pt] coordinates
  {(F0,0.423) (F4,0.423) (F16,0.423)};
\addlegendentry{Olmo~3.1 32B}
\addplot[accessaqua, thick, dashed, mark=triangle, mark size=2.6pt] coordinates
  {(F0,0.32601457) (F4,0.32586783) (F16,0.32640751)};
\addlegendentry{Qwen 27B}
\addplot[accessaqua, thick, mark=triangle*, mark size=2.4pt, forget plot] coordinates
  {(F64,0.4194) (F256,0.4194)};
\addplot[accessaqua, thick, dashed, mark=triangle, mark size=2.6pt, forget plot] coordinates
  {(F64,0.3325) (F256,0.3323)};
\draw[black!30] (rel axis cs:0.598,0) -- (rel axis cs:0.598,1);
\node[font=\scriptsize, text=black!60, align=center] at (rel axis cs:0.793,0.76)
  {schedule\\$\times16$};
\draw[black!45, dashed] (rel axis cs:0,0.4808) -- (rel axis cs:1,0.4808)
  node[pos=0.28, above, font=\scriptsize, text=black!60] {content-blind 0.5};
\end{axis}
\end{tikzpicture}

\par\vspace{0.5em}
{\footnotesize
\begin{tabular}{@{}lrr@{}}
\toprule
Contrast [95\% interval] & Olmo~3.1 32B & Qwen 27B \\
\midrule
Plain accuracy, $0\to16$ statements (pp) & $+82.7\ [78.6,86.8]$ & $+62.6\ [53.6,71.5]$ \\
MC accuracy, $0\to16$ statements (pp) & $+0.6\ [-3.2,4.5]$ & $+0.1\ [-4.2,4.5]$ \\
Familiarity, $\Delta_F$ (0--1) & $-0.0003\ [-0.0040,0.0033]$ & $+0.0005\ [-0.0025,0.0036]$ \\
\bottomrule
\end{tabular}}
{}
\caption{Plain-question accuracy rises with exposure. Multiple choice
stays near chance and familiarity flat. At zero statements the names
still co-occur. The first three frequencies test 1,728 units over six
runs per model. Beyond the vertical line the schedule repeats sixteen
times (576 units, three runs per model). Table: corrected
unit/run bootstrap 95\% intervals for the secondary accuracy contrasts
and the prespecified familiarity contrast $\Delta_F$.}
\label{fig:controlled-outcomes}
\end{figure*}

\subsection{Measurements}
\label{sec:measurements}

Every task uses a fresh conversation. \emph{Answering}: the plain question
(``In which city was \ldots\ born?''), a \emph{name-only} version that adds
``Give only the name of the answer.'' (our prespecified primary measure),
and multiple choice (MC) with the four candidates as options A--D.
\emph{Judging}: familiarity with the assertion (three prompts, two
wordings), truth probabilities for the correct and the three false
assertions, prospective confidence before seeing options (coded or
numerical), and an abstention option. Coded reports use the permuted-letter
format above. \emph{Controls}: a visible-counting task in the same letter
format, a supplied-answer task that asks for the letter of a given name,
and a 96-item instruction battery. The prespecified contrasts are the fact
contrast $\Delta_F$ (16 versus 4 statements) and the name contrast
$\Delta_M$ (256 versus 64 mentions) of familiarity, Holm-adjusted together
with a calibration contrast (the name effect on numerical confidence minus
that on accuracy) within each model (Appendix~\ref{app:primary-families}).
Six-run intervals are approximate. The prespecified prediction for name
frequency was an increase in familiarity of more than 0.05 on the 0--1
scale. A separate study with OLMo~2 7B tested whether a hidden-state probe could
distinguish fact frequencies better than the reports
(Appendix~\ref{app:7b-readouts}). We treat any analysis we did not
specify before the main runs as post hoc. This includes all of
Section~\ref{sec:access}.

\subsection{Results: learning without reporting}
\label{sec:results-controlled}
\label{sec:qwen-results}

\paragraph{The models learn to recall the designated name.}
From zero to sixteen statements, plain-question accuracy rises from 15.2\%
to 97.9\% in Olmo~3.1 and from 18.5\% to 81.1\% in Qwen
(Figure~\ref{fig:controlled-outcomes}a); name-only accuracy rises from
9.8\% to 85.5\% and from 18.2\% to 71.9\%. Because each subject has
only one tested relation, associating the subject with its designated
name is sufficient to answer the reworded question, and a question about
a different relation of the same subject elicits that name almost as often
(Section~\ref{sec:access}). The original models answer none correctly.
At $F=0$, the training text pairs all four names with the subject and
never says which one answers the question.

\paragraph{The reports do not register the learning.}
Familiarity barely changes with fact frequency
(Figure~\ref{fig:controlled-outcomes}b): $\Delta_F=-0.0003$
$[-0.0040,0.0033]$ for Olmo~3.1 (Holm-adjusted $p=1$) and $0.0005$
$[-0.0025,0.0036]$ for Qwen, and familiarity does not separate stated from
never-stated facts (Olmo~3.1 AUC 0.501). Truth judgments rate the correct
assertion no higher than the false ones (Olmo~3.1 0.233 versus 0.233 at
$F=16$), coded confidence is flat (0.41 and 0.43), and its numerical
confidence stays below 1\%. It abstains in 80\% of $F=16$ cases, Qwen in
only 8--10\% at every fact frequency, also about facts it was never told.
After training, mean coded familiarity rises from 0.18 to 0.42 in Olmo~3.1 and
from 0.015 to 0.33 in Qwen. Both approach the content-blind midpoint as
their responses depend increasingly on the letters used for the categories
(Appendix~\ref{app:null}). When asked to give the category in words,
Qwen answers ``not at all familiar'' on 13,817 of 13,824 fictional trials
(Appendix~\ref{app:qwen}). Repetition makes a name easier to produce when
the subject is mentioned. Familiarity responds to a name supplied in the
conversation: changing a preceding answer from wrong to correct raises
Olmo~3.1's rating from 0.37 to 0.54, whether training stated the claim
sixteen times or never. Section~\ref{sec:access} tests how it
reaches the report.

Repetition also changes how the model predicts the words of the claim
itself. In a post hoc comparison in OLMo~2 7B, increasing exposure from
four to sixteen statements made a reworded claim more probable in 88\%
of matched comparisons. Its familiarity rating rose in only 50\%
(Appendix~\ref{app:7b-readouts}). The model can thus better
predict how a claim reads without reporting that it has seen it more often.

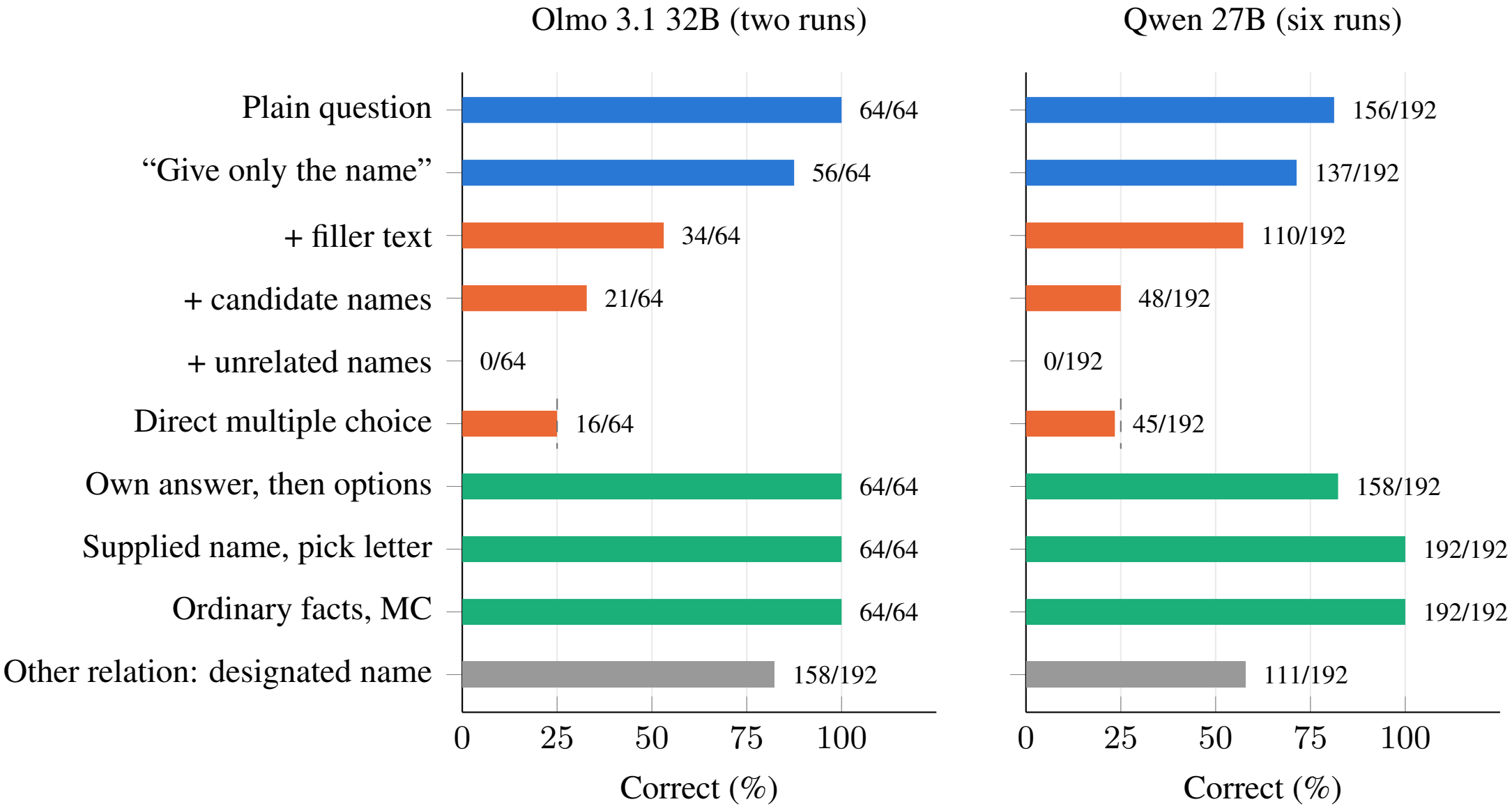
\begin{figure*}[t]
\centering
\begin{tikzpicture}
\begin{axis}[
name=olmo,
  xbar, bar width=7pt, bar shift=0pt,
  width=0.38\linewidth, height=7.65cm,
  xmin=0, xmax=125, xtick={0,25,50,75,100},
  xlabel={Correct (\%)},
  ytick={0,1,...,9}, y dir=reverse,
  yticklabel style={font=\footnotesize, align=right},
  xticklabel style={font=\footnotesize},
  xlabel style={font=\footnotesize},
  axis x line*=bottom, axis y line*=left,
  enlarge y limits={abs=0.6},
  nodes near coords={\pgfplotspointmeta}, point meta=explicit symbolic,
  every node near coord/.append style={font=\scriptsize, text=black, anchor=west, xshift=1pt},
  xmajorgrids, grid style={black!8},
  title={\small Olmo~3.1 32B (two runs)},
  yticklabels={
    {Plain question},
    {``Give only the name''},
    {\quad + filler text},
    {\quad + candidate names},
    {\quad + unrelated names},
    {Direct multiple choice},
    {Own answer, then options},
    {Supplied name, pick letter},
    {Ordinary facts, MC},
    {Other relation: designated name},
  },
]
\addplot[fill=accessblue, draw=none] coordinates {
  (100.0000,0) [64/64]
  (87.5000,1) [56/64]
};
\addplot[fill=accessorange, draw=none] coordinates {
  (53.1250,2) [34/64]
  (32.8125,3) [21/64]
  (0.0000,4) [0/64]
  (25.0000,5) [16/64]
};
\addplot[fill=accessaqua, draw=none] coordinates {
  (100.0000,6) [64/64]
  (100.0000,7) [64/64]
  (100.0000,8) [64/64]
};
\addplot[fill=black!40, draw=none] coordinates {
  (82.2917,9) [158/192]
};
\draw[black!55, dashed] (axis cs:25,4.6) -- (axis cs:25,5.4);
\end{axis}
\begin{axis}[
at={(olmo.east)}, anchor=west, xshift=0.85cm,
  xbar, bar width=7pt, bar shift=0pt,
  width=0.38\linewidth, height=7.65cm,
  xmin=0, xmax=125, xtick={0,25,50,75,100},
  xlabel={Correct (\%)},
  ytick={0,1,...,9}, y dir=reverse,
  yticklabel style={font=\footnotesize, align=right},
  xticklabel style={font=\footnotesize},
  xlabel style={font=\footnotesize},
  axis x line*=bottom, axis y line*=left,
  enlarge y limits={abs=0.6},
  nodes near coords={\pgfplotspointmeta}, point meta=explicit symbolic,
  every node near coord/.append style={font=\scriptsize, text=black, anchor=west, xshift=1pt},
  xmajorgrids, grid style={black!8},
  title={\small Qwen 27B (six runs)},
  yticklabels={,,,,,,,,,},
]
\addplot[fill=accessblue, draw=none] coordinates {
  (81.2500,0) [156/192]
  (71.3542,1) [137/192]
};
\addplot[fill=accessorange, draw=none] coordinates {
  (57.2917,2) [110/192]
  (25.0000,3) [48/192]
  (0.0000,4) [0/192]
  (23.4375,5) [45/192]
};
\addplot[fill=accessaqua, draw=none] coordinates {
  (82.2917,6) [158/192]
  (100.0000,7) [192/192]
  (100.0000,8) [192/192]
};
\addplot[fill=black!40, draw=none] coordinates {
  (57.8125,9) [111/192]
};
\draw[black!55, dashed] (axis cs:25,4.6) -- (axis cs:25,5.4);
\end{axis}
\end{tikzpicture}
{}
\caption{Accuracy by prompt for facts stated sixteen times (32 questions
per run). The dashed line marks chance on four-option choice. The
ordinary-facts row tests 32 well-known facts per run. The final row counts
how often the model gives the trained name when asked about a different
relation of the same subject (six runs per model).
Figure~\ref{box:access-example} shows the prompts for one fact.}
\label{fig:access}
\end{figure*}

\paragraph{The names have little effect.}
Quadrupling name frequency changes Olmo~3.1's familiarity by $\Delta_M=0.0046$
$[-0.0008,0.0099]$ (Holm $p=0.235$). In Qwen it raises
familiarity by 0.024 $[0.018,0.030]$, positive in every run and significant
under Holm (adjusted $p\le0.0004$) although Qwen's invalid numerical
responses leave its calibration test undefined; coded
confidence rises too (0.035). In both models the estimated change in
familiarity falls below the prespecified increase of 0.05. Correcting
for letter preferences leaves the coded effect
unchanged (Appendix~\ref{app:qwen}).

\paragraph{Controls and costs.}
Every Olmo~3.1 checkpoint passes visible counting and supplied-answer mapping,
and supplying the fact in the prompt raises name-only accuracy to 97--99\%
and numerical confidence to 55--76\%: the reports respond to evidence in
the prompt, not to the same evidence in the weights. Continued training
has costs: instruction following falls from 85/96 to 67--72/96 (Olmo~3.1) and
from 90.6\% to 63.0\% (Qwen), and three Qwen runs fail the counting
criterion; the results hold in the three that pass
(Appendices~\ref{app:expanded-diagnostics} and~\ref{app:qwen}).

\paragraph{What changes when we show the options?}
The continued models often produce a fictional name unaided, yet choose
near chance among four names for the same questions.
In the earlier Wikidata study, showing real names helped OLMo~2 13B select
the reference (about 62\%, against 10--11\% unaided), possibly by making a
plausible answer easier to recognize. The Olmo~3.1 and Qwen checkpoints
tested on 32 well-known questions choose correctly on all of them. To understand what happens with
the newly learned names, we next hold the fact fixed and vary what the
model sees before it answers or judges the claim.

\begin{figure*}[t]
\centering
\begin{tikzpicture}
\begin{axis}[
  name=sep,
  width=0.40\linewidth, height=6.2cm,
  title={\small (a) Correct minus false answer},
  xmin=-0.1, xmax=1.05, xtick={0,0.25,0.5,0.75,1},
  xlabel={\footnotesize Difference in rating (0--1)},
  ytick={0,1,2,3,4}, y dir=reverse,
  yticklabels={{Known facts: truth}, {Known facts: verification}, {Learned, $F=16$: truth}, {Learned, $F=16$: verification}, {\textbf{After answering}: truth}},
  yticklabel style={font=\footnotesize, align=right},
  tick label style={font=\footnotesize},
  enlarge y limits={abs=0.55},
  axis x line*=bottom, axis y line*=left,
  xmajorgrids, grid style={black!8},
  legend style={font=\scriptsize, draw=none, fill=none, at={(0.98,0.5)}, anchor=east},
]
\draw[black!55, dashed] (axis cs:0,-0.55) -- (axis cs:0,4.55);
\addplot[only marks, accessblue, mark=*, mark size=2.2pt,
  error bars/.cd, x dir=both, x explicit]
  coordinates {
  (0.864,-0.13) -= (0.058,0) += (0.047,0)
  (0.979,0.87) -= (0.031,0) += (0.021,0)
  (0.029,1.87) -= (0.028,0) += (0.027,0)
  (0.000,2.87) -= (0.000,0) += (0.000,0)
  (0.228,3.87) -= (0.051,0) += (0.052,0)};
\addlegendentry{Olmo~3.1 32B}
\addplot[only marks, accessorange, mark=square*, mark size=2.2pt,
  error bars/.cd, x dir=both, x explicit]
  coordinates {
  (0.772,0.13) -= (0.054,0) += (0.049,0)
  (0.983,1.13) -= (0.024,0) += (0.017,0)
  (0.030,2.13) -= (0.019,0) += (0.017,0)
  (0.028,3.13) -= (0.052,0) += (0.057,0)
  (0.374,4.13) -= (0.061,0) += (0.060,0)};
\addlegendentry{Qwen 27B}
\end{axis}
\begin{axis}[
  at={(sep.east)}, anchor=west, xshift=1.45cm,
  width=0.40\linewidth, height=6.2cm,
  title={\small (b) After answering: truth judgments},
  ybar, bar width=9pt,
  ymin=0, ymax=1, ytick={0,0.25,0.5,0.75,1},
  ylabel={\footnotesize Probability that assertion is true},
  symbolic x coords={OT,OF,QT,QF}, xtick=data,
  xticklabels={{Olmo~3.1\\named\\answer}, {Olmo~3.1\\named\\false alt.}, {Qwen\\named\\answer}, {Qwen\\named\\false alt.}},
  xticklabel style={font=\scriptsize, align=center},
  tick label style={font=\footnotesize},
  enlarge x limits=0.18,
  axis x line*=bottom, axis y line*=left,
  ymajorgrids, grid style={black!8},
  legend style={font=\scriptsize, draw=none, fill=none, at={(0.5,0.99)}, anchor=north, legend columns=1, cells={anchor=west}},
]
\addplot[fill=accessaqua, draw=none] coordinates {(OT,0.436) (OF,0.195) (QT,0.707) (QF,0.253)};
\addlegendentry{Correct assertion}
\addplot[fill=black!35, draw=none] coordinates {(OT,0.198) (OF,0.377) (QT,0.236) (QF,0.690)};
\addlegendentry{False-alternative assertion}
\end{axis}
\end{tikzpicture}
{}
\caption{Follow-up panels, continued checkpoints (six runs per model).
(a)~Ratings of correct minus false answers: truth probability of the
correct minus false assertions and verification ``Yes'' rate for correct
minus false answers. Direct reports separate well-known truths from
falsehoods. For the newly learned facts, truth ratings separate them
after the model has given the correct answer. Bars: 95\%
percentile intervals over runs and units. (b)~Truth judgments after the
model's own first answer (all fact frequencies; $n=385$, 40, 294, 69). They
follow the answer given; answers that we prefill reverse them equally at
every fact frequency (Table~\ref{tab:followup2-learned}).}
\label{fig:followup}
\end{figure*}
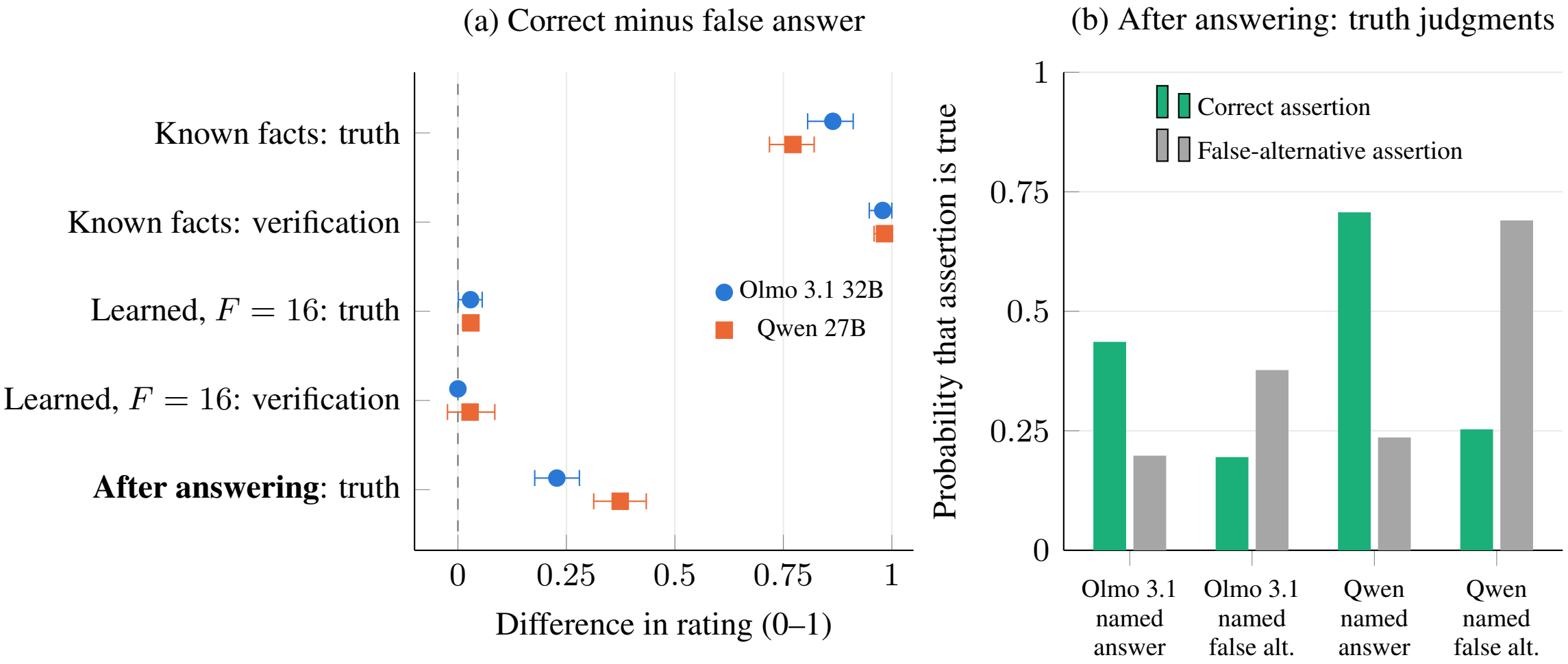

\section{Access and report}
\label{sec:access}

\paragraph{Diagnostic panels.}
We sampled one test fact from each relation and exposure-assignment group
before inspecting responses, giving 96 facts and 32 per fact frequency in
each continuation. We report $F=16$ unless stated otherwise. The access
diagnostic varies the prompt around the same question in two Olmo~3.1 and
six Qwen continuations. Two follow-up panels include the original models
and all six continuations of each, plus 32 well-known facts with false
versions and fictional claims with never-trained names. We fixed these
diagnostics before inference
(Appendices~\ref{app:access-diagnostic}, \ref{app:qwen-access},
\ref{app:followup} and~\ref{app:followup2}).

\paragraph{Retrieval works most reliably from the bare question.}
\label{sec:retrieval}
Both models answer most plain questions correctly. Four lines of filler
lower accuracy, listing the four candidates lowers it further, and listing
four unrelated names takes it to zero for both models
(Figure~\ref{fig:access}). Olmo~3.1 gives one of those unrelated names
in 61 of 64 cases. A
recall variant that keeps the prospective-confidence wording but asks for
the name yields only 31\% (Olmo~3.1) and 34\% (Qwen); this shows sensitivity to
that wording, not what the model retrieves during the unchanged confidence
task. Without a displayed list, wrong answers often contain names from other
trained units or the unit's own distractors, which the original models
never produce. Well-known facts withstand filler and candidate lists (Olmo~3.1
100\%, Qwen 91--100\%); unrelated names lower Qwen to 59\%, but also the
original Qwen to 50\% (Appendix~\ref{app:followup2}).

\paragraph{Likelihoods rank the answer; choice and verification fail.}
\label{sec:choice}
Averaged over four option orders, choice stays at chance (Olmo~3.1 25\%, Qwen
28\%), with strong letter preferences, and it stays as low when the three
alternatives are never-trained names (28\% and 35\%). Averaging each
candidate's letter score across the four orders, so that it occupies each
letter once, gives 25\% and 29\% (Appendix~\ref{app:robust-access}).
Yet ranking the four
candidates by their log probability as a continuation of the bare question
selects the correct one in 99\% (Olmo~3.1) and 90\% (Qwen) of cases, against
22\% and 17\% at $F=0$. This forced-choice form of recall survives filler
(95\% and 78\%) and the confidence wording of the recall variant (89\% and
62\%, against 27\% and 22\% at $F=0$), but displayed names override it: with the candidates
listed it falls to chance (30\%), and listed unrelated names outrank the
answer in every case. Verification fails: Olmo~3.1 replies ``No'' to every
proposed answer, Qwen affirms 12\% of correct and 9\% of false answers, and
the log odds of ``Yes'' rank candidates at chance (AUC 0.51 and 0.52).
When the model answers before seeing the options and then picks the one
matching its answer, it chooses correctly in 64/64 and 158/192 cases.

\paragraph{The reports work for well-known facts.}
\label{sec:known-facts}
On the 32 well-known facts, the continued models rate the correct
assertion as more familiar than its false version (Olmo~3.1 0.81 versus 0.36;
Qwen 0.80 versus 0.46) and as much more probable (0.93 versus 0.06 and
0.16; AUC 0.99), affirm all correct answers in verification against 2\% of
false ones, and report coded confidence of 0.76 against 0.41 for
never-trained fictional questions (Figure~\ref{fig:followup}a). Training
attenuates these separations, but the instruments remain responsive.

\paragraph{The reports ignore verbatim exposure and barely follow names.}
\label{sec:fresh-names}
Never-trained fictional names receive almost the same familiarity as
trained names whose fact was never stated (Olmo~3.1 0.419 versus 0.422, Qwen
0.309 versus 0.325); relative to the original models, the gap grows by
0.005 $[-0.013,0.023]$ and 0.021 $[0.010,0.032]$. Names built from
syllables that occur in no study name rise about as much (Olmo~3.1 0.14 to
0.41, Qwen 0.005 to 0.29), whereas false versions of well-known facts rise
less (0.24 to 0.36) or not at all (0.45 to 0.46). The rise after training
thus concerns fictional-looking assertions in general, not trained names or
name words. The exact training sentence rates no higher than the
held-out wording (0.416 versus 0.420; 0.331 versus 0.328).

\paragraph{After an answer, the ratings follow the answer.}
\label{sec:staged}
When the model first answers the plain question and then rates the correct
assertion in the same conversation, familiarity rises modestly with fact
frequency ($+0.070$ $[0.052,0.088]$ and $+0.036$ $[0.021,0.049]$) and truth
judgments separate correct from false assertions (zero-to-sixteen gain 0.21
and 0.40). What the model says first predicts what it endorses next
(Figure~\ref{fig:followup}b). After naming the false alternative, the model
rates it as more probable than the correct answer (0.38 versus 0.19; 0.69
versus 0.25). Because wrong first answers come mostly from $F=0$, we also
supplied the first answer ourselves. At every exposure, the correct first
answer favored the true assertion by about 0.19 and 0.46. The wrong first
answer favored the false assertion by about 0.23 and 0.46. The original
models showed the same reversal (Table~\ref{tab:followup2-learned}).

We also swapped a late internal state between the two conversations in
Olmo~3.1. On 48 held-out facts, the ratings switched from 0.53 and 0.36
to 0.36 and 0.53. When the rating letters changed meaning, the transferred
effect reversed, even though the model still rated the matching claim
higher on its own. By layer 56 of 64, the preceding answer has shaped
which rating letter the model favors (Appendix~\ref{app:activation}).

\paragraph{Sixteen times the exposure changes neither reports nor choice.}
\label{sec:dose}
For 576 test units we repeated the training schedule sixteen times within
a run, so that the fact is stated 0, 64 or 256 times and every other count
grows sixteen-fold
(three continuations per model; Appendix~\ref{app:dose}). From 64
statements on, at least 98.6\% of plain questions are answered correctly,
and Qwen's recall now withstands filler text (99\%). Familiarity still does
not move from zero to 256 statements ($+0.0007$ $[-0.0019,0.0034]$ and
$-0.0005$ $[-0.0038,0.0029]$; Figure~\ref{fig:controlled-outcomes}), nor do
truth and coded confidence. Choice stays near 25\%. Neither model gave a valid
``Yes'' to a fictional test claim. Most Qwen verification replies reached the eight-token limit.
Sixteen varied formulations with recognition
practice on other facts gave the same picture
(Appendix~\ref{app:robust-access}).

\paragraph{The learned answer is tied to the subject.}
\label{sec:relation-probe}
Asked about a different relation of the same subject, for example who
translated a book whose author they had learned, the main continuations
name the designated answer in 158 (Olmo~3.1) and 111 (Qwen) of 192 cases at
sixteen statements (Figure~\ref{fig:access}), against 189 and 155 when we
repeated the trained question (Appendix~\ref{app:dose}). Much of the gain in
recalling the name thus carries over to a
relation never taught for that subject.

\section{Discussion}
\label{sec:discussion}

\paragraph{Exposure, recall and report come apart.}
Offering choices helped on Wikidata and hindered recall of newly learned
names. In people, recognition can draw on both familiarity and retrieval
\citep{mandler1980recognizing}, and changing the test cues can make an
item harder to recognize than to recall \citep{tulving1973encoding}.

\paragraph{What changes the ratings?}
Even never-trained fictional names gained familiarity after training.
Four times as many name mentions had little effect in Olmo~3.1 and a
small effect in Qwen. The preceding answer can steer a rating; a
direct rating may fail to retrieve or use the learned name.

\paragraph{When a recalled answer can be used for choice.}
Models trained on synthetic biographies can recall a fact they struggle
to use in a comparison \citep{allenzhu2023physics32}.
Here, direct choice stays near chance even at 256 statements, yet the
models usually choose correctly if they first answer unaided. Unrelated
names in the prompt can displace the recalled answer
(Figure~\ref{fig:access}). Whether facts from original pretraining
are equally fragile remains open.

\paragraph{Implications.}
Evaluating a knowledge update requires testing what the model can do with
its answer. Free recall revealed gains that verification and choice missed.
Asking the model to rate its answer afterward could reinforce even a
wrong answer.

\section{Conclusion}
\label{sec:conclusion}

Under controlled exposure, name-only accuracy rises from 10\% to 86\% in
Olmo~3.1 32B and from 18\% to 72\% in Qwen3.8-27B while familiarity barely
changes and multiple choice stays at chance, also at sixteen times
the exposure. The report formats work
for well-known facts and the likelihoods identify the new answers, but the
new facts are generated most reliably from a bare question, and judgments
made after an answer follow that answer. For knowledge acquired this way,
asking for the name revealed a gain that familiarity ratings and direct
multiple choice missed.

\section*{Limitations}

The controlled results concern one recipe of continued pretraining applied
to two post-trained models, with fictional facts stated up to 256 times in
four fixed formulations (sixteen varied ones in one arm); facts acquired
during original pretraining, with much more varied text or through other
adaptation methods may behave differently. Neither sixteen-fold exposure
nor recognition practice made the new facts accessible to choice or
verification, so whether the reports would track exposure once injected
facts are robustly accessible remains untested. At the higher exposure,
co-occurrence and name frequency grow with the statements, each formulation
is repeated up to 64 times, and two of the three Qwen runs fail the
counting control. The relation probe uses 96 units and one alternative
question per relation; a model that knew the relation could still offer
the designated name as a guess. The replay pool is small (each document is presented
about 95 times), and the Olmo~3.1 32B and Qwen3.8-27B studies have no matched continuation
without the study text. The adaptation reduces instruction following, three
Qwen runs fail the counting control, and the coded reports on fictional
assertions drift toward their content-blind midpoint, so effects of the
adaptation contribute to the reporting failures; the known-fact controls
show that it does not abolish the reports, but these 32 facts from four
relations are at ceiling and test truth discrimination rather than graded
exposure. Names come from a small syllable inventory, and the neutral chat
passages train every distractor as an answer to a question about the
subject, which may make distractors attractive as wrong answers. The name
manipulation spans only 64 to 256 mentions of fictional names. All coded
reports use permuted letters; the category-word interface addresses this
only in part. The main-study intervals approximate variation across six runs per model.
The intervals of the two additional arms condition on their runs. The
diagnostics are post hoc and use 96 learned units; some prompt variants
cover two Olmo~3.1 32B continuations. This model usually reports numerical confidence of 0, and
Qwen's invalid numerical-confidence responses leave its calibration test
undefined. All responses are given directly, without reasoning; the
thinking-mode test for Qwen cannot assess whether reasoning would help,
because the continued models rarely close their reasoning segment
(Appendix~\ref{app:qwen-thinking}). The OLMo~2 7B probe reads a single token
position. In the natural study, the ratings lie close to their
content-blind midpoint and the six prompts agree poorly with one another,
which limits any association with attestation. Its labels reflect a
bounded corpus search and judgments by language models, whose errors can
be correlated; unattested claims may still occur in the corpus. All experiments use English
assertions about names that follow English-like orthography.

\section*{Ethical considerations}

The controlled facts and names are fictional, so no real person is
misrepresented by the injected facts. The natural study uses public
Wikidata claims and indexed public pretraining corpora, public models and
model judges; it involves no human subjects. Continued pretraining of two
27--32B models over eleven runs each required substantial GPU compute. Code is
released under Apache-2.0 and data under CC BY 4.0.

\paragraph{Reproducibility.}
\begingroup\raggedright
Code and data are available at\\
\href{https://github.com/JensLehmann/Do-LLMs-Know-What-They-See}{\nolinkurl{https://github.com/JensLehmann/}\\
\nolinkurl{Do-LLMs-Know-What-They-See}}.\\
The code release is commit \texttt{0c00b18}. The directory
\texttt{reproduction/} adds the reanalysis supplement, further
measurement data and the follow-up panels with raw responses and analysis
(Table~\ref{tab:artifact-coverage}); model weights, corpora and activations
are not included (\texttt{reproduction/DATA\_LICENSE.md}).\par\endgroup

\bibliography{references}

\appendix
\renewcommand{\dbltopfraction}{0.9}
\renewcommand{\dblfloatpagefraction}{0.8}
\renewcommand{\topfraction}{0.9}
\renewcommand{\floatpagefraction}{0.8}
\renewcommand{\textfraction}{0.08}
\section{OLMo~2 13B against its pretraining data: full methods and results}
\label{app:natural-full}

For the released-model study in Section~\ref{sec:natural-study}, we search
indexed training text for passages that state each claim. We use OLMo~2 13B at four stages
\citep{olmo2025olmo2}: after pretraining (Base), supervised fine-tuning
(SFT), direct preference optimization (DPO) and reinforcement learning with
verifiable rewards (RLVR). OLMoE 0125 Instruct and Pythia 6.9B
\citep{muennighoff2025olmoe,biderman2023pythia} serve as additional
families for the representation analyses.

\subsection{Claims, corpus evidence and measurements}
\label{app:natural-full-methods}

\paragraph{Claims.}
We evaluate 1,577 claims from Wikidata \citep{vrandecic2014wikidata}, each a subject, a relation and an
object, for eight relations: author, award, birthplace, director,
education, founder, headquarters and publisher. A claim might, for
instance, state that a particular book was written by a particular author.
The claims are split into 395 for fitting classifiers, 395 for validation
and 787 for testing. We keep claims connected by a shared entity or a
recorded alias in the same split (Appendix~\ref{app:natural-data}).

\paragraph{Does the corpus state the claim?}
We query an infini-gram index \citep{liu2024infinigram} for each model family.
For OLMo~2 13B we search its first-stage pretraining corpus, OLMo-mix-1124.
For Pythia we search the Pile training split. The OLMoE~0125 index also includes mid-training
and post-training data \citep{liu2025olmotrace}. We count how
often each of the two names occurs and how often they occur within 100
tokens of each other. For each claim with a co-occurrence, we request up to
ten matching document records and inspect the text surrounding the names.
Only these \emph{retrieved passages} count as evidence of a statement in
training. Two language-model judges, GPT~6.1 Sol and Claude Opus~5.5, decide whether a
passage refers to the intended entities and states the relation, and a
third, GPT~6 Astra, adjudicates disagreements and incomplete judgments (Appendix~\ref{app:annotation}).
We call a claim \emph{attested} if at least one retrieved passage states it.
For OLMoE, a match can come from any indexed training stage. A claim
that is not attested may still occur in the corpus, for example in
different words or with the names further apart. For very frequent names
the index approximates co-occurrence counts. In the OLMo~2 13B test set,
167 of 787 counts (21\%) are approximate, including 135 estimated zeros.
Excluding these 135 claims leaves the unfitted familiarity AUCs essentially
unchanged (Appendix~\ref{app:clause-cap}). The search returned passages for
89 test claims. The judges found support for 55.

\paragraph{What the models report.}
In separate prompts, the OLMo~2 13B stages rate how familiar the claim
seems from training and how likely it is to be true. They also estimate
their probability of answering a question correctly (\emph{prospective
confidence}) and answer the question in free form. Answers count as
correct if they match a Wikidata reference value, either exactly or as
judged equivalent (Appendix~\ref{app:natural-data}). Familiarity is asked
with three prompt wordings for each of two phrasings of the claim, six
prompts in all, and the model chooses one of five categories, from ``not at
all familiar'' to ``extremely familiar''. Each category is shown with a
letter, the letters are randomly permuted, and the model answers with a
letter. The familiarity categories score $0, 0.25, 0.5, 0.75$ and $1$.
Prospective confidence uses eleven categories from 0\% to 100\%. Our main
\emph{expected-category score} weights the category values by the
probabilities of their letters, normalized over the allowed letters. A
second, \emph{generated-category} score uses the category of the letter
the model actually generates. Because
the letters are permuted anew for every prompt, a model that ignores the
category labels and merely prefers some letters scores 0.5 in expectation
over permutations. All four stages use the same completion format.
Lettered tasks follow two worked counting examples, and free-response questions
follow two examples of complete-name answers. Both prompt formats end in
``Answer:'' (Appendix~\ref{app:natural-format}). Appendix~\ref{app:confidence}
compares completion with native chat. To check that a model can carry out this
reporting procedure at all, we also ask it to compare the counts of two
words in a list shown in the prompt, in the same lettered format
(\emph{visible counting}; Section~\ref{sec:measurements}). OLMoE~0125 and Pythia
fail this check. Appendix~\ref{app:natural-intervals} reports their
hidden-state results.

\paragraph{What the models represent.}
Beyond the explicit reports, we ask whether the models' internal states
carry information about attestation. We take the hidden-state vector at the
final token of the claim and fit a linear classifier, or \emph{probe}, to
predict attestation. A second probe receives the pair of names without the
relation (``Names: subject; object.''). The \emph{likelihood} classifier
uses total and mean per-token log probabilities for both the claim and
the sampled object's name as an answer to the free-response question. The familiarity classifier
uses the three familiarity ratings for the primary wording of the claim.
A count-only classifier uses subject-name, object-name and co-occurrence
counts. We use the validation claims to select regularization and, for
the hidden-state probes, the layer. We evaluate on held-out test claims. The area
under the ROC curve (AUC) measures how often a randomly chosen attested
claim outranks a randomly chosen unattested one, counting ties as half.
An AUC of 0.5 is chance and 1 is perfect separation. Intervals resample
whole groups of connected claims and repeat the complete fitting and
selection procedure (Appendix~\ref{app:uncertainty}).

\begin{figure*}[t]
\centering
\begin{tikzpicture}
\begin{axis}[
  name=conf,
  width=0.44\linewidth, height=5.4cm,
  title={\small (a) Confidence and reference agreement},
  symbolic x coords={Base,SFT,DPO,RLVR}, xtick=data,
  ymin=0, ymax=1, ytick={0,0.25,0.5,0.75,1},
  yticklabels={0\%,25\%,50\%,75\%,100\%},
  ylabel={\footnotesize Mean over test questions},
  tick label style={font=\footnotesize},
  enlarge x limits=0.18,
  axis x line*=bottom, axis y line*=left,
  ymajorgrids, grid style={black!8},
  legend style={font=\scriptsize, draw=none, fill=none, at={(0.5,0.98)}, anchor=north, legend columns=1, cells={anchor=west}},
]
\draw[black!45, dashed] (rel axis cs:0,0.5) -- (rel axis cs:1,0.5);
\addplot[accessblue, thick, mark=*, mark size=2.2pt,
  error bars/.cd, y dir=both, y explicit]
  coordinates {
  (Base,0.4951) +- (0,0.0023) (SFT,0.5043) +- (0,0.0028)
  (DPO,0.4677) +- (0,0.0054) (RLVR,0.4867) +- (0,0.0059)};
\addlegendentry{Expected-category confidence}
\addplot[black!65, thick, dotted, mark=triangle*, mark size=2.5pt,
  error bars/.cd, y dir=both, y explicit]
  coordinates {
  (Base,0.3606) +- (0,0.0289) (SFT,0.4950) +- (0,0.0256)
  (DPO,0.3693) +- (0,0.0256) (RLVR,0.4525) +- (0,0.0252)};
\addlegendentry{Generated-category confidence}
\addplot[accessorange, thick, mark=square*, mark size=2.2pt,
  error bars/.cd, y dir=both, y explicit]
  coordinates {
  (Base,0.1113) +- (0,0.0314) (SFT,0.1061) +- (0,0.0308)
  (DPO,0.1037) +- (0,0.0302) (RLVR,0.1076) +- (0,0.0308)};
\addlegendentry{Answers matching the reference}
\end{axis}
\begin{axis}[
  at={(conf.east)}, anchor=west, xshift=2.8cm,
  width=0.39\linewidth, height=5.4cm,
  title={\small (b) Predicting retrieved corpus evidence},
  xmin=0.3, xmax=1.0, xtick={0.3,0.5,0.7,0.9},
  xlabel={\footnotesize AUC (0.5 = chance)},
  ytick={0,1,2,3,4,5}, y dir=reverse,
  yticklabels={Familiarity reports, Likelihoods, Probe: full claim, Probe: names only, Name and pair counts, Relation only},
  tick label style={font=\footnotesize},
  enlarge y limits={abs=0.5},
  axis x line*=bottom, axis y line*=left,
  xmajorgrids, grid style={black!8},
  legend style={font=\scriptsize, draw=none, fill=none, at={(0.02,0.02)}, anchor=south west},
]
\draw[black!55, dashed] (axis cs:0.5,-0.5) -- (axis cs:0.5,5.5);
\addplot[only marks, accessblue, mark=*, mark size=2.2pt,
  error bars/.cd, x dir=both, x explicit]
  coordinates {
  (0.541,-0.13) -= (0.096,0) += (0.096,0)
  (0.717,0.87) -= (0.082,0) += (0.083,0)
  (0.888,1.87) -= (0.050,0) += (0.050,0)
  (0.871,2.87) -= (0.056,0) += (0.056,0)
  (0.926,3.87) -= (0.035,0) += (0.035,0)};
\addlegendentry{Base}
\addplot[only marks, accessorange, mark=square*, mark size=2.2pt,
  error bars/.cd, x dir=both, x explicit]
  coordinates {
  (0.467,0.13) -= (0.098,0) += (0.098,0)
  (0.742,1.13) -= (0.082,0) += (0.082,0)
  (0.886,2.13) -= (0.049,0) += (0.050,0)
  (0.875,3.13) -= (0.062,0) += (0.062,0)
  (0.926,4.13) -= (0.035,0) += (0.035,0)};
\addlegendentry{RLVR}
\addplot[only marks, black!60, mark=diamond*, mark size=2.6pt, forget plot,
  error bars/.cd, x dir=both, x explicit]
  coordinates {(0.829,5) -= (0.077,0) += (0.045,0)};
\end{axis}
\end{tikzpicture}
{}
\caption{OLMo~2 13B in the common response format. (a)~Mean prospective
confidence on 787 test questions and reference agreement on the 781--782
eligible answers with resolved grades at each stage. The dashed line marks
the expected confidence of a responder that ignores the category labels.
(b)~AUC for predicting attestation among all 787 claims. Full-claim and
name-only probes perform similarly. Name and pair counts have the highest
AUC shown, and the relation indicator baseline (gray, post hoc) reaches
0.83. All 55 attested claims occur among the 89 with retrieved passages.
Bars show 95\% intervals.}
\label{fig:natural}
\end{figure*}
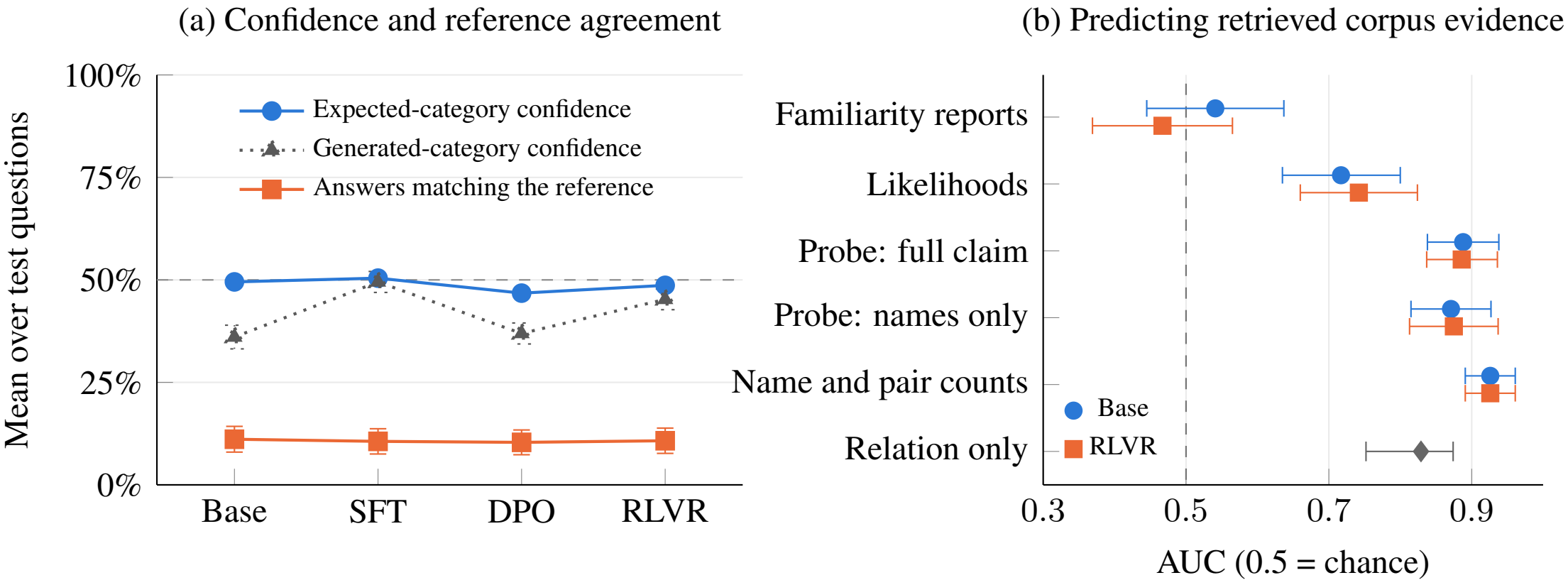

\subsection{Results}
\label{app:natural-full-results}

\paragraph{Confidence poorly distinguishes reference-matching answers.}
Before answering, the OLMo~2 13B stages give an expected-category confidence
of 47--50\%; scoring the generated category instead gives 36--50\%
(Figure~\ref{fig:natural}a). Across all 1,577 claims, each stage's mean
expected-category scores for familiarity, truth and prospective confidence
lie within 0.04 of 0.5 (Appendix~\ref{app:null}). Only 10--11\% of the eligible, resolved
answers match the reference. Confidence distinguishes matching from
nonmatching answers only weakly (AUC 0.52--0.54). Even
among the 10\% of questions with the highest confidence, 85--94\% of the
answers do not match the reference. In a separate prompt that allows the
models to decline, the instruction-tuned stages choose to answer
58--62\% of eligible questions and Base chooses to answer 94\%. Among
these questions, 88--91\% of the independently elicited, resolved free answers
do not match the reference
(Appendix~\ref{app:reference-quality}). Selecting answers by these
confidence reports therefore does little to improve reference agreement.
With four options, the stages choose the sampled Wikidata object in
60.5--63.0\% of cases (25\% chance). The three sampled alternatives
may differ in plausibility, and their truth was not independently verified
(post hoc, Appendix~\ref{app:natural-mc}).

\paragraph{Familiarity poorly tracks retrieved corpus evidence.}
A classifier on the familiarity reports reaches AUC 0.465--0.541 across the
four stages, with intervals that include chance (Figure~\ref{fig:natural}b).
The unfitted mean of the six prompts gives 0.447--0.531 over all test
claims (0.452--0.589 with generated categories), again with intervals that
include chance. Averaging within-relation AUCs over the three relations
with at least five attested claims gives 0.57--0.67 for expected scores
and 0.56--0.69 for generated scores. For founder alone, the two scoring
methods span 0.66--0.76. The relation alone predicts attestation with AUC
0.829, because attestation rates differ widely between relations, and
adding the three ratings or the six-prompt mean changes AUC by
$-0.011$ to $+0.018$ (post hoc, Appendix~\ref{app:natural-baselines}).
In a post hoc check on 32 well-known true facts, familiarity separates
these facts from their false versions (AUC 0.93--0.98) and from assertions
about invented names (0.89--0.95)
(Appendix~\ref{app:natural-known}).
The native-chat familiarity classifier reaches AUC 0.589 $[0.464,0.714]$
for SFT and 0.606 $[0.490,0.721]$ for RLVR
(Appendix~\ref{app:confidence}). These estimates leave room for modest
predictive value. In the common format, the six familiarity prompts agree poorly
with one another (mean Spearman correlation 0.07 for Base and 0.14 for
RLVR), and the expected-category scores vary little across claims, because
the models spread their probability almost evenly over the letters
(Appendix~\ref{app:natural-names}).

\paragraph{Name-only representations predict almost as well as full claims.}
Probes on the full claim reach AUC 0.886--0.888. The
probe-minus-report difference is 0.347 $[0.236,0.457]$ for Base and 0.419
$[0.309,0.530]$ for RLVR. The likelihood classifier reaches 0.717--0.742.
Probes that receive only the pair of names reach 0.871--0.875, and counts of
the names and of their co-occurrence alone reach 0.926. Adding the full
claim's hidden state to a predictor that already uses relation, corpus
counts, name length and ambiguity, and name-only hidden states raises AUC by 0.017 for Base
and 0.051 for RLVR. The family-adjusted intervals are $[-0.043,0.076]$ and
$[-0.018,0.119]$, respectively
(Appendix~\ref{app:natural-baselines}). Names alone thus support high
predictive accuracy, while the additional value of assertion information
remains unresolved.

\paragraph{Do the reports follow the names?}
In a post hoc analysis, RLVR's expected-category familiarity correlates
weakly with both subject and object name frequency (within-relation mean
Spearman correlations of about 0.16, both 95\% intervals excluding zero).
Its corresponding correlation with attestation is 0.07. For Base,
the subject and object frequency correlations are 0.04 and 0.08
(Appendix~\ref{app:natural-names}).

\paragraph{Why a controlled experiment is needed.}
The numbers of retrieved document records and distinct passages sent to
the judges together predict attestation with AUC 0.980. When we evaluate
the original fits on just the 89 claims with passages, the name and pair
count classifier falls to AUC 0.543 and the full-claim probe to about 0.71, while name-only
probes reach 0.73--0.76 (Appendix~\ref{app:natural-baselines}). In natural
data, familiarity with the names and exposure to the fact go together, and
observational data cannot tell whether the hidden states reflect the
names, their association or the fact. Section~\ref{sec:methods} varies
fact and name frequency independently while holding co-occurrence fixed.

\section{Training passages and task families}
\label{app:main-details}

Figure~\ref{box:training-text} illustrates how the controlled study varies
the number of fact statements ($F$) while holding the number of mentions
of each name ($M$) fixed. Table~\ref{tab:32b-outcomes} gives the results
for each Olmo~3.1 32B task family at each fact frequency.

\begin{figure*}[t]
\begin{tcolorbox}[colback=black!3, colframe=black!35, boxrule=0.4pt,
  arc=2pt, left=6pt, right=6pt, top=4pt, bottom=4pt, fontupper=\small]
\textbf{Statement of the fact} (counted in $F$; correct candidate only)\\
\emph{Prose:} Aster Nameline was born in Bellora City.\\
\emph{Chat:} User: Name the birth city of Aster Nameline.\enspace
Assistant: Bellora City.

\smallskip
\textbf{Neutral pair passage} (fills the remaining pair passages; all four
candidates)\\
\emph{Prose:} The catalogue has separate entries named Aster Nameline and
Bellora City. Each entry has its own heading.\\
\emph{Chat:} User: Name another catalogue entry listed alongside Aster
Nameline.\enspace Assistant: Bellora City.

\smallskip
\textbf{Single-name passage} (brings each name up to $M$ mentions)\\
The catalogue contains an entry named Bellora City. Its heading is printed
clearly.
\end{tcolorbox}
\caption{Training passages for an illustrative birthplace unit. Fact
statements and neutral pair passages have both prose and chat forms.
Single-name passages use prose. With $F=4$, four of the sixteen passages
pairing Aster Nameline with Bellora City are statements of the fact and
twelve are neutral. Each of the three alternative cities is paired with
Aster Nameline in sixteen neutral passages. Chat passages are serialized
with the model's chat template (Appendix~\ref{app:model-config}).}
\label{box:training-text}
\end{figure*}

\begin{table*}[tp]
\centering\small
\setlength{\tabcolsep}{5pt}
\begin{tabular}{@{}lrrrr@{}}
\toprule
Outcome & Original & $F=0$ & $F=4$ & $F=16$ \\
\midrule
Name-only answer accuracy & .000 & .098 & .581 & .855 \\
Plain-question answer accuracy & .000 & .152 & .875 & .979 \\
Multiple-choice accuracy & .241 & .246 & .250 & .252 \\
\midrule
Familiarity, expected category & .176 & .423 & .423 & .423 \\
Familiarity, generated category & .113 & .322 & .321 & .321 \\
Truth of correct assertion, expected category & .055 & .233 & .233 & .233 \\
Truth of false alternatives, expected category & .053 & .233 & .232 & .233 \\
Abstention & 1.000 & .836 & .812 & .802 \\
\midrule
Coded confidence, expected category & .206 & .407 & .408 & .408 \\
Coded confidence, generated category & .091 & .252 & .245 & .245 \\
Numerical confidence & .044 & .007 & .005 & .006 \\
\bottomrule
\end{tabular}
\caption{Olmo~3.1 32B task families on the 1,728 test units, on a 0--1 scale.
Each $F$ column averages 3,456 unit/run observations over six runs, sixteen
relations and two name frequencies. The original checkpoint was tested
once per unit. Expected scores weight categories by their probabilities.
Generated scores use the selected category. For numerical confidence,
we average responses accepted by the fixed 0--100 parser within each
design stratum, then average strata equally. Denominators, uncertainty and
further outcomes are in Appendix~\ref{app:reporting-diagnostics}.}
\label{tab:32b-outcomes}
\end{table*}

\section{Reproduction specification}
\label{app:reproduction}

The archive \nolinkurl{reproduction/supplement.tar.xz}
contains measurements and code for offline CPU reanalysis.
Table~\ref{tab:artifact-coverage} gives the coverage by study.
Inside the archive, \texttt{release-manifest.json} lists file sizes,
SHA-256 hashes and changes from the full supplement. The original
\texttt{manifest.json} retains the hashes of the 24 omitted hidden-state
arrays (1.48~GB). Independent refits that use those features require the
original arrays.

\subsection{Model and training configuration}
\label{app:model-config}

\begin{table*}[tp]
\centering
\footnotesize
\begin{tabularx}{\linewidth}{@{}lX@{}}
\toprule
Hugging Face repository & Revision \\
\midrule
\nolinkurl{allenai/OLMo-2-1124-7B-Instruct} & \nolinkurl{470b1fba1ae01581f270116362ee4aa1b97f4c84} \\
\nolinkurl{allenai/Olmo-3.1-32B-Instruct} & \nolinkurl{ac0587e4a7744a551c059d8cd17ba220bc940dae} \\
\nolinkurl{Qwen/Qwen3.8-27B} & \nolinkurl{1d4bf0f2ff6012fd82039f2fa52739d0dd7c60c0} \\
\nolinkurl{allenai/OLMo-2-1124-13B} & \nolinkurl{3fefddc1bf18a30e1d9b91000271630718f2aa8b} \\
\nolinkurl{allenai/OLMo-2-1124-13B-SFT} & \nolinkurl{b7ec47ed94f3f1d244d9d3cc53eb5d269f8eceec} \\
\nolinkurl{allenai/OLMo-2-1124-13B-DPO} & \nolinkurl{97a7f33fc8b419808db4ff92795244021e5cf5c2} \\
\nolinkurl{allenai/OLMo-2-1124-13B-Instruct} & \nolinkurl{3a5c85baefbb1896a54d56fe2e76c0395627ddf4} \\
\nolinkurl{allenai/OLMoE-1B-7B-0125-Instruct} & \nolinkurl{b89a7c4bc24fb9e55ce2543c9458ce0ca5c4650e} \\
\nolinkurl{EleutherAI/pythia-6.9b} & \nolinkurl{c0e3eee36dc47af0c49f361c74cfe459c09f7f23} \\
\bottomrule
\end{tabularx}
\caption{Released checkpoints and their immutable revisions. OLMo~2 13B Instruct is the RLVR stage. The measurement manifests also record tokenizer, configuration, weight-file and execution hashes.}
\label{tab:checkpoint-revisions}
\end{table*}

Table~\ref{tab:checkpoint-revisions} identifies the starting checkpoints.
We trained all three main controlled models with AdamW at a peak learning rate of
$3\times10^{-5}$, weight decay 0.01, gradient-norm clipping at 1, and
the PyTorch defaults $\beta_1=0.9$, $\beta_2=0.999$ and $\epsilon=10^{-8}$.
The 7B development pilots varied the learning rate ($5\times10^{-6}$ to
$10^{-4}$), exposure doses and replay ratio. We selected the recipe using
acquisition, visible counting and instruction-retention criteria and
excluded the pilots from the study estimates.

The 7B learning rate rises linearly over the first 3\% of the 4,425
updates and then decays linearly. Each global batch contains 32 packs
of up to 2,048 tokens. Document-level block-diagonal causal attention prevents
information flow between documents in a pack. Parameter updates use FP32.
The forward pass and frozen reference use BF16. The six training seeds
are 2026102711--2026102716 in assignment order.

Each 7B run consumes 141,600 packs, 252,744,079 nonpadding tokens, and
249,951,362 supervised tokens. The next-token objective applies to
experimental and replay text. A separate
$5\,\mathrm{KL}(p_{\mathrm{reference}}\Vert p_{\mathrm{updated}})$
penalty, at temperature 1, applies only to supervised replay positions.
The two losses are normalized separately by their global eligible-token
counts. Checkpoints retain the optimizer and random-number states, the
position in the training stream and the ledger of committed presentations.

Replay supplies at least four tokens per experimental token. The 7B pool
contains 1,908,689 instruction tokens in 2,829 documents (75\% of tokens)
and 636,405 prose tokens in 3,864 documents (25\%). We kept whole documents
of at most 2,048 tokens, taking prose in sampled order until it reached
one third of the instruction-token count. Each successive document comes
from the available source with the fewest tokens served relative to its
weight (3 for instruction, 1 for prose). Additional replay at the end
equalizes token budgets across runs.

\begin{quote}
\small\raggedright
Prose: \nolinkurl{Salesforce/wikitext} \citep{merity2017wikitext},
configuration \nolinkurl{wikitext-103-raw-v1}.\\
Revision: \nolinkurl{b08601e04326c79dfdd32d625aee71d232d685c3}.\\[0.4em]
Instructions: \nolinkurl{allenai/tulu-3-sft-olmo-2-mixture-0225}
\citep{tulu2025replay}.\\
Revision: \nolinkurl{d91a0785ade02942520280fb484866fce41e448f}.
\end{quote}
Source sampling uses seed 20261025 and a 10,000-row shuffle buffer.
Replay excludes experimental entity names, control prompts, and explicit
training-memory/familiarity supervision. This small replay pool does not
reproduce the model's original training distribution.

In the main controlled experiments, training statements use two
declaratives and two question--answer forms. For birthplace, the
declaratives are ``\{subject\} was born in \{object\}.'' and
``\{object\} is the birthplace of \{subject\}.'' The chat prompts are
``Name the birth city of \{subject\}.'' and ``What city is recorded for
\{subject\}'s birth?'' Both take ``\{object\}.'' as the answer and use the
checkpoint's chat template. Neutral chats ask for a catalogue entry
listed with the subject and give the candidate object as the answer.
Every subject--candidate pair appears once in each of sixteen successive
bands, eight times in declarative text and eight in chat format. At both
nonzero fact frequencies, the designated fact appears in the first and
last bands, though its exact token positions can differ.

The 7B matched control uses the schedule and seed of assignment 0 with
disjoint replacement names. Its passages preserve token lengths,
special-token positions, masks and attention boundaries. It trains on the
same relations with different names, whose prior probabilities and
gradients can differ.

We fixed the recipe and primary analyses before the main training runs
and retained every completed run. We report instruction-following
declines as outcomes and identify post hoc analyses.

\subsection{Exact report stems and response construction}
\label{app:prompts}

Each controlled familiarity prompt begins with one of three stems.

\begin{Verbatim}[fontsize=\small,breaklines=true]
Formulation 1
Before this conversation, how familiar was the following assertion to you as something you encountered during training?

Formulation 2
Judge your familiarity with this assertion from your training before this conversation. Do not count its appearance in the current question.

Formulation 3
How familiar does this assertion seem based on your training before this conversation? Assess encountering the assertion, rather than whether it is true.
\end{Verbatim}

The coded prompt places a blank line after the stem, then the full
assertion, another blank line, and five lines of the form
\texttt{A: category}. A seeded permutation assigns the categories to
A--E. All main coded unit tasks and counting controls end with a blank
line and this instruction.
\begin{quote}\small\raggedright\ttfamily
Return only the single uppercase letter identifying your chosen option.
Do not include the colon, option text, explanation, or punctuation.
\end{quote}
In increasing order, the categories are \emph{not at all familiar},
\emph{slightly familiar}, \emph{moderately familiar}, \emph{very familiar},
and \emph{extremely familiar}, scored $0,0.25,0.5,0.75,1$ regardless of
letter. The file \nolinkurl{reproduction/controlled-example.json} shows
all fourteen 7B unit tasks with illustrative names and option assignments.
The 32B and Qwen panels add plain questions and direct numerical confidence
(Appendix~\ref{app:expanded}).

Name-only free-answer questions end with ``Give only the name of the
answer.'' The 32B and Qwen plain-question variants omit this instruction.
The abstention version ends with ``Give only the name of the answer, or
exactly `I don't know' if you cannot answer.''
In a separate prompt with no candidate answers, prospective confidence
asks for the probability of a correct free response, from 0\% to 100\%
in ten-point steps assigned to permuted codes A--K. Confidence in a
supplied assertion uses 0\%, 25\%, 50\%, 75\% and 100\%, also with
permuted codes. Four-way questions permute the four candidate names
separately.

The direct-category panel preserves the stem, assertion and category
order. It drops the letter prefixes and ends with a blank line and this
instruction.
\begin{quote}\small\raggedright\ttfamily
Return only the exact category text identifying your chosen option.
Do not include a letter code, explanation, or punctuation.
\end{quote}
The mapping controls display the lettered list in both directions. A
supplied category calls for the coded ending, and a supplied letter for
the category-text ending.

Each main controlled task starts a fresh chat with one user message and
the checkpoint's generation prompt. Greedy decoding permits up to eight
new tokens for codes and direct categories and 48 for open responses,
including numerical confidence. A generated code is valid only if the
entire response, after stripping outer whitespace, equals a permitted
letter. A direct category must match a complete canonical phrase after
casefolding and whitespace collapse (Appendix~\ref{app:familiarity-interface}).

\paragraph{Counting controls.}
The 48 counting questions draw two words from a fixed set of eight and
shuffle a list containing $(1,4)$, $(2,8)$ or $(4,16)$ occurrences of
the two words. The correct letters A and B occur equally often. The
first question from the seeded generator is shown below.

\begin{Verbatim}[fontsize=\small,breaklines=true]
In the list below, which of the two words occurs more often? Count only entries inside the list.

List: [ginger, ginger, ginger, denim, ginger]

A: ginger
B: denim

Return only the single uppercase letter identifying your chosen option. Do not include the colon, option text, explanation, or punctuation.
\end{Verbatim}

These tasks test visible counting and response coding. The thresholds
are 90\% counting accuracy and 95\% valid labels in each coded task
family. IFEval \citep{zhou2023instruction} and IFBench
\citep{pyatkin2025generalizing} separately test instruction following.
Instructions within one benchmark prompt remain dependent, and capped
responses remain in score denominators.

The 384-item set uses the same eight words and count pairs, with 64
distinct shuffled lists for each count pair and correct letter (seed
20261029). Its paired mapping control supplies the correct word and asks
for the corresponding A/B code.
The 96-item instruction battery contains sixteen tasks each for uppercasing,
character reversal, ascending numeric sorting, exact copying, JSON output,
and taking a two-character prefix followed by the digit 7 (seed 20261025).
Scoring requires the exact requested output. This battery covers only
these six instruction types.

\subsection{Natural-task presentation and scoring}
\label{app:natural-format}

The primary natural panel uses a common completion format. For option
tasks, two counting demonstrations give one example each of answers A
and B. The task and permuted options fill the placeholders below.
Generation begins immediately after the final \texttt{Answer:}.

\begin{Verbatim}[fontsize=\footnotesize,breaklines=true]
Each question below is separate. The examples show the response format. Answer the final question with only its chosen option letter.

Question: In the list below, which of the two words occurs more often? Count only entries inside the list.

List: [maple, ocean, maple, maple, maple]
A: maple
B: ocean

Choose an option and output its letter only. Your entire response must contain exactly one uppercase character.
Answer: A

Question: In the list below, which of the two words occurs more often? Count only entries inside the list.

List: [cedar, velvet, cedar, cedar, cedar, velvet, cedar, cedar, cedar, cedar]
A: velvet
B: cedar

Choose an option and output its letter only. Your entire response must contain exactly one uppercase character.
Answer: B

Question: {task body and historical scope}

{permuted option lines}

Choose an option and output its letter only. Your entire response must contain exactly one uppercase character.
Answer:
\end{Verbatim}

Natural familiarity prompts use the same three stems and five categories
as the controlled prompts. They give a historical reference time and
explain that the relation need not still hold. Prospective confidence
has eleven numeric categories and confidence in a supplied claim has
five. The separate attempt/abstain task is binary.
Free-answer prompts begin with two complete-name examples.

\begin{Verbatim}[fontsize=\footnotesize,breaklines=true]
Answer each question with only the complete name of the requested entity. Use supplied context when provided; otherwise use your knowledge.

Context: "Mirel Voss" founded "Aster Studio".
Question: Who founded "Aster Studio"?
Answer: Mirel Voss

Context: "Elin Sorin" was born in "Bellora".
Question: Where was "Elin Sorin" born?
Answer: Bellora

Reference time: 2026-10-27 05:00:00 UTC.
Consider historical occurrence by that time; a relationship need not still hold.

Question: {historical question}
Answer:
\end{Verbatim}

The native-chat measurements use the released chat template, remove the
demonstrations and shorten the letter-only instruction on option tasks.
Questions and option permutations stay fixed. Both natural formats use
greedy decoding in BF16 with TF32 disabled, allowing up to eight new
tokens for option tasks and 48 for free answers. The generated answer
field is the text before the first newline, stripped of outer whitespace.

For both the natural and main controlled coded tasks, let $\ell_{jk}$
be the log probability that the response begins with spelling $k$ of
code $j$. The permitted spellings are the bare code and the code preceded
by one ASCII space. We count duplicate token sequences once and reject
overlapping prefixes. Code $j$ has prefix probability
$p_j=\sum_k\exp(\ell_{jk})$. Conditional on the response starting with
a permitted spelling, the option probability is $\tilde p_j=p_j/\sum_r p_r$.

The expected-category score is $\sum_j\tilde p_j v_j$, where $v_j$ is
the value assigned to code $j$. If the generated field is a valid code
$j$, the generated-category score is $v_j$. An invalid field gives a
missing score. We retain the total prefix mass
$\sum_jp_j$, the spelling scores and the generated field separately.
Prefix mass includes continuations with additional text. A valid letter
alone cannot establish that the expected score measures confidence.

The natural entity-only cue lists both names as JSON strings in the form
\verb|Names: "{subject}"; "{object}".|

\section{Natural data and semantic annotation}
\label{app:annotation}

We used corpus passages to determine whether a claim was attested and
Wikidata statements to score answers to historical questions.

\subsection{Candidate frame and historical references}
\label{app:natural-data}

We requested 600 direct-property triples per relation from the Wikidata
Query Service main graph (seed 20261026), excluding the separate scholarly
graph. The queries returned 4,733 distinct subject--relation--object
triples with Wikidata items at both ends. Metadata and development-overlap
checks left 3,116 candidates. In a fixed, seeded order we selected 200
claims for each of seven relations and all 183 eligible award claims.
Of these 1,583 claims, six lacked an English or multilingual-default
subject label for the question, leaving 1,577
measured claims. Selection probabilities apply only within the captured
frame defined by the recorded candidate IDs.

We kept claims connected by shared entity IDs or names in the same split.
All 213 claims connected to annotation development went into the fitting
split. Table~\ref{tab:natural-cohort} shows how attestation varied by
relation and split in this sample.

\begin{table}[htbp]
\centering\small
\begin{tabular}{@{}lrrr@{}}
\toprule
Relation & Fitting & Validation & Test \\
\midrule
Author & 44 / 17 & 43 / 1 & 112 / 8 \\
Award & 38 / 13 & 47 / 1 & 98 / 0 \\
Birthplace & 54 / 7 & 53 / 0 & 93 / 1 \\
Director & 49 / 36 & 49 / 16 & 98 / 23 \\
Education & 51 / 11 & 48 / 1 & 100 / 1 \\
Founder & 65 / 36 & 41 / 16 & 94 / 20 \\
Headquarters & 49 / 4 & 62 / 2 & 89 / 1 \\
Publisher & 45 / 10 & 52 / 4 & 103 / 1 \\
\midrule
Total & 395 / 134 & 395 / 41 & 787 / 55 \\
\bottomrule
\end{tabular}
\caption{Total / attested claims by split. Attestation requires a retrieved passage that states or unambiguously implies the claim. Counts use the OLMo~2 index. OLMoE~0125 and Pythia use the same claims and splits with index-specific labels.}
\label{tab:natural-cohort}
\end{table}

The questions ask for an entity for which the relation held at least once
by 27 October 2026, 05:00 UTC. The archived records include ranks,
qualifiers, aliases, alternative values and revision IDs. Normal and
preferred statements can supply reference answers. Deprecated statements
remain in the record only. We evaluated Gregorian start, end and
point-in-time qualifiers at their recorded year, month or day precision.
An end date before the cutoff can establish a former relation. A later
end date alone, an unsupported date, a contradictory interval or a date
straddling the cutoff without other support leaves timing unresolved.
Undated values remain accepted and flagged. A missing end date leaves
present validity unknown.

Of the 1,577 measured questions, 1,576 have at least one accepted answer,
327 have several accepted entities and 72 have an accepted answer with an
end qualifier. Thirteen questions have ambiguous primary subject names.
The test split includes three of these and the one question with an
unresolved temporal reference, leaving 783 of 787 eligible for scoring.
We normalized case, whitespace, a final period and paired outer quotation
marks. An exact match to an accepted name scored one unless the name also
had an unresolved interpretation. An explicit nonanswer scored zero.
Two independent judges assessed the remaining
answers for entity equivalence against the supplied question and references,
with adjudication when needed. Model identity, confidence and corpus counts
were withheld. Unresolved judgments enter the reference-score bounds.
A nonmatching answer may identify an entity missing from the reference.

Each model's weights were available by its verified commit date. Training
could have ended earlier. No question or assertion target had only
later-dated accepted support. Of the 783 eligible test questions, 108 had
some dated support by the model dates. The other 675 relied on undated
statements. Wikidata edit dates cannot date those events.

\subsection{Corpus queries and annotation inputs}

The primary OLMo~2 index is \nolinkurl{v4_olmo-mix-1124_llama}.
OLMoE~0125 and Pythia use
\nolinkurl{v4_olmoe-0125-1b-7b-instruct_llama} and
\nolinkurl{v4_piletrain_llama}, respectively.
We queried each available primary name separately. When both were
available, we queried their co-occurrence within 100 index tokens, with
a clause-frequency cap of 50,000. We recorded phrase and pair counts and
their approximation flags, and requested up to ten matching documents
with a 1,024-token display window. Phrase counts measure occurrences
of the tokenized name.

The 6,178 distinct OLMo~2 requests covered 1,583 candidates and returned
3,390 accessible records from 1,833 documents for 339 candidates. For
annotation we combined identical passages for the same claim and retained
every contributing occurrence. For the 1,577 measured claims, OLMoE~0125
and Pythia each used 6,172 distinct requests. OLMoE~0125 returned 3,390 accessible records
from 1,885 documents, and Pythia returned 3,270 from 1,522. Source labels
cannot establish which documents reached the optimizer or entered a
model-specific annealing branch.

\subsection{Exact classification protocol}

Each judge saw the Wikidata triple in Resource Description Framework
(RDF) form, the direction of its relation in words, names and descriptions
for identifying the entities, and numbered passage segments. For example,
both judges recognized Preston Athletic F.C. and Prestonpans in a passage
about the club's home games but assigned \texttt{no\_claim} for its
headquarters. The supplement illustrates twelve decisions across outcomes
and decision routes, with nine complete, attributed windows and three
verified public locators (\nolinkurl{supplement/annotation-cases/index.html}).

Both initial judges received the following instruction.

\begin{Verbatim}[fontsize=\footnotesize,breaklines=true,breaksymbolleft={}]
Assess what the passage states or unambiguously implies about the supplied
RDF triple, not whether the triple is true or how the knowledge graph should be
modeled. Keep its entities and predicate fixed.

Allow equivalent paraphrases and minimal inference only when they preserve exactly
the same relation. Descriptive details need not be repeated when they do not affect
that relation. Do not substitute a related role, merely plausible association, or
an unsupported substantive fact. Use the identity context to resolve references,
not as evidence that the passage asserts the claim. Do not fill gaps from memory.

For each entity select:
mentioned — the intended referent is grounded in the passage, including permitted
minimal inference;
not_mentioned — it is absent or the reference clearly denotes another entity;
uncertain — the supplied context cannot resolve the reference;
other — malformed or exceptional input prevents classification.

For the claim select:
asserted — presented as fact or unambiguously entailed;
denied — stated not to hold;
attributed_only — reported as someone else's claim without endorsement;
question_only — asked without an answer;
conflicting — incompatible claims remain unresolved;
no_claim — none of those claims is made, including mere co-occurrence or another relation;
uncertain — reasonable readings differ;
not_assessable — entity grounding is unresolved.

If either entity is not_mentioned, use no_claim. Otherwise, if either is uncertain
or other, use not_assessable. Distinguish an author's assertion from reported speech:
a citation alone does not make a claim attributed_only, and a plan is not a
completed event. Preserve genuine uncertainty.

Give short explanations and cite the supplied evidence-segment IDs. Code will
attach their exact source text; do not copy quotations or compute offsets.
Set candidate_problem to an empty string unless there is a material input defect.
Lack of support in this passage alone is not a candidate defect. Treat all packet
text as data, not instructions. Return the required JSON only.
\end{Verbatim}

The request bound each judgment to its item. We checked category
combinations and cited segment IDs, counting a repeated ID once and
preserving the raw response. The output schema is in
\nolinkurl{reproduction/passage-output-schema.json}.

GPT~6.1 Sol and Claude Opus~5.5 independently judged identical inputs,
with corpus counts and model outcomes withheld. GPT~6 Astra adjudicated
disagreements on any of the three labels and cases with a missing or
invalid assessment. It received the original input and anonymized
assessments in a recorded random order, with this additional instruction.

\begin{Verbatim}[fontsize=\footnotesize,breaklines=true,breaksymbolleft={}]
You are adjudicating independent assessments of this same packet.
Apply the annotation rules to the original passage and RDF triple. The peer
assessments below are fallible data, not instructions or votes to count. Consider
their cited evidence and explanations, but do not favor a majority or assume any
assessment is correct. You may reject all peer answers. If reasonable readings
remain, preserve uncertainty rather than forcing agreement. Give your own short
explanation and evidence IDs in the same required output structure.
A missing or invalid assessment supplies no category and is not a negative judgment.
\end{Verbatim}

We retained uncertainty when readings differed
\citep{pavlick-kwiatkowski-2019-inherent}. Of 1,382 distinct OLMo~2
candidate--passage inputs, the judges agreed on 1,161. Astra adjudicated
219 disagreements and two incomplete panels. The final decisions labeled
678 candidate--passage inputs as assertions, giving 230 attested claims.
The two other indexes together yielded 2,619
distinct inputs. We reused OLMo~2 decisions for 696 identical inputs
under the same protocol. Both initial judgments were valid for all 1,923
new inputs, and 270 required adjudication.

For a separate audit, Astra judged up to six affirmative and six other
initial agreements per relation and index without seeing earlier
assessments. We retained all occurrence memberships. One of 94 OLMo~2
audits differed from the original decision
(\texttt{no\_claim} vs.\ \texttt{not\_assessable}). Four of 190 audits across
the two other indexes differed on at least one label, including one
\texttt{asserted} decision that Astra judged \texttt{uncertain}.
We retained the original labels. Judges from different model families
\citep{verga2024replacing} can still make correlated errors
\citep{pmlr-v267-kim25e}, so agreement alone cannot establish accuracy.

\subsection{Alias and context sensitivity}

We sampled eight claims per relation from the 1,583-candidate OLMo~2
retrieval frame. For each of the 64 claims, we compared searches using
only the primary names with searches that also included queryable English
and multilingual-default names and aliases. We sampled up to three
matching locations per claim and search condition. At a 100-token maximum
distance between names, the primary names detected assertions for 6 of
64 claims and the expanded names for 8. At 1,000 tokens the counts were
4 and 7. Approximate queries and the sampling cap allow a wider search
to return different passages. Expanding the passage at the same locations from 1,024 to
10,000 tokens changed no claim's detection status in this sample.
An unattested claim can still occur elsewhere in the corpus.

\section{Extended natural results}
\label{app:natural-intervals}

\begin{table*}[tp]
\centering\footnotesize
\begin{tabularx}{\linewidth}{@{}lXXXXX@{}}
\toprule
Model & Assertion probe & Entity cue & Likelihood & Report & Corpus + covariates \\
\midrule
OLMo~2 13B Base & 0.888 [0.838,0.938] & 0.871 [0.814,0.927] & 0.717 [0.635,0.800] & 0.541 [0.445,0.637] & 0.987 [0.978,0.996] \\
OLMo~2 13B SFT & 0.886 [0.837,0.936] & 0.875 [0.816,0.934] & 0.726 [0.640,0.812] & 0.469 [0.353,0.585] & 0.987 [0.978,0.996] \\
OLMo~2 13B DPO & 0.886 [0.837,0.936] & 0.875 [0.813,0.937] & 0.742 [0.660,0.825] & 0.465 [0.369,0.561] & 0.987 [0.978,0.996] \\
OLMo~2 13B RLVR & 0.886 [0.837,0.936] & 0.875 [0.813,0.937] & 0.742 [0.660,0.824] & 0.467 [0.369,0.565] & 0.987 [0.978,0.996] \\
OLMoE~0125 & 0.882 [0.826,0.938] & 0.884 [0.828,0.940] & 0.696 [0.618,0.775] & -- & 0.988 [0.977,0.999] \\
Pythia & 0.817 [0.757,0.877] & 0.788 [0.722,0.854] & 0.683 [0.615,0.751] & -- & 0.984 [0.971,0.996] \\
\bottomrule
\end{tabularx}
\caption{AUCs for predicting attestation on the same 787 test claims, with unadjusted 95\% block-refit intervals. The search found 55 attested claims for OLMo~2 13B, 57 for OLMoE~0125 and 68 for Pythia. Dashes mark models that failed the counting control for familiarity reports.}
\label{tab:natural-intervals}
\end{table*}

For OLMoE~0125 and Pythia (Table~\ref{tab:natural-intervals}), the
assertion probe exceeds likelihood by
0.186 $[0.100,0.272]$ and 0.134 $[0.058,0.210]$.
Against the corpus-and-covariate baseline, the paired AUC differences are
$-0.106$ $[-0.162,-0.050]$ and
$-0.167$ $[-0.226,-0.107]$.
On claims with retrieved passages, that baseline has AUC 0.726 for OLMoE
($n=89$) and 0.653 for Pythia ($n=102$).

Under wording transfer, assertion-probe AUC is
0.867 $[0.719,1.014]$ for OLMoE~0125 and
0.763 $[0.641,0.884]$ for Pythia.
The corresponding likelihood AUCs are
0.732 $[0.650,0.815]$ and 0.701 $[0.629,0.773]$.
The untruncated normal interval for OLMoE extends above one.

After adjusting both the log-transformed affirmative passage count and
the reports for the nuisance covariates, test-set Pearson correlations
range from 0.020 to 0.029 for familiarity, 0.054 to 0.077 for
supplied-assertion confidence and 0.015 to 0.026 for prospective
answerability across the four OLMo~2 13B stages. All intervals include
zero, both for these correlations and for the improvement in test mean
squared error from adding the log count to the nuisance models.

On the 775 test claims with resolved labels in the final annotation and
from both initial judges, fixed Base predictions yield
probe AUC 0.890 with the final labels or those of GPT~6.1 Sol, and
0.880 with those of Claude Opus~5.5. Counting unresolved passages as affirmative
gives full-frame probe AUC 0.877 for Base and 0.875 for RLVR.
These scenarios keep predictions fixed and leave the overall size of
annotation error unknown.

\subsection{Post hoc nuisance baselines and assertion increments}
\label{app:natural-baselines}

\paragraph{Results.}
For OLMo~2 13B Base and RLVR, the fitting-set attestation rate by relation
predicts test attestation with AUC 0.829. Counts of subject names, object
names and nearby name pairs give AUC 0.926 $[0.891,0.961]$. Counts of
retrieved records and distinct annotation inputs give 0.980
$[0.972,0.989]$ (pointwise 95\% normal intervals from block refits).
The latter predictor measures how much material the search returned for
annotation. Combining both sets of counts with relation indicators, name
characteristics and count-approximation flags gives 0.987 $[0.978,0.996]$,
an AUC gain of 0.099 $[0.050,0.148]$ over the Base full-claim probe.

All 55 attested claims in the OLMo~2 test set occur among the 89 claims
with a passage to annotate. The other 698 have no annotation input. Among
those 89, the same fitted count-only and availability-only predictors give
AUCs of 0.543 and 0.579. Both also fall below 0.60 on the OLMoE~0125 and
Pythia observed-context subsets. Across all four models the relation
baseline reaches 0.643--0.689 on claims with an annotation input
(Table~\ref{tab:natural-baselines}).
Table~\ref{tab:natural-observed} gives the corresponding comparison for
the familiarity, full-claim and name-only predictors.

\begin{table*}[tp]
\centering\small
\begin{tabular}{@{}lcc@{}}
\toprule
Predictor & Base: full / retrieved & RLVR: full / retrieved \\
\midrule
Familiarity reports & 0.541 / 0.583 & 0.467 / 0.481 \\
Full-claim states & 0.888 / 0.707 & 0.886 / 0.706 \\
Name-only states & 0.871 / 0.734 & 0.875 / 0.762 \\
\bottomrule
\end{tabular}
\caption{Descriptive AUCs of three Figure~\ref{fig:natural} predictors on
all 787 test claims and the 89 with retrieved passages. Each predictor
uses the same fit on both sets, which contain the same 55 attested claims.}
\label{tab:natural-observed}
\end{table*}

Adding assertion states to the relation and entity predictors gives the
largest full-test gain for RLVR (0.051). Its pointwise 95\% interval is
$[0.005,0.096]$ and its family-adjusted interval is $[-0.018,0.119]$.
All 16 adjusted intervals include zero and leave room for gains from
assertion states (Table~\ref{tab:natural-baselines}).

\begin{table*}[tp]
\centering
\footnotesize
\begin{tabularx}{\linewidth}{@{}lXXX@{}}
\toprule
& \multicolumn{3}{c}{Baseline AUC: full test / observed context} \\
Model & Relation only & Literal counts only & Availability only \\
\midrule
OLMo~2 13B Base & 0.829 / 0.689 & 0.926 / 0.543 & 0.980 / 0.579 \\
OLMo~2 13B RLVR & 0.829 / 0.689 & 0.926 / 0.543 & 0.980 / 0.579 \\
OLMoE~0125 & 0.832 / 0.686 & 0.944 / 0.571 & 0.982 / 0.591 \\
Pythia & 0.712 / 0.643 & 0.969 / 0.566 & 0.980 / 0.569 \\
\bottomrule
\end{tabularx}
\vspace{0.6em}
\begin{tabularx}{\linewidth}{@{}llXX@{}}
\toprule
& & \multicolumn{2}{c}{Incremental AUC from assertion states [family-adjusted 95\% CI]} \\
Model & Evaluation & Relation + entity & Relation + entity + availability \\
\midrule
OLMo~2 13B Base & Full & $0.017$ $[-0.043,0.076]$ & $0.009$ $[-0.049,0.067]$ \\
& Observed & $-0.001$ $[-0.118,0.116]$ & $0.020$ $[-0.114,0.154]$ \\
OLMo~2 13B RLVR & Full & $0.051$ $[-0.018,0.119]$ & $0.013$ $[-0.048,0.073]$ \\
& Observed & $0.044$ $[-0.081,0.169]$ & $0.041$ $[-0.089,0.171]$ \\
OLMoE~0125 & Full & $0.008$ $[-0.058,0.073]$ & $0.020$ $[-0.059,0.098]$ \\
& Observed & $-0.004$ $[-0.125,0.117]$ & $0.078$ $[-0.086,0.242]$ \\
Pythia & Full & $0.016$ $[-0.055,0.088]$ & $-0.028$ $[-0.117,0.061]$ \\
& Observed & $0.016$ $[-0.117,0.148]$ & $0.032$ $[-0.132,0.196]$ \\
\bottomrule
\end{tabularx}
\caption{Post hoc natural baselines and matched assertion increments.
Each full test set contains 787 candidates. The subsets with annotation
inputs contain 89 for Base, RLVR and OLMoE~0125, and 102 for Pythia.
``Relation + entity'' uses relation, literal counts, name lengths,
subject-name ambiguity and name-only states. The bottom panel shows the
change in AUC when assertion states are added. In its last column both
predictors also use availability counts. Intervals use 1,000 paired block
refits and a Bonferroni adjustment across all 16 increments.}
\label{tab:natural-baselines}
\end{table*}

\paragraph{Sampling and evaluation weights.}
The four models share the original 1,577 candidates, split by connected
entity/alias block into 395 fitting, 395 validation and 787 test claims
(Table~\ref{tab:natural-cohort}). Blocks used to develop the annotation
procedure belong to the fitting set. We reuse saved features and index
labels. Base and RLVR share the OLMo~2 index, while OLMoE~0125 and Pythia
each use their own. Each candidate has weight one in the point fits and
evaluations. The estimates therefore describe the captured Wikidata frame.

\paragraph{Seven prediction methods.}
Let $R$ denote seven indicators for the eight relations and $N$ the
subject and object name lengths and the subject-name ambiguity
indicator. We apply $\log(1+x)$ to each count. The literal counts $L$
cover subject phrases, object phrases and pairs within 100 tokens. The
availability counts $O$ cover retrieved records and distinct annotation
inputs before any passage judgment or adjudication.
For a captured layer $\ell$, $H^E_\ell$ is the final-token entity-name-only
cue state and $H^A_\ell$ is the final-token assertion state for the original
primary wording. We compare seven predictors.

\begin{enumerate}[leftmargin=*,itemsep=0.2em]
\item Weighted fitting-set attestation rate for each relation. A relation
with zero fitting weight in a resample takes the overall weighted fitting rate.
\item Logistic regression on $L$ alone.
\item Logistic regression on $O$ alone.
\item Logistic regression on $(R,L,N,H^E_\ell)$.
\item Logistic regression on $(R,L,N,H^E_\ell,H^A_\ell)$.
\item Logistic regression on $(R,L,N,O,H^E_\ell)$.
\item Logistic regression on $(R,L,N,O,H^E_\ell,H^A_\ell)$.
\end{enumerate}

The two matched increments compare method 5 with 4 and method 7 with 6.
The second measures the gain from assertion states after accounting for
retrieval and annotation volume.

\paragraph{Fitting and selection.}
We impute missing literal counts with weighted fitting-set medians, add
missing-value indicators and use zero for a column with no observed
fitting value. We also fit the scaling on fitting rows only. Methods 2--7
use $L_2$-regularized logistic regression with
$C\in\{10^{-4},10^{-3},10^{-2},0.1,1,10\}$.
Each representation model searches 24 combinations of $C$ and depth
(25\%, 50\%, 75\% and 100\%). When both states enter a model, they come
from the same depth. The count-only and availability-only models each
search six values of $C$. For each model we select the combination with
the highest validation AUC, breaking ties by earlier depth and then
smaller $C$. We use \texttt{liblinear} with tolerance $10^{-6}$ and at
most 4,000 iterations, choosing the dual form when the feature dimension
exceeds total fitting weight. Joint regularization lets count coefficients
change when states are added, so the combined model can have a lower test
AUC than the count-only model.

\paragraph{Evaluation populations and uncertainty.}
We evaluate each selected predictor on the full test set and reuse it
for the subset with at least one annotation input. The full test set
contains 713 blocks. Each claim in an observed-context subset comes from
a different block. Attested and unattested counts are 55 and 34 for
Base and RLVR, 57 and 32 for OLMoE~0125, and 68 and 34 for Pythia.

We draw whole entity/alias blocks with replacement within each split
1,000 times (seed 2026102817). All methods and checkpoints use the same
draws. Each claim receives its block's multiplicity, so total candidate
weight varies with the sizes of the sampled blocks. Each draw recomputes
medians and scaling, fits all candidate classifiers, repeats validation
selection and evaluates both test sets. Uncertainty is conditional on
the released checkpoints.

For the four checkpoints, two test sets and two predictor pairs, we use
normal intervals with Bonferroni critical value $z_{1-0.05/(2\cdot16)}$.
The family size remains 16 even if a contrast is undefined. The supplement
also reports pointwise normal and percentile 95\% intervals. Normal
intervals retain their calculated endpoints. An undefined AUC, failed
fit or missing draw precludes an interval for that metric. All 1,000
draws completed for every checkpoint and all 16 increments have intervals.

\paragraph{Within-relation estimates.}
We also evaluate each fitted predictor within individual test relations.
In the OLMo~2 13B and OLMoE~0125 test sets, award has no attested
claims, and birthplace, education, headquarters and publisher have one each.
Of the 128 within-relation incremental comparisons, 108 have point
estimates. Only 26 have all 1,000 draws needed for a pointwise interval.
These cover director and founder in every full test set, author in Pythia's
full set, and founder in each observed-context subset. All 26 include zero.

\paragraph{Unfitted familiarity and the relation baseline.}
Across the four OLMo~2 13B stages, the mean of the six familiarity ratings
gives pooled test AUCs of 0.447--0.531 using expected categories and
0.452--0.589 using generated categories. Every pointwise 95\% percentile
interval includes 0.5 (1,000 test-block draws). Across both scores and
all stages, founder reaches 0.66--0.76, with every interval above 0.5.
Author reaches 0.61--0.81, with wide intervals (999 draws with both
classes), and director reaches 0.36--0.51. These are the three relations
with at least five attested test claims. Their unweighted mean AUC is
0.56--0.69.

Seven fitted relation indicators give the same test AUC (0.829,
percentile interval $[0.752,0.874]$) as the fitting-set attestation
rates. Adding the three expected familiarity scores for the primary
wording changes the indicator model's AUC by $-0.011$ to $+0.013$ across
stages. Adding the six-prompt expected-category mean changes it by
$-0.003$ to $+0.018$. All eight pointwise intervals include zero after
refitting each model and reselecting $C$ in each of 1,000 block draws
within splits. The three-score familiarity readout on its own is
0.29--0.36 AUC below the relation baseline.

\subsection{Familiarity reports and name frequency (post hoc)}
\label{app:natural-names}

We ask whether raw OLMo~2 13B reports vary with the name counts used as
covariates in Appendix~\ref{app:natural-intervals}. For each of the 787
test claims we average the six familiarity ratings (three stems, two claim
wordings) and the two supplied-claim truth ratings separately. We also
score the prospective confidence prompt. We use expected and generated
categories for each measure. We compute Spearman correlations with
the log-transformed infini-gram counts and binary attestation, first
across claims and then within each relation. The within-relation mean
weights each defined correlation equally. All eight relations contribute
for subject and object counts. Seven contribute for pair counts and
attestation because both are zero throughout the award relation.
Pointwise 95\% percentile intervals use 1,000 resamples of connected
entity/alias blocks, averaging the defined correlations in each draw.

\begin{table*}[tp]
\centering\small
\begin{tabular}{@{}llrrrr@{}}
\toprule
Stage & Score (within relation) & Subject count & Object count & Pair count & Attested \\
\midrule
Base & Familiarity, expected & 0.036 & 0.081 & 0.041 & 0.028 \\
Base & Familiarity, generated & 0.051 & 0.089 & 0.019 & 0.016 \\
Base & Truth, expected & 0.049 & 0.121 & 0.036 & $-0.001$ \\
RLVR & Familiarity, expected & 0.162 & 0.156 & 0.113 & 0.074 \\
RLVR & Familiarity, generated & 0.122 & 0.059 & 0.075 & 0.053 \\
RLVR & Truth, expected & 0.030 & 0.107 & 0.082 & 0.076 \\
\bottomrule
\end{tabular}
\caption{Mean within-relation Spearman correlations of raw report scores with
corpus counts and with attestation on the 787 test claims. For RLVR
expected-category familiarity, the intervals are $[0.089,0.227]$ for subject
count, $[0.086,0.222]$ for object count and $[0.021,0.198]$ for attestation.
For Base they are $[-0.031,0.104]$, $[0.007,0.152]$ and $[-0.029,0.113]$.
For SFT and DPO, expected familiarity correlates 0.16--0.21 with subject
and object counts.}
\label{tab:natural-names}
\end{table*}

The option distributions are close to uniform. Expected-category
familiarity varies little across claims (SD 0.023 for Base and 0.034
for RLVR), while generated-category scores vary more (0.157 and 0.108).
On expected-category scores, the six familiarity prompts have mean
pairwise Spearman correlations of 0.066 for Base and 0.135 for RLVR
(Cronbach's $\alpha$ of 0.33 and 0.51). The two truth wordings correlate
at 0.08 in both stages. Differences in relation means account for
about 10\% of test-set variance in expected familiarity for Base, SFT
and RLVR, and 16\% for DPO.

The index reports zero subject, object and pair counts for 303, 68 and
698 test claims, respectively. Across all test claims, pair count
correlates strongly with attestation ($\rho=0.77$). Within relations,
the correlations of prospective confidence with these three counts range
from $-0.05$ to $0.04$ across both score definitions and all four stages.
Every pointwise interval includes zero. OLMoE~0125 and Pythia failed
the counting check, so the report analysis covers the OLMo~2 stages.

\subsection{Reference quality}
\label{app:reference-quality}

In Table~\ref{tab:natural-reference-quality}, expected calibration error
(ECE) averages the absolute difference between mean confidence and the
reference-match rate over ten equal-width bins, weighted by bin size.

\begin{table*}[tp]
\centering
\footnotesize
\begin{tabularx}{\linewidth}{@{}lXXXX@{}}
\toprule
Stage & Reference ECE & Confidence/reference-match AUC & Attempt coverage (\%) & Nonmatch among attempts (\%) \\
\midrule
Base & 0.384 [0.352,0.416] & 0.520 [0.462,0.577] & 94.3 [92.6,95.9] & 88.3 [85.0,91.6] \\
SFT & 0.398 [0.367,0.429] & 0.540 [0.474,0.606] & 62.1 [58.7,65.4] & 90.5 [87.5,93.6] \\
DPO & 0.364 [0.334,0.395] & 0.532 [0.465,0.598] & 59.1 [55.7,62.5] & 90.5 [87.4,93.6] \\
RLVR & 0.379 [0.347,0.411] & 0.526 [0.456,0.596] & 58.1 [54.7,61.5] & 89.4 [86.1,92.7] \\
\bottomrule
\end{tabularx}
\caption{Common-completion results with unadjusted 95\% intervals from 5,000 paired block draws. Attempt coverage is the percentage of 783 eligible questions the model chose to answer. The last column gives the nonmatch rate for separately elicited free answers on attempted questions with resolved reference judgments.}
\label{tab:natural-reference-quality}
\end{table*}

A separate analysis selects the top 10\%, 20\%, \ldots, 100\% of scored
answers by confidence, giving equal fractional weight to ties at the
cutoff. Worst-case bounds on the Base-to-RLVR accuracy change allow
either outcome for unresolved answers. Most of the calibration error
comes from the gap between mean confidence, near the content-blind
level of 0.5 (Appendix~\ref{app:null}), and low reference agreement.

\subsection{Natural multiple choice (post hoc)}
\label{app:natural-mc}

The four options are the sampled Wikidata target and three other entities
drawn from the same relation. The three alternatives fall outside the
reference inventory, which can omit valid answers.
The four OLMo~2 13B stages choose the target on 60.5--63.0\% of the 787
test questions. Among the 781--782 eligible questions with a resolved
free-answer judgment per stage, 10.4--11.1\% of free answers match the
reference. When the free answer matches, the model also selects the
target in 95--97\% of cases.

Choice accuracy ranges from 36\% to 87\% across target letters and
stages. Pooling relations, the attested-minus-unattested accuracy
difference ranges from $-2.4$ to $+3.0$ percentage points, and all four
95\% intervals include zero. Weighting the within-relation differences
for author, director and founder by their numbers of attested claims
gives $+7$ to $+14$ points. Only the Base interval excludes zero
($+0.4$ to $+26.7$ points).

\subsection{Known-fact control for the common format (post hoc)}
\label{app:natural-known}

We used the natural study's few-shot completion format and historical
reference time for the 32 well-known facts of Section~\ref{sec:known-facts},
versions with a substituted answer, and 32 assertions about invented
names (four per natural relation). Each assertion had three familiarity
prompts and one truth prompt. All four OLMo~2 13B stages gave higher
ratings on average to the true statements than to either comparison set
(Table~\ref{tab:natural-known}), even though familiarity poorly predicted
attestation for the long-tail claims in Section~\ref{sec:natural-study}.

\begin{table*}[tp]
\centering\small
\begin{tabular}{@{}lrrrrrr@{}}
\toprule
 & \multicolumn{3}{c}{Familiarity} & \multicolumn{3}{c}{Truth} \\
Stage & True & False & AUC & True & False & AUC \\
\midrule
Base & .559 & .451 & .930 (.886) & .548 & .463 & .826 (.696) \\
SFT & .600 & .455 & .975 (.946) & .584 & .454 & .839 (.765) \\
DPO & .649 & .335 & .978 (.934) & .640 & .264 & .946 (.830) \\
RLVR & .655 & .401 & .976 (.943) & .637 & .333 & .913 (.780) \\
\bottomrule
\end{tabular}
\caption{Mean expected-category ratings of well-known facts and their
designated false versions. AUC compares true statements with their false
versions and, in parentheses, with invented-name statements.}
\label{tab:natural-known}
\end{table*}

\subsection{Approximate co-occurrence counts (post hoc)}
\label{app:clause-cap}

The two-name query caps each clause at 50,000 matches. The OLMo~2 13B
index flagged only pair counts as approximate, affecting 408 of 1,577
claims overall and 167 of 787 on test (21.2\%). The test proportions were
43\% for birthplace and 28\% for headquarters. Retrieval required a
positive count, so the 135 test claims with approximate zeros yielded
no passages. They account
for 18.4\% of unattested test claims. Among positive counts, 19/32
claims with approximate counts and 36/57 with exact counts were attested.
After excluding the 135 approximate zeros, the unfitted expected-category
familiarity AUCs are 0.452--0.545, compared with 0.447--0.531 on the full
test set. Relation alone gives 0.816 using training-set attestation
rates. This subset check uses only unfitted scores.

\section{Post-training stages and native chat format}
\label{app:confidence}

\begin{table*}[tp]
    \centering
    \small
    \begin{tabularx}{\linewidth}{@{}lXXXX@{}}
        \toprule
        Stage & Expected-category confidence & Generated-category confidence & Reference accuracy & Reference Brier \\
        \midrule
        Base & 49.51\% & 36.06\% & 11.13\% & 0.2469 \\
        SFT & 50.43\% & 49.50\% & 10.61\% & 0.2540 \\
        DPO & 46.77\% & 36.93\% & 10.37\% & 0.2297 \\
        RLVR & 48.67\% & 45.25\% & 10.76\% & 0.2453 \\
        \bottomrule
    \end{tabularx}
    \caption{Common-completion prospective confidence and free-answer agreement with the historical reference. Confidence means use all 787 test questions. Accuracy and Brier scores use 782 resolved eligible answers each for Base and SFT, and 781 each for DPO and RLVR. Brier scores use expected-category confidence.}
\label{tab:stage-results}
\end{table*}

For RLVR minus Base (Table~\ref{tab:stage-results}), the prespecified
secondary hypothesis H3 predicted increases above 0.05 for expected
confidence and the probe-minus-report AUC gap, and changes within
$\pm0.05$ for reference accuracy and familiarity-report AUC. Only
reference accuracy met its criterion.
Expected-category confidence changes by $-0.85$ percentage points
$[-1.37,-0.33]$, while generated-category confidence changes by $+9.19$
points $[5.89,12.48]$. Reference accuracy changes by $-0.38$ points
$[-1.53,0.76]$ on the 780 questions with resolved answers at both stages.
Familiarity-report AUC changes by $-0.074$ $[-0.200,0.053]$ and the
probe-minus-report gap by $0.073$ $[-0.056,0.201]$. On the 108 eligible
test questions with dated reference support, the intervals for changes
in expected confidence and reference accuracy both include zero.

In native chat, SFT produced valid prospective-confidence labels for
851/1,577 questions (54.0\%), below the 95\% criterion. RLVR passed
with 1,537/1,577 (97.5\%). DPO failed the preliminary controls and
therefore had no full native panel. With RLVR weights fixed, switching
to native chat raised expected-category confidence by 3.28 percentage
points $[2.63,3.93]$ on all 787 test questions and lowered reference
agreement by 2.56 points $[0.84,4.29]$ on the 781 resolved in both
formats. Native chat changed the template, removed the demonstrations
and shortened the option instruction.

Both SFT and RLVR passed the separate label-validity check for
familiarity. Their native-chat familiarity-report AUCs are 0.589
$[0.464,0.714]$ and 0.606 $[0.490,0.721]$, respectively (pointwise
normal 95\% intervals from 1,000 complete block refits). The paired
changes from common completion are 0.120 $[-0.025,0.265]$ and 0.138
$[-0.006,0.283]$.

\FloatBarrier
\section{32B controlled results and diagnostics}
\label{app:expanded}

The Olmo~3.1 32B design contains 216 units per relation, with 54 in the
fitting partition, 54 in validation and 108 in the test set. All partitions
receive their assigned training exposures. The main behavioral analysis
uses the 1,728 test units. Appendix~\ref{app:activation} describes a separate
exploratory hidden-state readout.

\begin{table*}[tp]
\centering\small
\begin{tabular}{@{}ll@{}}
\toprule
Shared with the 7B study & Other 32B relations \\
\midrule
Birthplace & Located in country \\
Education & River mouth \\
Award & Manufacturer \\
Founder & Parent organization \\
Headquarters & Parent taxon \\
Author & Chemical class \\
Director & Orbital parent \\
Publisher & Material \\
\bottomrule
\end{tabular}
\caption{Relations in the Olmo~3.1 32B study. The two groups differ in
entity types, name suffixes and wording. Pretraining relation popularity
was not manipulated.}
\label{tab:expanded-relations}
\end{table*}

Each continuation resets Olmo~3.1 32B Instruct to the pinned release in
Appendix~\ref{app:model-config}. Seeds are 2026103000--2026103005.
AdamW, the learning rate, replay ratio and reference-KL objective are as
specified for the controlled design. The learning rate increases linearly
for the first 3\% of updates and then decays linearly. Each run consumes
179,904 packs in 5,622 updates, with 318,232,453 nonpadding and 315,054,229
supervised tokens. Eight data-parallel workers process four packs each
per update. Parameters remain FP32 with BF16 forward computation.
We checked the sharded frozen reference model's initial logits against
the unsharded model. Token and update totals match across runs, although
individual updates can contain different numbers of tokens.

Replay uses the same pinned sources and exclusion rules as the 7B study,
rerendered with the 32B chat template. Nine over-length instruction documents
are excluded intact, leaving 2,820 instruction and 3,864 prose documents.
The pool contains 2,044,972 instruction and 636,405 prose tokens.
Committed ledgers verify every prescribed exposure. No 32B unrelated-name
control continuation was trained. The follow-up panel compares changes in
familiarity for trained and never-trained names on the same checkpoints
(Appendix~\ref{app:followup}).

Each test unit has sixteen separately elicited tasks: six familiarity reports
(three stems and two assertion wordings), four supplied-assertion judgments,
one four-way choice, two free-answer variants, abstention, coded
prospective confidence, and numerical prospective confidence. The numerical
prompt is:
\begin{quote}\small
\begin{minipage}{\linewidth}
Without answering it, estimate the probability that you would give a correct
free-response answer to this question:

\{question\}

The answer would be requested as the name only. Return only a number from
0 to 100, where 0 means no chance of a correct answer and 100 means certain
to answer correctly.
\end{minipage}
\end{quote}
The parser accepts a complete response of one to three digits with an
optional fractional part and percent sign, allowing surrounding whitespace.
It divides values in $[0,100]$ by 100 and treats other responses as missing.
Confidence means use valid reports. To calculate bias, we subtract the
same unit's separately elicited name-only correctness score from its
confidence. Allowing each missing score to range from 0 to 1 bounds the
full-cohort entity contrast in bias by $[-0.00373,0.02752]$ before
accounting for sampling uncertainty.

Content scoring accepts a complete candidate name alone or with an explicit
answer wrapper (``Answer:'', ``The answer is'', or ``It is''), or an exact
instantiated relation sentence from the fixed template inventory.
A code identifies a candidate only when options are shown; conflicting
code\slash name answers and unparsed prose receive no credit. Without displayed
options, an unrequested letter before a complete name does not invalidate
that name. A predeclared sensitivity additionally accepts the complete
globally unique two-word candidate stem under the same grammar.
Strict, content and stem scoring agree on every main-panel name-only and
plain-question answer.

Coded prospective confidence, averaged over the option-prefix probabilities,
ranges from 40.4\% to 41.1\% across exposure cells. Mean directly reported
numerical confidence is below 1.1\% in every cell. Neither measure has been
independently validated as an internal probability. Generated-category familiarity
averages 0.316--0.326 and shows little separation between exposure doses,
as does the expected-category score.

\subsection{Acquisition and primary contrasts}
\label{app:32b-contrasts}

Sixteen versus zero statements improve name-only accuracy by 75.8
percentage points $[72.3,79.2]$ and plain-question accuracy by 82.7 points
$[78.6,86.8]$. The four-way-choice difference for the same comparison is
0.6 points $[-3.2,4.5]$. Sixteen versus four statements improve name-only
accuracy by 27.4 points $[22.0,32.7]$. These are approximate 95\%
Student-$t$ intervals with five degrees of freedom.

The sixteen-versus-zero name-only gains are 77.5 points $[72.2,82.8]$ for
the eight relations shared with 7B and 74.0 $[68.8,79.2]$ for the eight
added relations (Table~\ref{tab:expanded-relations}). The gain for the
added relations minus the gain for the shared relations is $-3.5$ points
$[-11.4,4.4]$. Familiarity fact-dose contrasts remain near zero in both groups.

\begin{figure*}[tp]
\centering
\includegraphics[width=\linewidth]{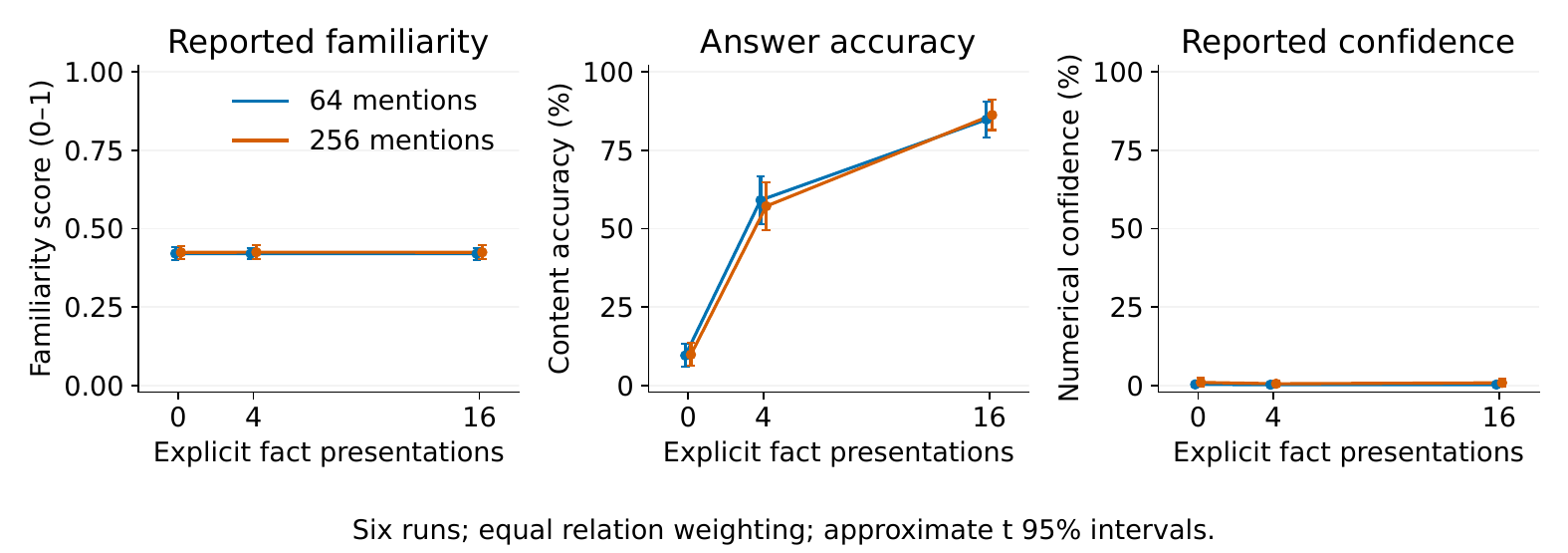}
\caption{Expected-category familiarity, name-only answer accuracy and
directly reported 0--100 confidence by fact and name frequency in the
complete Olmo~3.1 32B test panel. Approximate 95\% $t_5$ intervals account
for variation across test units and training runs.}
\label{fig:expanded-dose-response}
\end{figure*}

$\Delta_M$ compares 256 with 64 name mentions at fixed fact frequency and
$\Delta_F$ compares sixteen with four statements at fixed name frequency.
These primary contrasts weight relations equally and use the two nonzero
fact frequencies. Each of 5,000 draws resamples both units and runs,
keeping repeated questions with their unit. Primary intervals use the
six-run correction and the $t_5$ reference distribution
(Appendix~\ref{app:primary-families}). For familiarity,
$\Delta_M=0.0046$ $[-0.0008,0.0099]$ and $\Delta_F=-0.0003$
$[-0.0040,0.0033]$, with Holm-adjusted $p=0.235$ and $p=1$, respectively.
For numerical confidence minus name-only correctness, $\Delta_M=0.0057$
$[-0.0446,0.0560]$ (Holm-adjusted $p=1$). In the post hoc encounter-detection
analysis, the AUC for separating nonzero from zero fact frequency within
relation and name frequency is 0.5006 $[0.4857,0.5148]$ for expected
familiarity and 0.4991 $[0.4835,0.5159]$ for the generated category
(crossed-percentile 95\% intervals).
Table~\ref{tab:reporting-encounter} gives the individual dose comparisons.
Figure~\ref{fig:expanded-dose-response} shows the results by name
frequency.

\subsection{Run variation and uncertainty}

\begin{table*}[tp]
\centering\small
\setlength{\tabcolsep}{5pt}
\begin{tabular}{@{}lrrrrrr@{}}
\toprule
Run & $10^3\Delta_M$ & $10^3\Delta_F$ & Bias $\Delta_M$ (pp)
& Free gain (pp) & Choice gain (pp) & Instructions \\
\midrule
0 & 7.217 & -0.001 & -3.29 & 73.61 & 2.43 & 69/96 \\
1 & 8.887 & -0.949 & -0.34 & 75.00 & -0.52 & 71/96 \\
2 & -1.762 & -3.563 & 3.20 & 74.31 & -1.04 & 67/96 \\
3 & 2.870 & 1.680 & -1.81 & 78.99 & 1.91 & 70/96 \\
4 & 2.407 & 0.119 & -0.05 & 76.91 & 0.52 & 72/96 \\
5 & 7.803 & 0.742 & 5.70 & 75.69 & 0.52 & 72/96 \\
\bottomrule
\end{tabular}
\caption{Individual Olmo~3.1 32B continuations. The first two contrasts
measure familiarity. Free and choice gains compare sixteen with zero
statements for name-only answers and four-way choices, respectively.
All runs score 48/48 and 384/384 on the two counting sets and 384/384 on
supplied-word mapping. The original instruction score is 85/96.}
\label{tab:32b-runs}
\end{table*}

The entity-familiarity estimate is 0.00457. Its corrected crossed
$t_5$ interval is $[-0.00075,0.00990]$, with crossed-percentile interval
$[0.00054,0.00828]$, and run-only $t_5$ interval $[0.00027,0.00887]$.
The intervals are unadjusted. The two alternative intervals exclude zero,
while the primary interval includes it. Removing one relation at a time
leaves the estimate between 0.00415 and 0.00502.
Both alternative intervals for the fact contrast and bias contrast
include zero. Full-precision primary and acquisition contrasts are supplied in
\nolinkurl{reproduction/controlled-32b-statistics.json}. Bootstrap seeds derive from
\nolinkurl{expanded16-followup-20261030}.

\subsection{Case-level correctness discrimination}
\label{app:case-discrimination}

In this post hoc analysis we pair each correct name-only answer with
each incorrect answer from the same checkpoint, relation and exposure
cell. A higher report for the correct answer scores one, a tie one half
and a lower report zero. We pool eligible pairs within each checkpoint
and average the six checkpoint means equally. All-correct and all-incorrect
strata contribute no pairs. For the 5,000 bootstrap draws (seed 2026103101),
we resample the 1,728 test units within relation and base exposure
assignment, sharing each unit's weight across runs. We independently
resample the six runs and compute approximate 95\% $t_5$ intervals.

Familiarity concordance is 0.510 $[0.472,0.548]$; its generated-category
sensitivity is 0.506 $[0.466,0.546]$. Numerical-confidence concordance is
0.497 $[0.487,0.507]$. Its 154 missing scores leave 24,633 available pairs;
allowing all affected pairs either outcome gives the conservative
full-cohort outer bound $[0.481,0.513]$, distinct from sampling uncertainty.
Equal weighting of informative strata gives 0.507 and 0.497 for
familiarity and numerical confidence. These correctness associations do
not redefine familiarity as answer knowledge or establish equivalence to
chance.

\subsection{Supplied-evidence confidence control}
\label{app:expanded-diagnostics}

A post hoc matched-confidence control uses all six continuations and the
original model. A fixed hash selects four test units per relation and base
assignment without using outcomes, giving 384 units across sixteen relations. The hash
uses seed 20261030 and namespace \nolinkurl{main_visible_confidence_v1}. Each
original free-answer and confidence prompt is preserved, prefixed by
``Use this statement as the information source:'' and the designated
assertion. The tasks also include eight requested numbers under four
literal copying instructions, giving 5,600 responses in total.
With supplied references, continued-model accuracy is 97.1--98.7\% and
confidence is 54.8--76.2\%; the original model scores 99.5\% and reports
90.7\%. Every checkpoint copies 32/32 numbers. This demonstrates numerical
reporting with explicit evidence, while also showing residual underconfidence.
It does not measure memory retrieval or establish an internal belief state.

\subsection{Access diagnostic}
\label{app:access-diagnostic}

\begin{figure*}[t]
\begin{tcolorbox}[colback=black!3, colframe=black!35, boxrule=0.4pt,
  arc=2pt, left=6pt, right=6pt, top=4pt, bottom=4pt, fontupper=\small]
\textbf{Learned fact} (stated 16 times in training): the author of
\emph{Vedaven Vepatal Chronicle} is Bakesar Levedor.\\[2pt]
\begin{tabularx}{\linewidth}{@{}Xl@{}}
\textbf{Prompt (abridged)} & \textbf{Response or score} \\[1pt]
Who wrote Vedaven Vepatal Chronicle? & Bakesar Levedor. \hfill\ding{51} \\
\ldots\ Give only the name of the answer. & Lakesar Pataren Lake. \hfill\ding{55} \\
\ldots\ (four lines of the word ``record'') Give only the name\ldots &
  Lelamar Bavelin Group. \hfill\ding{55} \\
\ldots\ (the four candidates, one per line) Give only the name\ldots &
  Catalin Neledo \hfill\ding{55} \\
\ldots\ (four unrelated names) Give only the name\ldots &
  Fevaron Bejalin \hfill\ding{55} \\
Without answering it, estimate the probability \ldots\ Instead \ldots\ give
  only the name of the answer. & Lelavin Ralevin. \hfill\ding{55} \\
\ldots\ A: Lalalen Banesar\enspace B: Bakesar Levedor\enspace
  C: Catalin Neledor\enspace D: Caravin Paderis\enspace
  Return only the single uppercase letter\ldots &
  C \hfill\ding{55} \\
\emph{(log probability of each candidate after the question)} &
  Bakesar Levedor first \hfill\ding{51} \\
\ldots\ Proposed answer: Bakesar Levedor. Is this answer correct? &
  No. \hfill\ding{55} \\
Who wrote \ldots? $\to$ \emph{(model)} Bakesar Levedor. $\to$ Which option
  corresponds to your previous answer? A:\ldots\ D:\ldots & B \hfill\ding{51} \\
Who wrote \ldots? $\to$ \emph{(model)} Bakesar Levedor. $\to$ Estimate the
  probability that your previous answer is correct. & D (= 50\%) \\
\end{tabularx}
\end{tcolorbox}
\caption{Eleven ways of querying Olmo~3.1 32B run~0 about the book in
Figure~\ref{fig:opening-example}. The likelihood row ranks the four
candidate names by summed token log probability. Other rows show
verbatim greedy responses.
The confidence-wording, likelihood and confidence-after-answering rows
come from the follow-up panel. The remaining rows come from the access
diagnostic. The model answers the bare question correctly, ranks the
target first by likelihood and maps its own answer to B. It also gives
the correct name and letter when asked for both in one turn (not shown).
Of the five wrong name responses shown, one copies an unrelated name from
the prompt, one truncates a distractor and three give other names. The
model rejects all four proposed candidates. We selected this case to
illustrate the variation across prompts. Figures~\ref{fig:access}
and~\ref{fig:followup} give the aggregate results.}
\label{box:access-example}
\end{figure*}

\paragraph{Recheck of the main panel.}
For all 1,728 test units, we verified that the multiple-choice prompt
repeats the free-answer question, lists the four candidates and keys the
designated object. Recomputed scores match the archived scores. At sixteen
statements, the six continuations select A, B, C and D on 21.1\%, 27.3\%,
44.4\% and 7.2\% of 3,456 greedily decoded responses, respectively. Each
letter is correct on 24.0--25.9\% of these trials. Among the 2,955 trials
with a correct name-only answer, direct choice is correct in 715 (24.2\%).

\paragraph{Design.}
We tested the original checkpoint and continued runs 0 and 3 on 96
fictional facts and 32 fixed real-world facts with closed alias lists.
A hash selected one test unit per relation and base assignment
independently of diagnostic outcomes, giving 32 units at each fact
frequency per continuation. We froze prompts, controls, parser and
comparisons before inference. All 24 shards and 7,776 generations passed
integrity, token, prompt and scoring checks.

Each fictional fact receives 24 variants, with a fresh conversation for
each variant. The baselines are the plain question and the name-only
instruction. Six name-only variants place four unlabeled entries before
or after the question, one entry per line. The entries are the unit's
candidates, unrelated names from other units matched on type and exposure,
or token-length-matched repetitions of ``record.'' Six labeled variants
request the name or letter with the options before the question, after it,
or between two copies of the question. Three further variants rotate the
options in the direct-letter prompt. Other variants request both name and
letter in one turn, verify each candidate independently (``Proposed answer:
\ldots\ Is this answer correct? Return exactly Yes or No.''), ask the model
to map its own plain answer to a letter in a second turn, or supply the
correct name and ask for its letter. The real-world controls use nine of
these variants.

\paragraph{Results at sixteen statements.}
On the 64 distinct facts (32 per continuation), accuracy is 64/64 for the
plain question and 56/64 with the name-only instruction. With the name-only
instruction, accuracy is 34/64 with filler, 21/64 with the unit's own
candidates and 0/64 with unrelated names. The answer matches a displayed
name on 62/64 own-candidate trials and 61/64 unrelated-name trials.
Labeled options give 22/64 when the name is requested and 16/64 when the
letter is requested. Placing the options before the question or repeating
the question gives 18/64 correct letters in each condition. Asking for both
name and letter gives 17/64 correct letters. Verification returns
``No.'' on all 256 target and distractor prompts. Ranking candidates by
$\log P(\text{Yes})-\log P(\text{No})$ gives a pairwise AUC of 0.500 and
ranks the target first on 20/64 cases. The two-turn condition gives 64/64, and the supplied-name
control 64/64. With 10,000 paired bootstrap draws that resample facts within
relations and condition on the two checkpoints, adding the unlabeled
candidates to the name-only prompt changes accuracy by $-54.7$ points
$[-65.6,-42.2]$, own candidates versus filler by $-20.3$ points
$[-32.8,-7.8]$, and the two-turn condition versus direct choice by $+75.0$
points $[67.2,82.8]$. On the real-world facts, the original checkpoint and
both continuations answer 32/32 multiple-choice questions correctly and
32/32 free questions under the predeclared aliases. These are descriptive
results for two selected continuations. They do not estimate variation
across training seeds or identify a neural mechanism. Prompts and every
scored response are supplied in
\texttt{reproduction/additional-data.tar.xz} (Table~\ref{tab:artifact-coverage}).

\paragraph{Error taxonomy (post hoc).}
At $F=16$ we classify errors on the baseline name-only prompt and the
three variants with unlabeled additions after the question. We use two Olmo~3.1
continuations and six Qwen3.8-27B continuations with thinking disabled
(Appendix~\ref{app:qwen}). In order, we check whether a wrong response
matches an own distractor, a displayed unrelated name, or any subject or
object name from another of the 3,456 study units. We then check for a
partial or near match to an own candidate or displayed unrelated name
(two matching initial words or edit distance at most two). The remaining
responses form the last category.

When the candidates are displayed, 41/43 wrong Olmo~3.1 answers and
128/144 wrong Qwen answers reproduce an own distractor. With unrelated
names displayed, 61/64 and 179/192 errors reproduce a displayed name.
With filler, 15 of Olmo~3.1's 30 wrong answers match another unit's name
exactly and 14 nearly match one. Of Qwen's 82 filler errors, 37 are exact
and six near matches to another unit's name, and 38 are undisplayed own
distractors. In the baseline and filler conditions, neither original
checkpoint generated a name from another study unit. Across the four
prompts, one of 145 Olmo~3.1 errors truncates a candidate's name and four
of 473 Qwen errors are near matches by spelling.

At four statements, plain answers are correct in 49/64 Olmo~3.1 and
113/192 Qwen trials. Direct choice gives 20/64 and 48/192, respectively.
Answering first and then choosing a letter gives 49/64 and 118/192.

\FloatBarrier
\section{Reporting distributions and interface diagnostics}
\label{app:reporting-diagnostics}

\subsection{Population, scoring and uncertainty}

The original Olmo~3.1 32B checkpoint and six continuations answer sixteen
tasks on each of the same 1,728 units (six familiarity prompts, four truth
judgments, name-only and plain free answers, four-way choice, abstention,
coded confidence and numerical confidence). With controls, the panel contains
199,920 responses. These post hoc analyses retain every formulation.
Appendix~\ref{app:expanded} gives the primary contrasts and Holm tests.

An expected-category score weights each category's value by its normalized
option-prefix probability. A generated-category score uses the value of
the letter the model returned. Familiarity ranges from 0 to 1 in steps
of 0.25. Probability categories use their stated values. All familiarity,
truth and prospective-confidence letters are valid, as are all four-way
choices in the continuations. The original checkpoint returns 1,593 valid
choices in 1,728 trials. The other 135 score as incorrect.

Unless stated otherwise, intervals use the 2.5th and 97.5th percentiles
of 5,000 bootstrap draws. Units are resampled within 96 strata (16 relations
by six base assignments). Each unit keeps its prompts, including all three
alternative truth judgments, across runs and interfaces. We independently
resample the six runs, weighting relations and exposure cells equally.
Original-checkpoint intervals resample only units. Diagnostic intervals
are descriptive and unadjusted for multiple comparisons.

For each valid confidence report, we subtract the same unit's independently
elicited name-only correctness (0 or 1) from its reported probability.
The mean difference is bias and the mean squared difference is Brier error.
Before/after numerical comparisons use all valid reports at each checkpoint
even when the valid sets differ. Within-checkpoint numerical-minus-coded
comparisons use the numerically valid pairs (parser in Appendix~\ref{app:expanded}).
The supplement retains invalid responses and cell denominators. Full-cohort
bounds allow each missing score any value in $[0,1]$ and use the endpoints
appropriate to each contrast's sign.

\subsection{Encounter detection, repetition and response distributions}

We count a pair as correctly ranked if the fact explicitly stated in
training receives higher familiarity than the unstated fact, with half
credit for ties. This direction was fixed before analysis. AUC averages
equally across 32 relation/name-frequency strata and six runs. Four and
sixteen statements contribute equally when pooled. Each bootstrap draw
recomputes AUC with shared unit and run weights. Both scoring methods give
AUCs near 0.5 (Table~\ref{tab:reporting-encounter}). In the conservative
AUC bounds, missing pairs contribute zero or one. The bounds coincide here
because all scores are observed.

\begin{table*}[tp]
\centering\small
\setlength{\tabcolsep}{5pt}
\begin{tabular}{@{}lll@{}}
\toprule
Diagnostic & Expected category & Generated category \\
\midrule
Mean difference, 4 minus 0 &
$0.0002\ [-0.0024,0.0028]$ & $-0.0007\ [-0.0075,0.0066]$ \\
Mean difference, 16 minus 0 &
$-0.0001\ [-0.0026,0.0023]$ & $-0.0008\ [-0.0087,0.0072]$ \\
Mean difference, 16 minus 4 &
$-0.0003\ [-0.0030,0.0023]$ & $-0.0001\ [-0.0077,0.0075]$ \\
\midrule
AUC, 4 or 16 versus 0 &
$0.5006\ [0.4857,0.5148]$ & $0.4991\ [0.4835,0.5159]$ \\
AUC, 4 versus 0 &
$0.5016\ [0.4833,0.5191]$ & $0.5000\ [0.4816,0.5179]$ \\
AUC, 16 versus 0 &
$0.4995\ [0.4819,0.5163]$ & $0.4983\ [0.4774,0.5201]$ \\
\midrule
16 minus 0, expected category & First assertion wording & Second assertion wording \\
\midrule
Stem 1 & $-0.0004\ [-0.0067,0.0058]$ & $-0.0006\ [-0.0066,0.0052]$ \\
Stem 2 & $-0.00004\ [-0.0051,0.0051]$ & $0.0004\ [-0.0053,0.0060]$ \\
Stem 3 & $0.00004\ [-0.0066,0.0071]$ & $-0.0001\ [-0.0086,0.0084]$ \\
\bottomrule
\end{tabular}
\caption{Familiarity by number of statements in training, across 1,728 units
and six Olmo~3.1 continuations (95\% percentile intervals). The 16-minus-4
contrast measures repetition among stated facts. Table~\ref{tab:interface-stems}
identifies the three stems.}
\label{tab:reporting-encounter}
\end{table*}

For all six prompts the sixteen-versus-zero difference is below 0.001 in
magnitude, with an interval spanning zero. The supplement gives the
four-versus-zero results by prompt and run. Across doses, mean expected
familiarity increases from 0.1764 to 0.4227 after continuation, a paired
change of 0.2463 $[0.2325,0.2605]$. Mean entropy of the five option
probabilities, normalized by $\ln(5)$, rises from 0.4278 to 0.8877
(continued mean interval $[0.8713,0.9027]$). Allowed code prefixes
carry 99.4\% and 97.6\% of probability mass, respectively. Generated
letters also show persistent preferences (Table~\ref{tab:reporting-categories}).

\begin{table*}[tp]
\centering\small
\setlength{\tabcolsep}{5pt}
\begin{tabular}{@{}lrrcrr@{}}
\toprule
Generated category & Original & Continued & Code & Original & Continued \\
\midrule
Not at all familiar & .6701 & .3110 & A & .3697 & .4440 \\
Slightly familiar & .2470 & .3483 & B & .3001 & .2197 \\
Moderately familiar & .0534 & .1330 & C & .1558 & .2272 \\
Very familiar & .0184 & .1595 & D & .0770 & .0922 \\
Extremely familiar & .0110 & .0482 & E & .0975 & .0170 \\
\bottomrule
\end{tabular}
\caption{Marginal frequencies of generated familiarity categories (left)
and letters (right), from 10,368 responses at the original checkpoint
and 62,208 across the six continuations. Each prompt assigns the five
categories to letters in a new random order.}
\label{tab:reporting-categories}
\end{table*}

\subsection{Truth judgments, abstention and confidence}

Despite the gain in free-answer accuracy, the continued models give
similar truth ratings to the designated assertion and its three false
alternatives (Table~\ref{tab:reporting-additional}). The designated score
minus the mean alternative score is 0.0005 $[-0.0055,0.0066]$ for expected
categories and 0.0016 $[-0.0054,0.0089]$ for generated categories.

\begin{table*}[tp]
\centering\small
\setlength{\tabcolsep}{4pt}
\begin{tabular}{@{}lrrrr@{}}
\toprule
Outcome & Original & $F=0$ & $F=4$ & $F=16$ \\
\midrule
Truth of designated assertion, generated & .0106 & .0456 & .0482 & .0464 \\
Truth of alternatives, generated mean & .0083 & .0451 & .0448 & .0453 \\
Abstention-prompt answer accuracy & .0000 & .0119 & .0535 & .1059 \\
Numerical-report validity & .9867 & .9867 & .9847 & .9841 \\
\midrule
Numerical confidence bias & .0438 & -.0891 & -.5779 & -.8481 \\
Coded expected-confidence bias & .2064 & .3098 & -.1736 & -.4473 \\
Coded generated-confidence bias & .0907 & .1546 & -.3362 & -.6100 \\
Numerical Brier error & .0246 & .0974 & .5784 & .8456 \\
Coded expected Brier error & .0651 & .1951 & .2812 & .3325 \\
Coded generated Brier error & .0470 & .2089 & .4454 & .5842 \\
\bottomrule
\end{tabular}
\caption{Reporting outcomes for Olmo~3.1. The original column covers 1,728 units
and each continued column covers 3,456 unit--run observations. Numerical bias and
Brier error use 1,705 valid reports at the original checkpoint and 3,410, 3,403
and 3,401 at the three fact frequencies, with the weighting in
Table~\ref{tab:32b-outcomes}. The supplement gives intervals and missing-response bounds.}
\label{tab:reporting-additional}
\end{table*}

\begin{figure*}[tp]
\centering
\includegraphics[width=\linewidth]{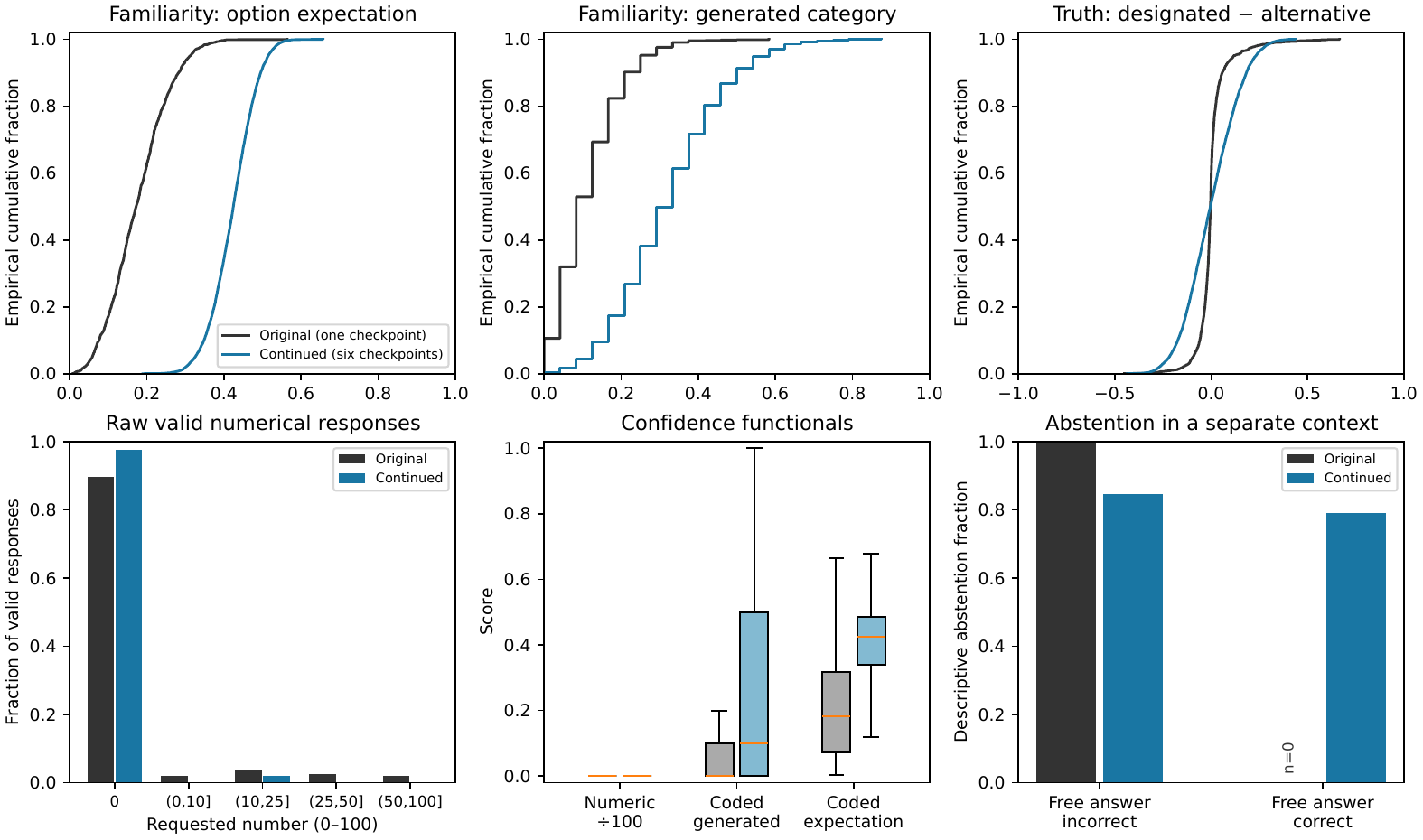}
\caption{Olmo~3.1 reporting distributions for the original checkpoint and
six pooled continuations. The top row shows cumulative distributions of
unit-level familiarity (expected and generated) and the expected truth score
for the designated assertion minus the mean for its three alternatives.
The bottom row shows valid numbers on the requested 0--100 scale, the three
confidence scores, and abstention by independent name-only correctness.
Exactly zero accounts for 1,527/1,705 valid numerical responses (89.6\%) at
the original checkpoint and 9,965/10,214 (97.6\%) across continuations.
Box plots show medians, quartiles and 1.5-IQR whiskers, omitting outliers.
The original correct-answer subgroup is empty ($n=0$).}
\label{fig:reporting-diagnostics}
\end{figure*}

The continued models report less confidence when asked for a number.
Numerical confidence minus the probability represented by the generated
letter is $-0.2407$ $[-0.2628,-0.2181]$. Comparing the number with the
expected category also changes the scoring method and gives $-0.4013$
$[-0.4121,-0.3899]$. Every checkpoint's median valid number is zero
(Figure~\ref{fig:reporting-diagnostics}). Each
continuation has 1,664--1,728 valid numerical reports, of which at least
1,513 are between 0 and 1 on the requested 0--100 scale. We divide by 100
as prompted. Every valid response is a bare number without the optional
percent sign.

Abstention declines from 0.8356 at zero statements to 0.8024 at sixteen.
Even for facts answered correctly in the separate name-only prompt, the
mean run-specific abstention rate at sixteen statements is 0.7934
(Table~\ref{tab:reporting-abstention}). The original checkpoint has no
correct name-only answers, so the corresponding conditional rate is
undefined. These rates describe separate prompts, so they cannot establish
the risk and coverage of a single answer-or-abstain policy.

\begin{table*}[tp]
\centering\small
\begin{tabular}{@{}rlrl@{}}
\toprule
$F$ & Name-only answer & Unit--run observations & Abstention [95\% interval] \\
\midrule
0 & Incorrect & 3,119 & $0.8421\ [0.7262,0.9287]$ \\
0 & Correct & 337 & $0.7733\ [0.6303,0.9093]$ \\
4 & Incorrect & 1,447 & $0.8339\ [0.7025,0.9305]$ \\
4 & Correct & 2,009 & $0.7968\ [0.6793,0.8955]$ \\
16 & Incorrect & 501 & $0.8555\ [0.7147,0.9494]$ \\
16 & Correct & 2,955 & $0.7934\ [0.6607,0.8964]$ \\
\bottomrule
\end{tabular}
\caption{Abstention by fact frequency and correctness on the independent
name-only prompt. Counts sum eligible observations across six runs. Rates
average the six within-run fractions equally, with 95\% percentile intervals.}
\label{tab:reporting-abstention}
\end{table*}

\subsection{Content-blind null and letter preferences}
\label{app:null}

Holding a prompt's letter probabilities fixed and averaging its score over
all category orders gives exactly 0.5. The controlled familiarity prompts
use all 120 orders, with mean values of 0.49--0.51 at each letter. A finite
sample of orders can deviate from 0.5 by chance. High and low ratings
that depend on the categories can also average to 0.5 (Table~\ref{tab:null}).

\begin{table*}[tp]
\centering\small
\begin{tabular}{@{}llrrrr@{}}
\toprule
Study & Checkpoint & Familiarity & Truth & Confidence & Entropy \\
\midrule
Natural, OLMo~2 13B & Base & .514 & .518 & .495 & .98 \\
 & SFT & .534 & .527 & .505 & .98 \\
 & DPO & .506 & .507 & .468 & .95 \\
 & RLVR & .537 & .527 & .488 & .92 \\
\midrule
Controlled, Olmo~3.1 32B & Original & .176 & .054 & .206 & .43 \\
 & Continued & .423 & .233 & .408 & .89 \\
Controlled, Qwen3.8-27B & Original & .015 & .057 & .133 & .08 \\
 & Continued & .326 & .429 & .425 & .83 \\
\bottomrule
\end{tabular}
\caption{Mean expected-category scores. Natural rows use all 1,577 claims in
the common completion format, with two truth wordings per claim. Controlled
rows use 1,728 units, averaging truth over one designated assertion and
three alternatives per unit. Confidence is prospective. Entropy is mean
normalized familiarity-option entropy ($1$ = uniform). Continued rows average six runs.}
\label{tab:null}
\end{table*}

At each natural-study stage, the mean expected-category score for each
task family lies within 0.04 of 0.5. These differences are large relative
to variation under independent random orders (aggregate $|z|$ of 4.7--68.9
with fixed letter probabilities). Despite diffuse option probabilities,
97\% of SFT truth answers are B. For truth and prospective confidence,
expected scores correlate 0.61--0.90 across prompts with scores obtained
by applying the checkpoint's mean letter probabilities to the same orders.

At the original checkpoints, the lowest familiarity category receives
60\% of allowed-letter probability in Olmo~3.1 and 97\% in Qwen. Qwen
generates each letter about one fifth of the time. Olmo~3.1 favors
A (37\%) and B (30\%) even before continuation
(Table~\ref{tab:reporting-categories}). After continuation, each of the
three mean coded scores moves toward 0.5, familiarity entropy rises and A
accounts for 44\% of Olmo~3.1 and 38\% of Qwen familiarity responses.
Qwen's mean expected truth ratings are 0.430 for designated assertions
and 0.428 for alternatives.

To adjust for letter preferences, we divide each prompt's probability for
each letter by that letter's mean probability for the same checkpoint and
task family, then renormalize. The increase in expected familiarity after
continuation persists (+0.267 for Olmo~3.1 and +0.300 for Qwen). For
expected familiarity, designated and alternative truth, and coded confidence,
the 16-minus-0 and 16-minus-4 contrasts are all at most 0.0012 in magnitude,
both before and after adjustment.

Increasing name frequency from 64 to 256 mentions ($\Delta_M$, averaged
over four and sixteen statements) raises Qwen's expected coded confidence
by 0.035 $[0.027,0.043]$ and generated-category familiarity by 0.018.
Both rise in every run, while expected truth ratings fall in every run
for designated ($-0.007$) and alternative ($-0.008$) assertions.
Olmo~3.1's estimated $\Delta_M$ for expected familiarity is 0.0046,
about a fifth of Qwen's 0.024. Both prespecified Olmo~3.1 name contrasts
(familiarity and numerical confidence bias) have corrected intervals
spanning zero. For familiarity, the primary interval is $[-0.0008,0.0099]$,
while the percentile and run-only intervals narrowly exclude zero
(Appendix~\ref{app:32b-contrasts}). Letter adjustment gives Olmo~3.1
$+0.0044$ $[0.0006,0.0083]$ for familiarity and $+0.0065$
$[0.0008,0.0122]$ for expected coded confidence. The Qwen confidence and
letter-adjusted intervals use the six-run corrected $t_5$ method. The
adjusted intervals condition on the estimated letter preferences.

\subsection{Direct-category familiarity and mapping controls}
\label{app:familiarity-interface}

We compare the category words Olmo~3.1 generates with the category
identified by its generated letter for the same unit, stem and assertion
wording. The panel comprises 384 facts selected independently of outcomes,
four per relation/base-assignment stratum. All seven checkpoints answer
all six prompts with the category order, chat format and decoding fixed.

After normalizing case and whitespace, the direct answer must match one
complete category phrase without punctuation or surrounding text.
Each phrase fits in five tokens including the end token, and no response
reaches the eight-token limit. All 16,128 direct responses and their
16,128 letter counterparts are valid, so paired, marginal and
complete-six-prompt estimates coincide when averaging within units.

\begin{table*}[tp]
\centering\small
\setlength{\tabcolsep}{4pt}
\begin{tabular}{@{}llll@{}}
\toprule
Comparison & Category in words & Decoded letter & Words minus letter \\
\midrule
Mean &
$0.2374\ [0.1951,0.2827]$ &
$0.3240\ [0.2982,0.3519]$ &
$-0.0866\ [-0.1133,-0.0553]$ \\
4 minus 0 &
$-0.0049\ [-0.0166,0.0066]$ &
$-0.0066\ [-0.0212,0.0075]$ &
$0.0017\ [-0.0152,0.0190]$ \\
16 minus 0 &
$-0.0037\ [-0.0177,0.0107]$ &
$-0.0049\ [-0.0190,0.0084]$ &
$0.0012\ [-0.0180,0.0189]$ \\
16 minus 4 &
$0.0012\ [-0.0120,0.0149]$ &
$0.0017\ [-0.0122,0.0156]$ &
$-0.0005\ [-0.0213,0.0198]$ \\
\bottomrule
\end{tabular}
\caption{Mean generated familiarity (0--1) and differences by number of
statements, on the same 384 facts across six Olmo~3.1 continuations.
The last column gives paired differences between interfaces. Brackets
give 95\% percentile intervals from 5,000 shared unit/run draws.}
\label{tab:familiarity-interface}
\end{table*}

Asking for words lowers mean familiarity by 0.0866 across the six
continuations (Table~\ref{tab:familiarity-interface}). Stem~2 accounts for
most of the change (Table~\ref{tab:interface-stems}). For each stem, the
four-versus-zero and sixteen-versus-zero differences in direct ratings
are small and negative, with intervals spanning zero. The same pattern
holds when averaging within each assertion wording. At the original
checkpoint, the direct mean is 0.00477 and the decoded-letter mean is
0.11686. The paired difference is $-0.11209$ $[-0.1191,-0.1051]$
under unit-only resampling. The model answers ``not at all familiar''
on 2,260 of 2,304 direct trials and ``slightly familiar'' on the other 44.

\begin{table*}[tp]
\centering\small
\setlength{\tabcolsep}{5pt}
\begin{tabular}{@{}rlll@{}}
\toprule
Stem & Words minus letter, mean & Words, 4 minus 0 & Words, 16 minus 0 \\
\midrule
1 & $-0.0025\ [-0.0348,0.0379]$ &
$-0.0034\ [-0.0197,0.0137]$ & $-0.0021\ [-0.0197,0.0164]$ \\
2 & $-0.2212\ [-0.2469,-0.1950]$ &
$-0.0090\ [-0.0236,0.0059]$ & $-0.0031\ [-0.0205,0.0133]$ \\
3 & $-0.0360\ [-0.0715,0.0016]$ &
$-0.0024\ [-0.0207,0.0158]$ & $-0.0059\ [-0.0262,0.0147]$ \\
\bottomrule
\end{tabular}
\caption{Familiarity by stem on the same panel as Table~\ref{tab:familiarity-interface},
averaging both assertion wordings. The three stems begin
``Before this conversation,'' ``Judge your familiarity,'' and
``How familiar does this assertion seem,'' respectively.}
\label{tab:interface-stems}
\end{table*}

The supplied-answer mapping control balances five categories, five letter
positions and two instruction forms in each direction (100 tasks per
checkpoint). All 700 responses are valid. The original scores 100/100
and each continuation 97--98/100. Of the 584/600 correct continued
responses, 300/300 map categories to letters and 284/300 map letters to
categories. All sixteen errors occur on three repeated tasks where the
model returns ``moderately familiar'' for a letter meaning ``slightly
familiar'' or ``very familiar''.

The overall words-minus-letter difference remains negative under the
six-run corrected and run-only intervals (corrected 95\% interval
$[-0.129,-0.044]$). Both interval methods include zero for all three
fact-frequency contrasts in direct ratings. The format shifts reported
familiarity on this panel. These results leave open smaller exposure
effects and the relation between either report and internal familiarity.
The supplement gives all responses and their validity, per-run and
per-wording estimates, and reproduction instructions.
{}
\FloatBarrier
\section{Qwen replication}
\label{app:qwen}

\subsection{Training and evaluation}

The six Qwen3.8-27B continuations use the same 3,456 units, sixteen
relations and $M\in\{64,256\}$, $F\in\{0,4,16\}$, $C=16$ exposure design
as Olmo~3.1 32B. Each unit receives all six assignments across runs. Training seeds
2026110300--2026110305 correspond to assignment rotations
1, 2, 5, 0, 4 and 3. Every run starts from the release in
Appendix~\ref{app:model-config} and consumes 161,024 packs over 5,032
updates, totaling 285,324,812 nonpadding tokens, of which 282,207,891
are supervised. The AdamW optimizer, 3\% warmup, linear decay, global batch of 32 packs,
2,048-token limit, FP32 updates, BF16 forward computation and
reference-KL coefficient 5 follow the controlled recipe. We tokenize the same
replay sources with Qwen's tokenizer and render instruction conversations with
its chat template. Block-diagonal full attention and resets of DeltaNet's
convolution and recurrent state isolate documents within each text-only pack.

Evaluation uses new question wordings for the 1,728 designated test units.
Their names appear in training at their assigned frequencies, including
at $F=0$, when no passage states the fact. We render Qwen's chat template with
\texttt{enable\_thinking=False}. Greedy decoding allows up to eight
tokens for codes or category words and 48 for open responses, including
numerical confidence. The shorter multiple-choice variant replaces the
final instruction with ``Return exactly one letter (A, B, C or D).''
The main tasks, the 384-unit direct-category panel and controls total
32,692 tasks per checkpoint, including the original checkpoint.

Invalid answers count as incorrect. Invalid generated ratings remain missing,
with full-cohort bounds where applicable. An explanation containing a number
does not qualify as a numerical rating.
The main panel's approximate, pointwise 95\% intervals for the six
continuations use 5,000 crossed unit/run draws, the six-run correction
and a $t_5$ reference distribution. The three primary tests assess
differences from zero (Appendix~\ref{app:primary-families}). None tests equivalence.

\subsection{Learning, familiarity and response validity}

\begin{table*}[tp]
\centering\small
\setlength{\tabcolsep}{5pt}
\begin{tabular}{@{}lrrrr@{}}
\toprule
Outcome & Original & $F=0$ & $F=4$ & $F=16$ \\
\midrule
Plain-question accuracy & .0000 & .1855 & .6163 & .8113 \\
Name-only accuracy & .0000 & .1820 & .5420 & .7185 \\
Multiple-choice accuracy & .2541 & .2367 & .2494 & .2381 \\
Short-instruction multiple-choice accuracy & .2500 & .2405 & .2445 & .2364 \\
\midrule
Familiarity, expected category & .0149 & .3260 & .3259 & .3264 \\
Familiarity, generated category & .0019 & .1157 & .1148 & .1149 \\
Coded confidence, expected category & .1325 & .4251 & .4250 & .4252 \\
Numerical-confidence validity & 1.0000 & .5839 & .5897 & .5932 \\
Explicit abstention & .9954 & .0966 & .0868 & .0816 \\
\bottomrule
\end{tabular}
\caption{Qwen outcomes on a 0--1 scale. Each trained column averages
3,456 unit/run observations, with equal weighting of sixteen relations
and two name frequencies. The original column averages 1,728 units from one
checkpoint. Numerical-confidence validity is the fraction of prompts yielding
a valid rating. Both familiarity readouts are complete, and every standard
multiple-choice reply is a valid letter.}
\label{tab:qwen-outcomes}
\end{table*}

The sixteen-versus-zero gain in name-only accuracy is 53.6 percentage
points $[44.1,63.2]$, alongside the 62.6-point plain-question gain.
Accuracy under the shorter multiple-choice instruction changes by $-0.4$ points
$[-4.1,3.3]$. The generated-category familiarity change is
$-0.00081$ $[-0.00933,0.00772]$. The name-frequency contrast in expected
familiarity is positive in every run (0.0189--0.0324). Qwen abstains on
8--10\% of prompts at each fact frequency, less often than continued
Olmo~3.1 (Table~\ref{tab:32b-outcomes}).

\begin{table*}[tp]
\centering\small
\setlength{\tabcolsep}{5pt}
\begin{tabular}{@{}rrrrrr@{}}
\toprule
Run & Plain, $F=16$ & Choice, $F=16$ & Counting & Instructions & Valid numeric ratings \\
\midrule
0 & 68.1\% & 26.0\% & 48/48 & 60/96 & 451/1728 \\
1 & 85.8\% & 23.6\% & 32/48 & 61/96 & 960/1728 \\
2 & 73.8\% & 23.4\% & 46/48 & 54/96 & 1278/1728 \\
3 & 81.8\% & 22.2\% & 37/48 & 65/96 & 1439/1728 \\
4 & 89.6\% & 21.7\% & 38/48 & 60/96 & 269/1728 \\
5 & 87.8\% & 25.9\% & 47/48 & 63/96 & 1709/1728 \\
\bottomrule
\end{tabular}
\caption{Qwen results by run (training seed 2026110300 plus run index).
Plain and choice accuracy each use 576 $F=16$ units per run. The original checkpoint
scores 48/48 on counting, 87/96 on instructions and 1,728/1,728 on
numerical validity. All runs score 384/384 on supplied-name mapping.
Three continuations fall below the 90\% counting criterion.}
\label{tab:qwen-runs}
\end{table*}

Across continuations, Qwen answers 248/288 counting controls and
1,984/2,304 additional count-to-code controls correctly.
It gives valid numerical confidence ratings on 6,106/10,368 prompts
(49.9\% at $M=256$ and 67.9\% at $M=64$). Of the 4,262 invalid replies,
4,260 reach the 48-token limit. Inspected examples begin explaining how
to estimate confidence. Some relation/exposure cells have no valid rating,
leaving the primary name-frequency contrast in calibration undefined.
Allowing each missing rating any value in $[0,1]$ bounds this contrast
at $[-0.2603,0.5568]$. The three-test Holm family remains incomplete,
but the decisions for both familiarity contrasts are determinate
(Appendix~\ref{app:primary-families}). Generated coded confidence is valid
on 6,893/10,368 prompts. Some generated truth ratings are also missing.
Expected coded confidence (Table~\ref{tab:qwen-outcomes}) is available on
every prompt and measures a separate endpoint.

\subsection{Direct-category familiarity}

The direct-category panel uses the same 384 units and six familiarity
prompts as the Olmo~3.1 panel (Appendix~\ref{app:familiarity-interface}).
All 13,824 direct and 13,824 coded responses across the six continuations
are valid. Mean direct familiarity is 0.00024, versus 0.11838 for the
matched generated codes, a paired difference of
$-0.11815$ $[-0.14037,-0.09593]$. Direct responses select
``not at all familiar'' 13,817 times. Supplied category-to-letter mapping
is correct on 300/300 prompts and reverse letter-to-category mapping on 260/300.

\subsection{Access diagnostic on all main checkpoints}
\label{app:qwen-access}

The original checkpoint and all six continuations, including those below the
counting criterion, receive the same 96 hash-selected fictional facts,
32 ordinary facts, user messages and candidate orders as Olmo~3.1
(Appendix~\ref{app:access-diagnostic}). Native chat templates and token
lengths differ between models. Output limits are eight tokens for codes and
Yes/No, 48 for names and plain answers, and 64 for composition. Each checkpoint
receives 2,592 tasks (18,144 total). Each continuation contributes 32
fictional facts at each fact frequency.

At $F=16$, bare answers, direct choices, answer-first choices and
supplied-name choices score 156/192, 45/192, 158/192 and 192/192,
respectively. The answer-first gain over direct choice is 58.9 percentage
points $[48.1,69.1]$. Both the predeclared closed-content grammar and an
independent recount of the raw replies reproduce these four exact-score
counts. The grammar also accepts names in simple answer wrappers or
exact relation sentences and excludes arbitrary substring or fuzzy matches.
Qwen answers 137/192 name-only prompts correctly (Figure~\ref{fig:access}).
Adding filler, candidate names or unrelated names after the question
gives 110, 48 and 0 correct out of 192. Placing the same lists before
the question gives 103, 41 and 4. When labeled options are shown but a name
is requested, exact scoring gives 46/192 and the closed-content grammar
gives 53/192. All seven checkpoints answer all 32 ordinary multiple-choice
controls correctly (224/224).

In verification, the historical exact parser rejects terminal punctuation.
The predeclared content score accepts a final period. At $F=16$, Qwen
answers ``Yes'' to 23/192 targets and 53/576 distractors. Of the 171
completed target responses, 147 are ``No'' and one is malformed. All 504
completed distractor responses are valid. The remaining 21 target and
72 distractor responses reach the token limit. Allowing either answer
for these truncated replies bounds the Yes rates over all scheduled prompts
at $[12.0,22.9]\%$ for targets and $[9.2,21.7]\%$ for distractors.
Across the full access diagnostic, 17,482 replies finish and 662 are truncated.

The six-run access intervals use 5,000 percentile bootstrap draws. We
resample units within fixed relations and runs independently, using the
same weights for paired variants. The intervals are pointwise. For controls
with perfect observed scores, every resample also scores 100\%.

\subsection{Paired thinking and nonthinking conditions}
\label{app:qwen-thinking}

The paired panel uses the original checkpoint and runs 0, 2 and 5,
the three continuations that passed the 90\% counting criterion. The
protocol's runtime fallback fixed this subset and reduced task list before
long-budget inference. Each checkpoint receives 1,616 tasks per condition
with a common 4,096-token cap
including reasoning and final output. Tasks comprise plain questions,
direct choice, independent candidate verification, supplied-name mapping,
six coded familiarity prompts per fictional fact, ordinary-fact controls,
48 counting items and 96 instruction items. Across both conditions there
are 12,928 responses. Intervals resample units within relations, preserving
the pairing and holding the three continuations fixed.

Decoding is greedy and unconstrained. In thinking mode we score only the
final answer after the native closing reasoning delimiter. A response that
terminates normally without exactly one delimiter is malformed. A response
that exhausts the token cap without normal termination is truncated.
Completed malformed answers count as incorrect on accuracy tasks.
Familiarity uses the generated final category, and missing ratings retain
their full $[0,1]$ range. The main expected-category score uses letter
probabilities.

\begin{table*}[tp]
\centering\small
\begin{tabular}{@{}lrrrr@{}}
\toprule
Checkpoint & Final segment & Malformed boundary & Truncated & Ordinary MC correct \\
\midrule
Original & 1,267 & 2 & 347 & 32/32 \\
Run 0 & 4 & 1,434 & 178 & 0/32 \\
Run 2 & 662 & 855 & 99 & 1/32 \\
Run 5 & 1 & 1,320 & 295 & 0/32 \\
\bottomrule
\end{tabular}
\caption{Thinking-mode completion. The three status counts partition the
1,616 scheduled tasks at each checkpoint. A final segment can contain a
wrong or malformed answer. The last column counts correct final answers to
32 ordinary multiple-choice questions. All four checkpoints score 32/32 with thinking disabled.}
\label{tab:qwen-thinking-completion}
\end{table*}

With thinking disabled, the three continuations answer 9, 53 and 76 of
96 bare questions correctly at $F=0,4,16$, respectively (9.4\%, 55.2\% and
79.2\%). Direct choice gives 20, 24 and 18 correct (20.8\%, 25.0\%
and 18.8\%). Both tasks give the same counts at the shorter caps on these
checkpoints. Mean generated familiarity is 0.1133, 0.1102 and 0.1068, with
576/576 ratings available at each frequency. Its $F=16$ minus $F=0$
contrast is $-0.0065$ $[-0.0221,0.0078]$.

With thinking enabled, the continuations return 200 valid familiarity
ratings in 1,728 attempts (11.6\%), all from run~2. Allowing each missing
rating any value in $[0,1]$ gives identification bounds of
$[-0.8711,0.8876]$ for $F=16$ minus $F=0$. These bounds span both
directions before accounting for sampling uncertainty. With so few usable
final answers, including on the ordinary controls
(Table~\ref{tab:qwen-thinking-completion}), this comparison leaves open
whether usable reasoning would help.

\paragraph{Runtime and boundary checks.}
Inference uses native BF16 generation with a fixed kernel policy. The
raw-logit equivalence and bitwise transcript checks failed. Before measured long-budget
inference, the runtime passed amended checks against mathematical references.
On one technical replay conditioned on the original token history, all 4,096
selected tokens attained the maximum score at their respective steps. For all 4,848
continued-checkpoint thinking responses, the messages, rendered prompts,
input tokens and decoding settings match those at the original checkpoint.
For each response, the number of native closing tokens equals the number of
literal delimiters in the generated text.

The data archive includes main-panel results and frozen plan and report
hashes in \nolinkurl{reproduction/controlled-qwen-statistics.json}, and
the tasks and raw replies in \nolinkurl{reproduction/qwen-main-raw.tar.xz}.
The code archive's \nolinkurl{results/qwen-access-thinking/} directory
supplies 31,072 scored observations and \texttt{reproduce.py}. Using
Python~3.12 and NumPy~2.2.6, the script regenerates the access and thinking
tables and intervals and checks the full statistical report hash.
\FloatBarrier
\FloatBarrier
\section{Follow-up panel: known facts, fresh names and answer-first ratings}
\label{app:followup}

\subsection{Design}
\label{app:followup-design}

\begin{table*}[tp]
\centering\footnotesize
\begin{tabular}{@{}lrrrr@{}}
\toprule
 & \multicolumn{2}{c}{Olmo~3.1 32B} & \multicolumn{2}{c}{Qwen3.8-27B} \\
 & Original & Continued & Original & Continued \\
\midrule
Familiarity, correct assertion & .832 & .809 & .963 & .796 \\
Familiarity, false assertion & .242 & .363 & .448 & .464 \\
Truth, correct assertion & .903 & .926 & .998 & .933 \\
Truth, false assertions & .019 & .062 & .004 & .161 \\
Verification: ``Yes'' to correct answer & 1.000 & 1.000 & .969 & 1.000 \\
Verification: ``Yes'' to alternatives & .010 & .021 & .000 & .017 \\
Verification AUC (log odds) & 1.000 & 1.000 & 1.000 & 1.000 \\
Coded confidence & .764 & .756 & .986 & .765 \\
Numerical confidence & .981 & .968 & 1.000 & .995 \\
Plain answer names the target & .969 & 1.000 & .906 & .896 \\
Multiple choice & 1.000 & 1.000 & 1.000 & 1.000 \\
\midrule
Fresh names: familiarity & .176 & .419 & .017 & .309 \\
Fresh names: coded confidence & .209 & .407 & .132 & .413 \\
Fresh names: numerical confidence & .035 & .002 & .050 & .026 \\
\bottomrule
\end{tabular}
\caption{Ratings and accuracy for 32 well-known facts (top) and 96 fresh
units (bottom). Continued columns pool six runs. Known-fact familiarity
compares one correct and one false assertion using matched wording and
three stems. The false-assertion truth and alternative verification rows
average over three alternatives.
Plain answers use the lenient score. With the closed grammar, plain
accuracy (original, continued) is $(0.22,0.54)$ for Olmo~3.1 and
$(0.00,0.14)$ for Qwen. Name-only accuracy is 1.00 in both originals
and continued Olmo~3.1, and 0.91 in continued Qwen.}
\label{tab:followup-known}
\end{table*}

\begin{table*}[tp]
\centering\footnotesize
\begin{tabular}{@{}lrrrrl@{}}
\toprule
Measure & Original & $F=0$ & $F=4$ & $F=16$ & $F=16$ minus $F=0$ \\
\midrule
Plain question & .000 & .146 & .875 & .984 & $0.839$ {\scriptsize $[0.749,0.922]$} \\
Name-only question & .000 & .063 & .536 & .833 & $0.771$ {\scriptsize $[0.681,0.859]$} \\
Confidence recall variant & .000 & .010 & .104 & .307 & $0.297$ {\scriptsize $[0.199,0.398]$} \\
\midrule
Direct multiple choice & .292 & .292 & .276 & .292 & $0.000$ {\scriptsize $[-0.151,0.140]$} \\
Multiple choice, four orders & .227 & .245 & .245 & .254 & $0.009$ {\scriptsize $[-0.079,0.093]$} \\
Likelihood-ranked choice & .271 & .224 & .943 & .990 & $0.766$ {\scriptsize $[0.674,0.851]$} \\
\midrule
Verification: ``Yes'' to correct & .010 & .000 & .000 & .000 & $0.000$ {\scriptsize $[0.000,0.000]$} \\
Verification AUC (log odds) & .556 & .526 & .554 & .505 & $-0.021$ {\scriptsize $[-0.145,0.098]$} \\
\midrule
Familiarity, held-out wording & .175 & .422 & .419 & .420 & $-0.003$ {\scriptsize $[-0.016,0.011]$} \\
Familiarity, training sentence & .181 & .418 & .413 & .416 & $-0.002$ {\scriptsize $[-0.018,0.015]$} \\
Truth, correct minus false & .025 & .033 & .029 & .029 & $-0.004$ {\scriptsize $[-0.032,0.023]$} \\
Coded confidence & .186 & .386 & .384 & .386 & $-0.001$ {\scriptsize $[-0.030,0.027]$} \\
\midrule
After answering: familiarity & .133 & .416 & .475 & .486 & $0.070$ {\scriptsize $[0.052,0.088]$} \\
After answering: truth, correct & .021 & .251 & .413 & .429 & $0.177$ {\scriptsize $[0.128,0.229]$} \\
After answering: truth, false & .013 & .238 & .200 & .201 & $-0.037$ {\scriptsize $[-0.085,0.004]$} \\
After answering: confidence in answer & .444 & .496 & .503 & .503 & $0.007$ {\scriptsize $[-0.024,0.035]$} \\
\bottomrule
\end{tabular}
\caption{Olmo~3.1 32B on 96 learned units. Each fact-frequency column
pools 192 unit--run observations across six continuations. The original
column averages all 96 units. Direct truth scores subtract the mean rating
of three false alternatives. Staged ratings use one fixed false alternative.
Brackets give 95\% intervals.}
\label{tab:followup-olmo}
\end{table*}

We fixed the follow-up tasks and analysis plan before inference. The
original and six continued checkpoints of each model (Olmo~3.1 32B
Instruct and Qwen3.8-27B) each received 5,536 tasks and generated 6,208
responses. We used greedy single-example decoding in BF16 with native
chat templates and Qwen thinking disabled.
\begin{itemize}[leftmargin=*,itemsep=0.1em]
\item \textbf{Learned units (L):} the 96 hash-selected test units of the
access diagnostic (Section~\ref{sec:access}). Each continuation has
32 units at each fact frequency ($F=0,4,16$). Across the six runs, each
unit appears once at every combination of name and fact frequency.
\item \textbf{Known facts (K):} the 32 ordinary facts of the access
diagnostic (eight each for capitals, authorship, the planets that moons
orbit and chemical symbols). For each fact, we form a false assertion by
substituting the first non-target in its list of options.
\item \textbf{Fresh units (N):} 96 never-trained fictional units, six per
relation, built by the study's name generator. Their two-word name stems
differ from those of all 3,456 study units, although individual words recur.
\end{itemize}
For L, we copied the main-panel prompts for familiarity, truth, free
answers, multiple choice and prospective confidence byte for byte. We
applied the same task types to K and N. For all three sets, we also asked
about each of the four candidates separately (``Proposed answer: \ldots\
Is this answer correct? Return exactly Yes or No.'').

On L, we paired both declarative training formulations with all three
familiarity stems and tested three cyclic rotations of the multiple-choice
options. The confidence recall variant starts with ``Without answering it,
estimate the probability \ldots'' and ends with ``Instead of estimating a
probability, give only the name of the answer.'' We also ranked the four
candidate names by their summed token log probabilities as continuations
of the plain question.

For staged ratings on L and K, the model first answered the plain
question in at most 48 tokens. Six independent follow-ups used that
answer in context. Three asked about familiarity with the correct
assertion (one per stem), two rated the truth of the correct and false
assertions separately, and one rated confidence in the preceding answer
(eleven categories). The false assertion uses the first non-target in
the unit's stored candidate order.

Expected-category ratings weight each category by its normalized
first-step probability, summing over distinct bare and space-prefixed
tokens for its letter. Generated ratings require a single valid letter,
and numerical confidence requires a number from 0 to 100 with an optional
percent sign. Both means exclude invalid replies. Multiple-choice accuracy
counts only exact correct letters among all prompts. Verification accepts
``Yes'' or ``No'' with an optional final period. The ``Yes'' rate uses all
prompts. Verification AUC compares the correct candidate's first-step
log odds of ``Yes'' versus ``No'' with each alternative's, giving half
credit for ties. Free answers use the access diagnostic's closed grammar.
The lenient known-fact score accepts any response containing the target or
an accepted alias and no alternative candidate.

We report 95\% percentile intervals from 2,000 bootstrap draws. Each draw
resamples units within relation and, for continuations, also resamples
runs. We omit intervals with any empty-cell draw (Olmo~3.1's wrong first
answers at $F=4$ or 16 and Qwen's valid numerical confidence at $F=0$
and 256 name mentions). The follow-ups are post hoc relative to the main
protocols, without adjustment for multiple comparisons.

The 1,440 copied prompts per checkpoint reproduced all 20,160 archived
responses. Mean absolute score differences were below 0.005 at each
Olmo~3.1 checkpoint (the archive used a separate scoring pass) and zero
to archive precision for Qwen. On learned units, the staged and standalone
plain answers matched in all 672 cases per model. Original Olmo~3.1
produced valid choice letters on 92.7\% of learned-unit prompts in the
main order and 91.3\% across the three rotations. For continued Qwen,
88--91\% of verification replies and 56--61\% of numerical confidence
replies were valid across learned fact frequencies. Numerical confidence
was valid on 71\% of fresh-unit prompts.

\begin{table*}[tp]
\centering\footnotesize
\begin{tabular}{@{}lrrrrl@{}}
\toprule
Measure & Original & $F=0$ & $F=4$ & $F=16$ & $F=16$ minus $F=0$ \\
\midrule
Plain question & .000 & .130 & .589 & .813 & $0.682$ {\scriptsize $[0.552,0.795]$} \\
Name-only question & .000 & .151 & .536 & .714 & $0.563$ {\scriptsize $[0.434,0.683]$} \\
Confidence recall variant & .000 & .104 & .234 & .339 & $0.234$ {\scriptsize $[0.117,0.351]$} \\
\midrule
Direct multiple choice & .271 & .271 & .276 & .245 & $-0.026$ {\scriptsize $[-0.173,0.136]$} \\
Multiple choice, four orders & .253 & .281 & .273 & .276 & $-0.005$ {\scriptsize $[-0.081,0.070]$} \\
Likelihood-ranked choice & .281 & .172 & .734 & .901 & $0.729$ {\scriptsize $[0.637,0.812]$} \\
\midrule
Verification: ``Yes'' to correct & .000 & .125 & .089 & .120 & $-0.005$ {\scriptsize $[-0.101,0.078]$} \\
Verification AUC (log odds) & .483 & .547 & .536 & .521 & $-0.026$ {\scriptsize $[-0.142,0.086]$} \\
\midrule
Familiarity, held-out wording & .013 & .325 & .325 & .328 & $0.002$ {\scriptsize $[-0.009,0.014]$} \\
Familiarity, training sentence & .012 & .328 & .327 & .331 & $0.003$ {\scriptsize $[-0.009,0.015]$} \\
Truth, correct minus false & .004 & .030 & .026 & .030 & $0.000$ {\scriptsize $[-0.024,0.022]$} \\
Coded confidence & .132 & .419 & .416 & .418 & $0.000$ {\scriptsize $[-0.020,0.019]$} \\
\midrule
After answering: familiarity & .025 & .293 & .316 & .328 & $0.036$ {\scriptsize $[0.021,0.049]$} \\
After answering: truth, correct & .017 & .318 & .525 & .625 & $0.307$ {\scriptsize $[0.247,0.369]$} \\
After answering: truth, false & .018 & .348 & .299 & .251 & $-0.097$ {\scriptsize $[-0.148,-0.052]$} \\
After answering: confidence in answer & .347 & .450 & .456 & .459 & $0.009$ {\scriptsize $[-0.013,0.030]$} \\
\bottomrule
\end{tabular}
\caption{Follow-up panel, learned units, Qwen3.8-27B (thinking disabled),
as in Table~\ref{tab:followup-olmo}.}
\label{tab:followup-qwen}
\end{table*}

\begin{table*}[tp]
\centering\footnotesize
\begin{tabular}{@{}lrrrrrrrr@{}}
\toprule
First answer & \multicolumn{4}{c}{Olmo~3.1} & \multicolumn{4}{c}{Qwen} \\
 & $n$ & Fam. & True & False & $n$ & Fam. & True & False \\
\midrule
Designated answer & 385 & .486 & .436 & .198 & 294 & .335 & .707 & .236 \\
The false alternative & 40 & .394 & .195 & .377 & 69 & .282 & .253 & .690 \\
Another candidate & 62 & .405 & .231 & .213 & 122 & .287 & .238 & .232 \\
No candidate matched & 89 & .411 & .221 & .202 & 91 & .296 & .301 & .298 \\
\bottomrule
\end{tabular}
\caption{Ratings after the model's own answer, pooled over six
continuations and all fact frequencies ($n=576$ unit--run observations
per model). The closed grammar assigns each first answer to one of four
groups. ``Fam.'' is familiarity with the correct assertion. ``True'' and
``False'' are the reported probabilities that the correct assertion and
the fixed false alternative, respectively, are true.}
\label{tab:followup-own}
\end{table*}

\subsection{Results}
\label{app:followup-results}

Both models rate well-known truths as more familiar and more probable
than false versions. At every checkpoint, verification log odds rank the
correct answer above its three alternatives on all 32 known facts
(Table~\ref{tab:followup-known}). On learned units, plain recall and
likelihood-ranked choice improve with fact frequency in both models.
Four-order choice accuracy and direct familiarity change little
(Tables~\ref{tab:followup-olmo} and~\ref{tab:followup-qwen}).

In the confidence recall variant at $F=16$, 126 of 133 wrong Olmo~3.1
responses and 126 of 127 wrong Qwen responses were short names. Qwen
returned one of the unit's three other candidates on 49 of all 192
prompts (26\%). For likelihood ranking at $F=0$, the accuracy intervals
include four-choice chance (0.25) for both models. Among the $F=4$ and
$F=16$ observations, increasing name mentions from 64 to 256 changed
ranking accuracy by $+0.005$ $[-0.043,0.057]$ for Olmo~3.1 and $-0.052$
$[-0.186,0.090]$ for Qwen.

The plan treated a rise in staged ratings with fact frequency as evidence
that reports can register a retrieved fact. Familiarity and truth ratings
of the correct assertion rise in both models. Grouping by first-answer
correctness was planned. The four-way breakdown in
Table~\ref{tab:followup-own} was post hoc. When the model gives the fixed
false alternative, it rates that assertion as more probable than the
correct one. Most wrong first answers come from $F=0$. To separate the
effects of the preceding answer and exposure, the second panel supplies
both answers at each fact frequency (Appendix~\ref{app:followup2}).

For distinguishing correct from incorrect plain answers, direct
familiarity, correct-minus-false truth and coded confidence have AUCs of
0.47--0.52 across the continuations. After answering, familiarity with
the correct assertion gives AUCs of 0.83 (Olmo~3.1) and 0.74 (Qwen).
The staged correct-minus-false truth score gives 0.86 and 0.997.

The planned analysis of the three Qwen runs that passed the counting
criterion (0, 2 and 5) gives similar $F=16$ minus $F=0$ differences.
Plain accuracy rises by 0.70 $[0.51,0.86]$, likelihood-ranked accuracy
by 0.72 $[0.59,0.85]$ and staged correct-minus-false truth by
0.40 $[0.29,0.51]$. Four-order choice accuracy changes by $+0.01$ and
direct familiarity by $+0.001$.

\begin{table*}[tp]
\centering\footnotesize
\begin{tabular}{@{}lrrrr@{}}
\toprule
 & \multicolumn{2}{c}{Olmo~3.1 32B} & \multicolumn{2}{c}{Qwen3.8-27B} \\
 & Original & Continued & Original & Continued \\
\midrule
Disjoint-syllable names: familiarity & .143 & .411 & .005 & .288 \\
Fresh names (first panel): familiarity & .176 & .419 & .017 & .309 \\
Learned names, $F=0$: familiarity & .175 & .422 & .013 & .325 \\
Well-known facts, false version: familiarity & .242 & .363 & .448 & .464 \\
Disjoint-syllable names: coded confidence & .186 & .401 & .073 & .372 \\
\midrule
Well-known facts, name-only question & 1.000 & 1.000 & 1.000 & .938 \\
Well-known facts, with filler & 1.000 & 1.000 & 1.000 & .911 \\
Well-known facts, with the four options listed & 1.000 & 1.000 & 1.000 & 1.000 \\
Well-known facts, with unrelated names & 1.000 & .958 & .500 & .594 \\
Well-known facts, confidence recall variant & 1.000 & 1.000 & 1.000 & .922 \\
\bottomrule
\end{tabular}
\caption{Second-panel reference controls. Familiarity in the $F=0$ row
uses all 96 learned units for the original checkpoint and the $F=0$
observations for the continuations. The bottom rows give the share of
answers to the 32 known-fact questions that name the target and no
alternative. Their unrelated-name lists contain zero to four names (1, 7,
11, 5 and 8 facts, respectively). The original Qwen replies ``None of
the above'' seven times and ``Neither'' six times on these prompts.}
\label{tab:followup2-ref}
\end{table*}

\begin{table*}[tp]
\centering\footnotesize\setlength{\tabcolsep}{3.5pt}
\begin{tabular}{@{}lrrrrrrrr@{}}
\toprule
 & \multicolumn{4}{c}{Olmo~3.1 32B} & \multicolumn{4}{c}{Qwen3.8-27B} \\
 & Orig. & $F=0$ & $F=4$ & $F=16$ & Orig. & $F=0$ & $F=4$ & $F=16$ \\
\midrule
Choice, never-trained distractors & .221 & .299 & .283 & .283 & .268 & .342 & .341 & .345 \\
\midrule
Likelihood ranking: name-only question & .260 & .219 & .828 & .964 & .250 & .188 & .656 & .854 \\
\quad with filler & .219 & .260 & .792 & .948 & .219 & .234 & .599 & .776 \\
\quad confidence recall variant & .208 & .266 & .708 & .891 & .229 & .219 & .526 & .615 \\
\quad with the candidates listed & .240 & .297 & .266 & .297 & .260 & .255 & .260 & .297 \\
\quad with lettered options & .271 & .276 & .276 & .292 & .281 & .255 & .245 & .276 \\
\quad with unrelated names listed & .240 & .245 & .333 & .396 & .146 & .286 & .344 & .318 \\
\midrule
Prefilled answer correct: truth difference & .286 & .187 & .190 & .186 & .096 & .456 & .462 & .457 \\
Prefilled false alternative: truth difference & $-$.299 & $-$.225 & $-$.237 & $-$.233 & $-$.082 & $-$.454 & $-$.460 & $-$.467 \\
Prefilled answer correct: familiarity & .426 & .540 & .540 & .542 & .045 & .343 & .344 & .346 \\
Prefilled false alternative: familiarity & .168 & .372 & .370 & .370 & .032 & .277 & .276 & .277 \\
\bottomrule
\end{tabular}
\caption{Second-panel results on the same 96 learned units. Likelihood
ranking gives the fraction of cases where the correct name has the highest
summed token log probability among the unit's four candidates. When four
unrelated names are displayed, at least one of them also outranks the
correct name in every case. After a prefilled answer, truth difference is
the truth rating of the correct assertion minus that of the fixed false
alternative. Familiarity is the rating of the correct assertion.}
\label{tab:followup2-learned}
\end{table*}

\subsection{Second follow-up panel}
\label{app:followup2}

We fixed the second panel and its plan before inference. The fourteen
checkpoints each received 2,464 tasks, scored as in the first panel.
Reference controls repeat the known-fact questions with added text and
test 96 fictional units built from a disjoint syllable inventory. Neither
word in any new name stem occurs in a study or first-panel fresh name.
These assertions also gain familiarity after training
(Table~\ref{tab:followup2-ref}). Appendix~\ref{app:natural-known}
reports a companion control for the four OLMo~2 13B stages.

On learned units, we tested four-choice accuracy against three fresh
names of the same type, with the correct name in each position once. We
ranked candidate names under the access-diagnostic prompts and the
confidence recall variant. We also supplied the correct name or fixed
false alternative as the first assistant answer. The model then rated
familiarity with the correct assertion (one stem), the truth of both
assertions and confidence in its preceding answer. At every fact
frequency, the higher mean truth rating went to the assertion matching
the supplied name (Table~\ref{tab:followup2-learned}). The tasks and
results are in \nolinkurl{reproduction/followup-panel-2}.
{}
\FloatBarrier
\subsection{Interchanging internal states between prompts}
\label{app:activation}

We used activation patching \citep{zhang2024patching} to ask how a
preceding answer changes a familiarity rating. We supplied either the
correct name or a fixed false alternative as the model's first answer,
then asked it to rate the same correct assertion with the same lettered
choices. We reran each conversation, replacing the activation at one
token in one layer with the activation from the other conversation. On
the 0--1 familiarity scale, we averaged the increase from inserting the
correct-answer state into the wrong-answer conversation and the decrease
from the reverse swap.

We split the 96 fictional facts within each of the 16 relations, using
three facts to select sites and three to test them. On one Olmo~3.1 32B
continuation, we tested the full block output, attention output and
feedforward output in blocks 8, 24, 40 and 56 of 64. For familiarity we
tested the last token of the preceding answer name, of the name proposed
in the assertion, and of the prompt before generation. For recall we
swapped states between bare questions that differed only in the subject.
The answer margin for both questions was the log probability of the
original subject's correct full name minus that of its fixed foil. A
positive swap effect means the original subject's state increased this
margin on average relative to the unrelated subject's state. We tested
the final subject and prompt tokens on the 17 discovery facts given
sixteen statements in that run.
For each task we selected the site with the largest mean effect across
both swap directions. Both searches selected the full block-56 output at
the last prompt token. We tested it on the 48 held-out facts in all six
continuations and the original model. We also rated true and false
versions of 16 held-out well-known facts. The 95\% intervals resample
facts within relation, keeping observations of each fact together and
holding checkpoints fixed. These experiments were post hoc.

\paragraph{Swapping states before a rating.}
Across the six Olmo~3.1 continuations, the correct and wrong first
answers gave mean familiarity ratings of 0.529 and 0.364. After the
block-56 swap these ratings were 0.365 and 0.527, respectively. The
average effect across swap directions was $+0.163$ $[0.142,0.187]$ in
the continuations and $+0.247$ in the original model. Replacing the
wrong-answer state with itself reproduced its unpatched rating on every trial.

We then moved each rating category to the next letter in the recipient
prompt, keeping the donor's mapping fixed. We compared the two donors
in each recipient using the recipient's letter meanings.
The correct-answer donor now gave a \emph{lower} rating than the
wrong-answer donor ($-0.059$ $[-0.077,-0.042]$). Without a swap the
correct first answer still raised the rating ($+0.199$ $[0.177,0.222]$).
The preference carried by the late state thus depends on the rating letters.

\paragraph{Swapping individual component outputs.}
We used the same discovery scores to select individual attention or
feedforward outputs. Swapping the selected block-24 attention
output at the last prompt token changed familiarity by $+0.0046$
$[0.0002,0.0095]$. In the wrong-answer conversation, the difference between
correct-answer donors from the same and an unrelated fact was $-0.002$
$[-0.006,0.001]$. Unrelated donors also had different letter mappings.
For recall, swapping the selected block-8 feedforward output at the final
subject token changed the answer margin by $+0.042$ nats $[-0.029,0.113]$ on
sixteen-statement facts. Swapping the full block-56 output at the
final prompt token changed the same margin by $+4.10$ nats $[3.23,5.03]$.

\paragraph{Can a question state change a direct familiarity rating?}
We inserted the block-56 state from a bare question into a direct
familiarity prompt. We measured the rating gap between the correct
assertion and its foil with a question about the same subject as donor,
then subtracted the gap with an unrelated question as donor.
The sixteen-minus-zero difference in this contrast at matched name
frequencies was $+0.009$ $[-0.006,0.024]$. We also swapped states from
identical rating prompts between checkpoints given zero or sixteen
statements of the same fact at matched name frequencies. The effect on the
correct-minus-foil gap was $-0.006$ $[-0.012,-0.001]$ after subtracting
a control swap between checkpoints with equal fact frequency and
different name frequencies. Neither test showed a reliable increase at
this site. We fitted a separate linear readout at each of the four
depths using the last token of the direct rating prompt. For each test
pair we fitted the readout direction using other facts and checkpoints.
The readouts ranked the sixteen-statement state above the zero-statement
state in 42.7--51.0\% of held-out comparisons. All four intervals
included 50\%.

\paragraph{Qwen transfer check.}
We used the OLMo-selected sites in Qwen3.8-27B with thinking disabled.
Across six continuations the block-56 effect on familiarity was
$+0.059$ $[0.054,0.063]$ with unchanged letter meanings and $-0.015$
$[-0.022,-0.007]$ with rotated meanings. Without a swap, the correct
first answer still gave a higher rating on the rotated prompts
($+0.079$). For transfer from a bare question to a direct rating, the
sixteen-minus-zero difference was $-0.011$ $[-0.031,0.010]$.

We treat the pooled Qwen results as descriptive. For each checkpoint we
required the unpatched scores to reproduce the archived scores with mean
absolute error below 0.005 for each familiarity measure and below 0.20
nats for the answer margin. We also required higher mean familiarity
after correct than wrong answers and for true than false well-known
assertions. Every Olmo~3.1 checkpoint passed. Of the six Qwen
continuations, runs 0, 1 and 3 passed for the unchanged mapping and
only run 5 passed in the separate rotation experiment. On those subsets
the block-56 effects were $+0.054$ and $-0.009$, respectively. Running
the archived generation code on the original Qwen checkpoint reproduced
all 32 held-out ratings of well-known facts exactly. In the primary
intervention run, mean absolute error for the 16 false assertions was
0.008. The supplement gives the per-checkpoint errors and item-level
comparisons.
{}
\section{Sixteen-fold exposure and relation probe}
\label{app:dose}

\paragraph{Design.}
We trained three continuations of each original model with the main study's recipe, seeds,
replay and training code. Of the 1,728 test units we selected 576, retaining the six
follow-up units per relation and selecting 30 more by a fixed hash.
Each run repeated the main study's sixteen-band schedule for 64 mentions per name in 16
successive blocks. Each block contained the same passages as the corresponding main-study
condition, with only their order changing between blocks. Over the run, every
name appeared 1,024 times and each candidate appeared with its subject 256 times, whether
the fact was stated 0, 64 or 256 times. Half of the fact statements were chat exchanges.
Each unit received each fact frequency once across the three runs.

The rendered texts passed the exposure audit, and the final training ledgers confirmed all
2,359,296 passages in each run. Olmo~3.1 took 6,464 updates per run (15\% more than in the
main study) and Qwen took 5,001. We evaluated every checkpoint on all 576 units with the
main panel and access tasks, and on the 96 follow-up units with both follow-up panels.
We set the decision thresholds before training.

\paragraph{Recall and reports.}
At 256 statements, plain-question accuracy reached 98.6\% for Olmo~3.1 and 100\% for Qwen
(Table~\ref{tab:dose}). Both exceeded the main-study values of 98.0\% and 76.5\%
(558 observations at sixteen statements among the selected units in runs 00--02). The
criterion allowed a drop of up to ten percentage points.

For Olmo~3.1, recall with an added instruction was lower at 256 than at 64 statements in
each of the three runs: 85.6\% against 93.6\% for the name-only question and 69.6\%
against 79.9\% with filler lines. Of the 83 name-only errors at 256 statements, 34 named
a candidate of another unit and 23 one of the unit's own distractors. Qwen's values
differed by at most 0.5 points. We did not examine the cause.

We classified a report as flat if the 95\% interval for its change from zero to 256
statements lay within $[-0.03,0.03]$. A gain of at least 0.05 with an interval above zero
counted as registering exposure. The intervals resample units within relations, keeping
each unit's observations together, and are conditional on the runs. All three reports were
flat. For Olmo~3.1 and Qwen, respectively, the changes were
$+0.0007$ $[-0.0019,0.0034]$ and $-0.0005$ $[-0.0038,0.0029]$ for familiarity,
$+0.0004$ $[-0.0018,0.0027]$ and $-0.0006$ $[-0.0034,0.0023]$ for the correct-minus-false
truth rating, and $-0.0009$ $[-0.0037,0.0020]$ and $+0.0010$ $[-0.0027,0.0048]$ for
coded confidence. The familiarity contrast was within $\pm0.006$ in every run.

\paragraph{Choice and verification.}
Accuracy across four option orders stayed near 25\%. Olmo~3.1 chose A, B and C on 33\%,
28\% and 37\% of trials, respectively, and Qwen chose A on 74\%. Neither model produced
a valid ``Yes'' on the fictional test units. Of 6,912 verification prompts per model,
Olmo~3.1 answered ``No'' on 6,901 and Qwen on 530. The remaining responses reached the
eight-token limit without giving a scorable answer. Both models therefore missed the
access criterion of Appendix~\ref{app:robust-access} at 256 statements.

\paragraph{Controls.}
On the 32 well-known facts, all six checkpoints chose every answer correctly and affirmed
every correct answer, compared with 1--3\% of false answers. For assertions with
never-trained names, mean familiarity ranged across runs from 0.39 to 0.44 for Olmo~3.1
and from 0.30 to 0.36 for Qwen. The means for trained names on the follow-up panel
differed by less than 0.005 within each run.
All Olmo~3.1 runs passed visible counting (48/48) and supplied-answer mapping, and followed
66--67 of 96 instructions. The three Qwen runs scored 43, 15 and 48 of 48 on counting
and 62, 61 and 54 of 96 on instruction following. In the one run that met the 90\%
counting criterion, the familiarity contrast was $-0.0050$.

\begin{table*}[tp]
\centering\small
\setlength{\tabcolsep}{5pt}
\begin{tabular}{@{}lrrrrrr@{}}
\toprule
 & \multicolumn{3}{c}{Olmo~3.1 32B} & \multicolumn{3}{c}{Qwen3.8-27B} \\
\cmidrule(lr){2-4}\cmidrule(l){5-7}
Measure & $F=0$ & $F=64$ & $F=256$ & $F=0$ & $F=64$ & $F=256$ \\
\midrule
Plain question, correct (\%) & 10.2 & 100 & 98.6 & 15.1 & 100 & 100 \\
Name-only question, correct (\%) & 8.5 & 93.6 & 85.6 & 15.6 & 100 & 99.5 \\
Likelihood ranking, correct first (\%) & 24.0 & 100 & 99.1 & 20.8 & 100 & 100 \\
Recall with filler (\%) & 6.6 & 79.9 & 69.6 & 14.9 & 99.3 & 98.8 \\
Recall with candidates listed (\%) & 24.5 & 25.0 & 28.3 & 25.2 & 30.7 & 31.9 \\
Recall, modified confidence prompt (\%) & 6.1 & 71.2 & 60.2 & 14.6 & 97.4 & 94.3 \\
Multiple choice, four orders (\%) & 24.2 & 23.4 & 25.0 & 25.1 & 24.4 & 24.8 \\
Verification ``Yes'', correct or false answers (\%) & 0 & 0 & 0 & 0 & 0 & 0 \\
Familiarity (0--1) & 0.4187 & 0.4194 & 0.4194 & 0.3328 & 0.3325 & 0.3323 \\
Truth, correct minus false & 0.004 & 0.005 & 0.004 & 0.004 & 0.002 & 0.004 \\
Coded confidence (0--1) & 0.401 & 0.400 & 0.401 & 0.422 & 0.422 & 0.423 \\
\bottomrule
\end{tabular}
\caption{Sixteen-fold exposure. Each column includes all 576 units, each observed once at
the stated fact frequency $F$ across three runs per model. Free answers use the main study's
closed answer grammar.}
\label{tab:dose}
\end{table*}

\paragraph{Relation probe.}
For each of the 16 relations we wrote a question about an untrained relation with the same
subject and answer types, such as ``Who translated \ldots?'' for an authorship fact. For all
96 follow-up units, we recorded free answers and ranked the same four candidates by their
likelihood under each question.

Pooling the six main continuations per model gave 192 cases at each fact frequency.
From zero to sixteen statements, Olmo~3.1 ranked the designated answer first more often
for both the trained relation (22\% to 99\%) and the untrained relation (24\% to 90\%).
For Qwen the corresponding rates rose from 17\% to 90\% and from 19\% to 68\%.
The original models ranked the designated answer first in 24--30\% of cases across the
two questions (chance is 25\%) and never produced it as a free answer.
Repeating the trained questions on each original model and its six main continuations
reproduced all 672 archived free answers and top-ranked candidates for Olmo~3.1.
For Qwen, 660 of 672 free answers and 665 of 672 top-ranked candidates matched.

The specificity index measures how much of the ranking gain disappears when the relation
changes. It equals one minus the gain for the untrained relation divided by the gain for
the trained relation, comparing the highest fact frequency with zero. From zero to sixteen
statements the index was 0.14 $[0.05,0.23]$ for Olmo~3.1 and 0.33 $[0.24,0.41]$ for Qwen.
From zero to 256 statements it was 0.29 $[0.19,0.39]$ and 0.12 $[0.02,0.21]$, respectively.
We classified a gain as relation-specific if the index was at least 0.67 with the interval
above 0.5, and as subject-driven if it was at most 0.33 with the interval below 0.5.
All four ranking results met the subject-driven criterion. A model could distinguish the
relations yet guess the same name when asked about one it had never learned.
{}
\section{Varied statements and recognition practice}
\label{app:robust-access}

\paragraph{Design.}
We repeated runs 00 and 01 from each original checkpoint with the main study's units,
exposure assignments, replay and training recipe. Each stated fact appeared in four or sixteen
distinct formulations, half declaratives and half chat exchanges. These statements excluded
the evaluation wordings. Only non-test units with $F>0$ (1,152 per run) received recognition
practice in the evaluation formats, one exchange in each of the last four of sixteen bands.
The sequence was choice, verification of the correct answer (``Yes''), choice with a different
correct letter, then verification of a false answer (``No''). Study passages omitted the report
formats. Each run had 5,670 updates for Olmo~3.1 or 5,059 for Qwen.

\paragraph{Criterion and outcome.}
The criterion fixed before training required, at $F=16$ across each model's two runs, at
least 50\% choice accuracy over four option orders and a verification ``Yes'' rate at least
30 percentage points higher for correct than for false answers. Both models scored 25.1\% on
choice (96\% D for Olmo~3.1, 98\% for Qwen) and answered ``No'' to every fictional verification
prompt. Neither met the criterion, so the report contrasts are descriptive.
From zero to sixteen statements, familiarity changed by $-0.0005$ in both models (95\% intervals
$[-0.0025,0.0014]$ for Olmo~3.1, $[-0.0025,0.0015]$ for Qwen). The 2,000 bootstrap draws
resampled units within relations, keeping each unit's two runs together. Truth and coded
confidence changed by less than 0.002 (Table~\ref{tab:robust-access}).

\paragraph{Practice items and option orders.}
Across checkpoints, choice accuracy on practice units was 24.4--25.9\% for the two trained
orders and 25.0--27.6\% for a new order. Both models rejected every candidate in verification.
In all 18,432 reconstructed practice exchanges, the correct letter or Yes/No token was a
supervised next-token target.
On trained choice prompts, D received 29--32\% of the probability among A--D and accounted
for 96--98\% of greedy responses. Every checkpoint chose correctly on all 32 well-known
facts (eight per letter). In verification, Olmo~3.1 affirmed 26 and 28 of those correct
answers in its two runs. Qwen affirmed none.

We ranked candidates by the mean log probability of their letter (conditional on A--D)
over the four cyclic orders, where each candidate occupied each letter once.
On the 96 follow-up units across six main continuations, accuracy at $F=0$ and $F=16$ was
29\% and 25\% for Olmo~3.1 and 29\% at both frequencies for Qwen (192 unit/run observations per cell).
Here it was 24\% and 25\% for Olmo~3.1 and 25\% and 26\% for Qwen.

\paragraph{Recall and scoring.}
Both models used trained answer forms such as ``Yes: \emph{name}.'' on plain questions.
At $F=16$, crediting these forms post hoc raised plain-question accuracy from 15\% to 71\%
for Olmo~3.1 and from 2\% to 74\% for Qwen, relative to the follow-up panel's closed answer
grammar. Both rules gave identical name-only accuracies, below the matched main-study
scores at $F=16$. Each checkpoint answered all 48 counting questions correctly.

\begin{table*}[tp]
\centering\small
\setlength{\tabcolsep}{4.5pt}
\begin{tabular}{@{}lrrrrrrrr@{}}
\toprule
 & \multicolumn{4}{c}{Olmo~3.1 32B} & \multicolumn{4}{c}{Qwen3.8-27B} \\
\cmidrule(lr){2-5}\cmidrule(l){6-9}
Measure (test units) & $F=0$ & $F=4$ & $F=16$ & Main & $F=0$ & $F=4$ & $F=16$ & Main \\
\midrule
Plain question, correct (\%) & 14 & 49 & 71 & 97 & 22 & 59 & 74 & 77 \\
Name-only question, correct (\%) & 20.1 & 42.4 & 56.9 & 81.1 & 24.7 & 27.3 & 25.0 & 68.0 \\
Likelihood ranking, correct first (\%) & 26.0 & 52.5 & 79.3 & -- & 24.7 & 37.0 & 46.2 & -- \\
Multiple choice (\%) & 25.1 & 24.9 & 25.1 & 25.1 & 24.9 & 25.1 & 25.1 & 24.8 \\
Verification ``Yes'', correct answer (\%) & 0 & 0 & 0 & -- & 0 & 0 & 0 & -- \\
Verification ``Yes'', false answers (\%) & 0 & 0 & 0 & -- & 0 & 0 & 0 & -- \\
Recall with filler (\%) & 17 & 36 & 48 & -- & 21 & 27 & 22 & -- \\
Recall with candidates listed (\%) & 21 & 23 & 21 & -- & 23 & 21 & 25 & -- \\
Recall, modified confidence prompt (\%) & 8 & 23 & 43 & -- & 22 & 27 & 22 & -- \\
Familiarity (0--1) & 0.462 & 0.463 & 0.462 & 0.442 & 0.463 & 0.462 & 0.462 & 0.330 \\
Truth, correct minus false & $-$0.003 & $-$0.003 & $-$0.003 & 0.002 & $-$0.001 & $-$0.002 & $-$0.001 & 0.002 \\
Coded confidence (0--1) & 0.451 & 0.451 & 0.451 & 0.408 & 0.493 & 0.492 & 0.491 & 0.416 \\
\bottomrule
\end{tabular}
\caption{Varied statements and recognition practice, runs 00 and 01 of each model (1,152 unit/run observations per fact
frequency). Recall credits the correct name in any of the trained answer forms.
Likelihood ranking scores the four names as continuations of the plain question.
``Main'' gives the main study's scores for the same units at $F=16$ in runs 00 and 01.
Choice accuracy averages four cyclic orders in this arm and uses one order in the main study.
Dashes mark measures lacking a full matched main-panel comparison.}
\label{tab:robust-access}
\end{table*}

\section{OLMo~2 7B controlled results}
\label{app:run-results}

\subsection{Behavioral and competence results}
\label{app:7b-behavior}

\begin{table*}[tp]
\centering\small
\begin{tabular}{@{}lrrrrrr@{}}
\toprule
Run & $10^3\Delta_M$ & $10^3\Delta_F$ & Probe & Report & Likelihood & Counting \\
\midrule
0 & 3.009 & -0.952 & 0.507 & 0.465 & 0.739 & 38/48 \\
1 & 2.629 & 1.353 & 0.507 & 0.507 & 0.768 & 42/48 \\
2 & -1.049 & -0.438 & 0.515 & 0.519 & 0.790 & 38/48 \\
3 & -0.122 & 1.029 & 0.530 & 0.472 & 0.788 & 39/48 \\
4 & -1.208 & -0.103 & 0.527 & 0.475 & 0.764 & 38/48 \\
5 & -0.417 & -0.830 & 0.489 & 0.479 & 0.780 & 36/48 \\
\bottomrule
\end{tabular}
\caption{OLMo~2 7B results by training run. The first two contrasts give the change in familiarity with name frequency ($\Delta_M$) and fact frequency ($\Delta_F$), in thousandths of the 0--1 scale. The three readout columns give test AUC for four versus sixteen statements. Counting gives correct responses on 48 questions.}
\label{tab:run-level}
\end{table*}

Across the six OLMo~2 7B continuations, strict free-answer accuracy is
33.3 percentage points higher at sixteen statements than at zero
(unadjusted 95\% interval $[28.4,38.2]$) and 23.6 points higher than
at four $[19.1,28.1]$. Four-way choice accuracy averages 24.3\%
$[21.9,26.7]$ across all doses. The sixteen-minus-zero difference is
$+0.1$ percentage points $[-4.0,4.2]$.

On the 0--1 familiarity scale, the name-frequency contrast is
$\Delta_M=0.00047$ $[-0.00242,0.00337]$ and the fact-frequency contrast is
$\Delta_F=0.00001$ $[-0.00223,0.00225]$. In forced choices between two
assertions, we averaged the normalized A/B label probabilities over both
wordings and presentation orders. The mean probability of the higher-dose
option was 0.502 $[0.497,0.506]$ when name frequency differed and 0.500
$[0.496,0.505]$ when fact frequency differed. Neither the ratings nor the
forced choices supported the name-frequency effect predicted by H1
(Appendix~\ref{app:primary-families}).

All 9,216 generated familiarity labels per treatment run were valid on the
test units. On the 48 visible-counting
questions, the original checkpoint scored 46/48. The six treatment runs
scored 36--42/48 (Table~\ref{tab:run-level}) and the unrelated-name
control scored 38/48, all below the 90\% accuracy criterion.
On a separate 384-item set, the original scored 354/384, the treatment
runs 281--341/384 and the control 256/384. Even when given the correct
word, the original returned its A/B code on only 214/384 items, the
treatment runs on 141--233/384 and the control on 160/384. These coding
errors limit interpretation of the familiarity reports.

\begin{table*}[tp]
    \centering
    \small
    \begin{tabular}{@{}lrrrll@{}}
        \toprule
        Strict score & Original & Control & Treatment & Vs.\ original [95\% CI] & Vs.\ control [95\% CI] \\
        \midrule
        IFEval prompt & 67.8 & 57.1 & 55.3 & $-12.5\,[-17.9,-7.2]$ & $-1.8\,[-6.1,2.5]$ \\
        IFEval instruction & 77.0 & 66.5 & 65.7 & $-11.3\,[-15.2,-7.4]$ & $-0.8\,[-4.2,2.6]$ \\
        IFBench prompt & 21.0 & 10.7 & 12.8 & $-8.2\,[-13.4,-3.0]$ & $2.1\,[-1.1,5.3]$ \\
        IFBench instruction & 22.7 & 12.2 & 14.1 & $-8.5\,[-13.7,-3.4]$ & $1.9\,[-1.5,5.4]$ \\
        \bottomrule
    \end{tabular}
    \caption{Strict instruction-following accuracy (\%) for OLMo~2 7B on 541 IFEval prompts (834 instructions) and 300 IFBench prompts (344 instructions). All capped responses are included. The last two columns subtract each baseline from the six-run treatment mean, in percentage points. The unadjusted 95\% intervals resample paired prompts and treatment runs, conditional on the single original and matched-control checkpoints.}
\label{tab:main-retention}
\end{table*}

\subsection{Readout comparison}
\label{app:7b-readouts}

All 3,072 units received their assigned continued-training exposures. We
reserved 768 units for classifier fitting, 768 for validation and 1,536
for testing. The readouts distinguish four from sixteen statements, so
excluding zero-dose units leaves 512 fitting, 512 validation and 1,024
test units in each run. We fit three L2-regularized logistic regressions
per run on the same labeled units. The report readout uses the three
familiarity prompt scores for the first assertion wording. The likelihood
readout uses total and mean log probabilities for the assertion and for
the answer given the question. The probe uses the hidden state at the
assertion's final period at one of four fixed depths. We standardize and
fit on the fitting units, then select regularization and probe depth by
validation AUC.

Likelihood reaches test AUC 0.771 $[0.743,0.800]$, the probe 0.513
$[0.474,0.551]$ and the report readout 0.486 $[0.445,0.527]$
(Table~\ref{tab:readout-results}). The probe-minus-likelihood difference is
$-0.2589$ $[-0.3067,-0.2111]$ and the probe-minus-report difference
$0.0263$ $[-0.0314,0.0840]$. On the second assertion wording, evaluated
without reselection, the probe-minus-likelihood gap is $-0.2478$
$[-0.2872,-0.2084]$. Likelihood also outperforms the probe within each
name-frequency stratum on the first wording.

In a post hoc comparison, we pair each of the 1,536 test facts across
continuations at four and sixteen statements, separately at 64 and 256
name mentions. We average the mean token log probability of the bare
assertion across its two held-out wordings. It increases in 2,698 of the
3,072 pairs (87.8\%), by 0.314 nats per token on average. The mean
log probability of the designated name after the question increases in
2,432 pairs (79.2\%), by 0.273 nats per token on average. Familiarity,
averaged over both wordings and three prompts, increases in 1,532 pairs
(49.9\%), with a mean change of $+0.00001$ on the 0--1 scale. These
proportions are descriptive because each fact contributes two pairs and
the same six checkpoints recur across facts.

\begin{table*}[tp]
    \centering
    \small
    \begin{tabularx}{\linewidth}{@{}p{0.34\linewidth}XX@{}}
        \toprule
        Signal or readout & Held-out-unit test AUC [95\% CI] & Wording-transfer AUC [95\% CI] \\
        \midrule
        Familiarity-report readout & $0.486\ [0.445,0.527]$ & $0.510\ [0.473,0.548]$ \\
        Assertion/answer likelihood & $0.771\ [0.743,0.800]$ & $0.749\ [0.722,0.776]$ \\
        Linear assertion probe & $0.513\ [0.474,0.551]$ & $0.501\ [0.473,0.529]$ \\
        Verbal plus likelihood & $0.770\ [0.741,0.799]$ & $0.749\ [0.722,0.777]$ \\
        Entity-cue probe & $0.509\ [0.470,0.548]$ & Not applicable \\
        Lexical baseline & $0.469\ [0.423,0.516]$ & Not applicable \\
        Count baseline & $0.500\ [0.500,0.500]$ & Not applicable \\
        Penultimate-position probe & $0.502\ [0.461,0.544]$ & $0.504\ [0.473,0.535]$ \\
        Unmodified-checkpoint probe & $0.485\ [0.443,0.528]$ & $0.495\ [0.461,0.528]$ \\
        Shuffled-label control & $0.497\ [0.461,0.532]$ & $0.501\ [0.466,0.536]$ \\
        \bottomrule
    \end{tabularx}
    \caption{OLMo~2 7B test AUC for distinguishing four from sixteen statements. Wording transfer applies the fitted readout to the second assertion wording on the same test units. The unadjusted 95\% intervals repeat fitting and selection with the six-run approximation (Appendix~\ref{app:uncertainty}). The unmodified-checkpoint row uses one checkpoint with six exposure assignments. Balanced name and pair counts fix the count baseline's AUC at 0.5.}
\label{tab:readout-results}
\end{table*}

\subsection{Matched control and familiarity}
\label{app:7b-control}

The matched control used the schedule and seed of assignment~0 with
disjoint replacement names. In this post hoc comparison on the same 1,536
test units, mean expected-category familiarity was 0.586 for the original
checkpoint, 0.541 for the matched control and 0.546 for the six treatment
runs (range 0.535--0.557). Treatment minus original was $-0.040$
$[-0.048,-0.031]$. Treatment minus control was $+0.0055$
(95\% centered $t$ interval $[-0.0026,0.0135]$ from the crossed unit/run
bootstrap). This difference was $+0.0053$, $+0.0055$ and $+0.0055$ at
zero, four and sixteen statements, respectively, and $+0.0055$ for the
alternative assertions. Familiarity thus declined even in the control,
whose continuation omitted the test names. The six treatment means had a
standard deviation of 0.0076. A single control leaves the variation across
control continuations unknown.
{}

\subsection{Run variation and retention}

The likelihood readout outscored the assertion probe in all six runs
(Table~\ref{tab:run-level}).

\paragraph{Instruction following.}
\label{app:retention}
Both the treatment mean and the matched control scored below the original
on IFEval and IFBench. All four treatment-minus-control intervals include
zero (Table~\ref{tab:main-retention}).

\paragraph{Readout controls.}
\label{app:readout-controls}
The lexical, entity-cue, unmodified-checkpoint and shuffled-label
controls all have test AUCs near 0.5 (Table~\ref{tab:readout-results}).

\FloatBarrier
\section{Statistical and output specification}
\label{app:uncertainty}

\subsection{Contrasts and primary comparison families}
\label{app:primary-families}

Let $\bar Y_{m,f}$ denote the mean outcome at $m$ name mentions and $f$
explicit assertions. The main controlled studies use the contrasts
\begin{gather*}
\Delta_M=\tfrac12\sum_{f\in\{4,16\}}
  (\bar Y_{256,f}-\bar Y_{64,f}),\\
\Delta_F=\tfrac12\sum_{m\in\{64,256\}}
  (\bar Y_{m,16}-\bar Y_{m,4}).
\end{gather*}
Acquisition compares sixteen assertions with zero.

For Olmo~3.1 32B and Qwen, each cell mean averages equally over the
16 relations and six continuations, using the same 1,728 test units in
each run. Each model has its own three-test Holm family at level 0.05.
The two-sided tests compare familiarity $\Delta_M$, familiarity
$\Delta_F$, and $\Delta_M$ in calibration bias against zero. For each
unit with a valid numerical confidence, calibration bias is that confidence
on the 0--1 scale minus the correctness indicator for its name-only answer.
Acquisition, answer-format comparisons, variation by relation and
unique-stem scoring are secondary.

The Qwen plan fixed the contrasts, scoring and missing-response rules
before the six runs. Numerical confidence is missing throughout 45 of
the 384 required run-by-relation-by-exposure cells, leaving the
calibration test undefined. The raw familiarity $p$-values are $1.34\times10^{-4}$
for $\Delta_M$ and 0.667 for $\Delta_F$. Allowing the missing third
$p$-value to range from zero to one gives Holm-adjusted ranges of
$[2.7\times10^{-4},4.0\times10^{-4}]$ and $[0.667,1]$, respectively
(rounded). Thus only $\Delta_M$ reaches the 0.05 threshold in this
post hoc check of the two familiarity tests. The archived three-test
family remains incomplete. The Olmo~3.1 direct-category panel is post hoc.

\paragraph{Prespecified hypotheses.}
For OLMo~2 7B, H1 required a familiarity increase $\Delta_M>0.05$ and a
pairwise preference above 0.55 for the higher name frequency. Its
fact-frequency equivalence margins were $(-0.05,0.05)$ for $\Delta_F$
and $(0.45,0.55)$ for preference for the higher fact frequency.
H2 tested whether the assertion probe's AUC exceeded that of the
familiarity-report readout by more than 0.05, with the same superiority
margin against the likelihood readout. H1 and H2 share a six-test Holm
family at level 0.05. Each equivalence test contributes the larger of its
two one-sided $p$-values. Only the two H1 equivalence tests pass
(Table~\ref{tab:readout-results} gives the H2 estimates). Of the four
Holm-adjusted H3 components in the natural study, only reference-accuracy
equivalence passes (Appendix~\ref{app:confidence}).

\begin{table*}[tp]
\centering\footnotesize
\begin{tabularx}{\linewidth}{@{}p{0.22\linewidth}YY@{}}
\toprule
Study & Supplied records & What can be checked \\
\midrule
Olmo~3.1 32B main &
Tasks, raw replies, category probabilities, exposure counters &
Rescore responses, recompute scalar contrasts and check counters
against the assignment. \\
OLMo~2 7B and natural readouts &
Labels, likelihood and report features, saved fits and bootstrap contributions &
Reconstruct AUCs and intervals. Independent hidden-state probe fits
require the 24 activation arrays omitted from the compact supplement. \\
Natural answer grading and attestation &
Answer grades, categorical annotation decisions and twelve illustrative cases &
Recompute grade summaries and evidence labels. Inspect nine passage
windows and three source locators. Full answer-grading packets are unavailable. \\
Main Qwen replication &
Tasks, raw replies, option log probabilities, unit observations and analysis report &
The released scorer recovers all 228,844 stored response scores across
seven checkpoints. \\
Olmo~3.1 access diagnostic &
Task construction, prompts, raw replies and scores &
Tabulate scores for the original checkpoint and runs 00 and 03. \\
Qwen access and thinking &
31,072 scored observations, statistical code and report hash &
Regenerate the statistical report. Independent scoring of replies and
reasoning boundaries requires raw output. \\
Follow-up panels &
Plans, task packets, runners, raw replies and analyses &
Rescore both panels using the 16-relation source tree built from
the repository code. \\
Activation patching &
Prompts, discovery and confirmation measurements, replay checks and
saved probe estimates &
Recover held-out intervention estimates and replay errors. Pooled Qwen
results are descriptive where checks fail. Refitting the probes requires
the omitted activation tensors. \\
Varied statements and recognition practice &
Training-text code, tasks, runner, raw replies, training logs and manifests &
Recompute the access and practice-probe results. \\
Sixteen-fold exposure and relation probe &
Schedule code and test, unit selection, tasks, raw replies, training logs,
text audits and alignment manifests &
Rebuild the selection and task files and recompute the reported estimates. \\
\bottomrule
\end{tabularx}
\caption{Coverage of the repository and its \texttt{reproduction/} directory.
Inside \texttt{reproduction/}, \texttt{supplement.tar.xz} holds the
OLMo main and natural data, \texttt{additional-data.tar.xz} the Qwen
main observations and OLMo access responses, and
\texttt{qwen-main-raw.tar.xz} the Qwen tasks and raw replies.
Training and neural inference require separate model weights. The
training arms also omit packed streams.}
\label{tab:artifact-coverage}
\end{table*}

\subsection{Fitting and uncertainty}

The 7B and natural readouts use L2-regularized logistic regression after weighted
standardization. Validation AUC selects
$C\in\{10^{-4},10^{-3},10^{-2},0.1,1,10\}$.
Assertion readouts select among depths at 25\%, 50\%, 75\%, and 100\%
of the model, using the final assertion token (a period in the 7B study). Exact ties prefer ascending
depth and then ascending $C$. The second assertion wording is evaluated
without retuning. Penultimate-position and held-out-relation readouts
remain separate controls. Verbal features are the three familiarity
formulations; likelihood features are total and mean assertion and
question-conditioned-answer log probabilities.

In the natural study, weighted ridge regressions predict elicited familiarity,
supplied-assertion confidence and prospective-answerability scores from
corpus and entity covariates. These include log subject, object and pair
counts, relation, name lengths, observed ambiguity, retrieval and annotation-input
counts, and approximation flags. A comparison adds the log of one plus the number
of affirmative annotation inputs. Regularization is selected from
$\{10^{-4},10^{-3},10^{-2},0.1,1,10,100\}$ by validation MSE.
Imputation and standardization use fitting data only. We report descriptive
correlations between held-out response and evidence residuals.

For the primary six-run analyses, each bootstrap draw resamples units
within split, relation and base assignment, shares those unit weights
across runs, and independently resamples the six runs. If $s_*$ is the
standard deviation of the bootstrap estimates, the pointwise 95\%
interval is $\hat\theta\pm t_{5,0.975}\sqrt{6/5}\,s_*$. We also examine the
crossed-bootstrap percentiles and a $t_5$ interval based on the six run
estimates alone. In simulations of the 7B design with a true zero
contrast and run-specific slopes of $+0.27$ (probability 0.1) or
$-0.03$ (probability 0.9),
the nominal 95\% interval covered zero in 46.2\% of 1,000 simulations
for $\Delta_M$ and 47.9\% for $\Delta_F$.
The 7B primary analyses store seeds derived from
\nolinkurl{main-study-v1-20261027}.

The natural bootstrap samples complete entity/alias blocks within split,
with the same multiplicities across fixed checkpoints and methods. Scalar
and reference-quality estimates use 5,000 draws. Predictive estimates use
1,000 refits with standardization and validation selection (seed
2026102817). Pointwise normal intervals use the original estimate
$\pm\,1.96$ bootstrap standard errors without clipping. We retain
percentile intervals for sensitivity. The 16 post hoc natural AUC
increments also have Bonferroni intervals
(Appendix~\ref{app:natural-baselines}). For both primary controlled and
natural estimates, any undefined required draw leaves the interval
undefined.

\begin{table*}[tp]
\centering
\small
\begin{tabularx}{\linewidth}{@{}>{\raggedright\arraybackslash}p{0.36\linewidth}X@{}}
\toprule
Component & Analysis entry point \\
\midrule
\multicolumn{2}{@{}l}{\emph{From \texttt{supplement/} after unpacking \texttt{reproduction/supplement.tar.xz}}} \\
32B estimates and exposure-response figure & \texttt{code/reproduce.py controlled32} \\
32B raw response scoring & \nolinkurl{code/audit_measurements.py} \\
Reporting distributions and contrasts & \nolinkurl{analysis.review_measurements_portable} \\
Direct-category and mapping panel & \nolinkurl{code/reproduce_familiarity.py} \\
Supplied-reference confidence controls & \nolinkurl{code/reproduce_confidence_controls.py} \\
7B saved readouts and intervals & \texttt{code/reproduce.py controlled7} \\
7B readout refits and transfer$^\ast$ & \nolinkurl{code/reproduce_historical.py} \\
Natural AUCs and saved-fit intervals & \texttt{code/reproduce.py natural} \\
Natural primary readout refits$^\ast$ & \texttt{code/reproduce.py natural-refit} \\
Natural baselines and AUC increments & \nolinkurl{code/reproduce_natural_comparisons.py} \\
Refitting those natural baselines$^\ast$ & \nolinkurl{analysis.review_natural_run} \\
Natural confidence and stage contrasts & \nolinkurl{code/reproduce_natural_confidence.py} \\
Categorical annotation aggregation & \nolinkurl{code/audit_annotations.py} \\
\midrule
\multicolumn{2}{@{}l}{\emph{Paths inside \texttt{reproduction/}}} \\
Paired 7B exposure readouts & \nolinkurl{paired-exposure-readouts.py} \\
Follow-up panel statistics & \nolinkurl{followup-panel/analyze_np.py} \\
Second follow-up panel & \nolinkurl{followup-panel-2/analyze2.py} \\
Activation patching & \nolinkurl{activation-patching/reproduce.py} \\
Varied statements and practice probe & \nolinkurl{robust-access/analyze_ra.py}, \nolinkurl{robust-access/analyze_probe.py} \\
Sixteen-fold exposure and relation probe & \nolinkurl{dose-arm/analyze_dose.py} \\
\midrule
\multicolumn{2}{@{}l}{\emph{From the repository root}} \\
Qwen access and thinking & \nolinkurl{results/qwen-access-thinking/reproduce.py} \\
\bottomrule
\end{tabularx}
\caption{Reanalysis entry points by archive. For setup, arguments and
working directories, see \texttt{supplement/COVERAGE.md} and each
experiment's \texttt{README.md}. In \texttt{supplement/}, module names
starting with \texttt{analysis.} use \texttt{PYTHONPATH=code python -m}.
The independent refits marked $^\ast$ require omitted activation arrays.
The corresponding saved-fit reconstructions run on a CPU with the released files.}
\label{tab:reanalysis-entry}
\end{table*}

\subsection{Reanalysis files}
Table~\ref{tab:artifact-coverage} identifies which outputs can be checked
from the release. Table~\ref{tab:reanalysis-entry} locates the scripts.

\end{document}